\documentclass[10pt,twocolumn,letterpaper]{article}
\PassOptionsToPackage{table}{xcolor}
  \usepackage[pagenumbers]{cvpr}
\usepackage[T1]{fontenc}
\usepackage[utf8]{inputenc}
\usepackage{microtype}
\usepackage{graphicx}
\usepackage{amsmath,amssymb}
\usepackage{booktabs}
\usepackage{multirow}
\usepackage{float}
\usepackage{tikz}
\usetikzlibrary{arrows.meta,positioning,calc}
\definecolor{oursblue}{RGB}{226,238,250}    
\definecolor{gaingreen}{RGB}{218,240,223}   
\definecolor{gldark}{RGB}{21,76,122}
\definecolor{glline}{RGB}{190,206,222}
\newcommand{\gltab}{\renewcommand{\arraystretch}{1.14}\arrayrulecolor{gldark}}
\newcommand{\gltop}{\arrayrulecolor{gldark}\specialrule{0.9pt}{0pt}{0pt}}
\newcommand{\glbot}{\arrayrulecolor{gldark}\specialrule{0.9pt}{0pt}{0pt}}
\newcommand{\glmid}{\arrayrulecolor{gldark}\specialrule{0.45pt}{0pt}{0pt}}
\newcommand{\glthin}{\arrayrulecolor{glline}\specialrule{0.4pt}{0pt}{0pt}\arrayrulecolor{gldark}}
\newcommand{\glspan}[1]{\cmidrule[0.35pt](lr){#1}}
\newcommand{\glspanii}[2]{\cmidrule[0.35pt](lr){#1}\cmidrule[0.35pt](lr){#2}}
\newcommand{\glspaniii}[3]{\cmidrule[0.35pt](lr){#1}\cmidrule[0.35pt](lr){#2}\cmidrule[0.35pt](lr){#3}}
\newcommand{\glheadrow}{}
\newcommand{\glgrouprow}{}
\newcommand{\hd}[1]{\rule[-0.85ex]{0pt}{3.05ex}\textbf{#1}}      
\newcommand{\glsubhead}[1]{\rule{0pt}{2.5ex}\textit{#1}}
\definecolor{darkgreen}{RGB}{20,110,40}
\definecolor{darkred}{RGB}{170,30,30}
\newcommand{\ours}{\rowcolor{oursblue}}
\newcommand{\best}[1]{\cellcolor{gaingreen}\textbf{#1}}
\newcommand{\up}[1]{\textcolor{darkgreen}{\textbf{#1}}}
\newcommand{\down}[1]{\textcolor{darkred}{#1}}
\newcommand{\ci}[1]{\mbox{\scriptsize\color{black!60}[#1]}}
\newcommand{\method}{GaugeLift}
\newcommand{\papertitle}{\method{}: When Depth Bias and Surface Offset Cancel\\in Training-Free 3D Object Localization}

\makeatletter\renewcommand\paragraph{\@startsection{paragraph}{4}{\z@}{1.6ex \@plus .6ex \@minus .2ex}{-0.8em}{\normalfont\normalsize\bfseries}}\makeatother

\newcommand{\nConditions}{seventeen}
\newcommand{\stepFourOnline}{$+0.009$ to $+0.011$ mAP}

\newcommand{\figOneModel}{MoGe-2}

\newcommand{\figCancelW}{0.94\columnwidth}\newcommand{\figBiasW}{0.94\columnwidth}\newcommand{\figMethodW}{0.85\textwidth}

\definecolor{cvprblue}{rgb}{0.21,0.49,0.74}
\usepackage[pagebackref,breaklinks,colorlinks,allcolors=cvprblue]{hyperref}

\definecolor{ink}{RGB}{30,25,51}
\definecolor{titleblue}{RGB}{31,111,178}       
\newcommand{\titlename}[1]{{\fontsize{#1}{#1}\selectfont\color{ink}Gauge{\color{titleblue}Lift:}}}
\newcommand{\titlerest}[1]{{\fontsize{#1}{18}\selectfont\color{ink}When Depth Bias and Surface Offset Cancel in Training-Free 3D Object Localization}}
\newcommand{\suppplain}{\centering\Large\textbf{\papertitle}\par\vspace{0.5em}Supplementary Material\par\vspace{1.2em}}
  \newcommand{\titlelift}{17pt}
\ifdefined\plaintitle
  \title{\raisebox{\titlelift}[\height][\depth]{\method{}: When Depth Bias and Surface Offset Cancel}\\\raisebox{\titlelift}[\height][\depth]{in Training-Free 3D Object Localization}}
  \newcommand{\supptitle}{\suppplain}
\else
  \title{\vphantom{G}\smash{\raisebox{\dimexpr6pt+\titlelift\relax}{\titlename{28}}}\\\raisebox{\titlelift}[\height][\depth]{\titlerest{13}}}
  \newcommand{\supptitle}{\setbox0\vbox{\suppplain}\vbox to\dimexpr\ht0+\dp0\relax{\offinterlineskip
    \centerline{\bfseries\titlename{25}}\vskip7pt\centerline{\bfseries\titlerest{12.5}}\vskip8pt\centerline{\large Supplementary Material}\vss}}
\fi

\author{\raisebox{30pt}[0pt][0pt]{\begin{tabular}[t]{@{}c@{}}
Fariha Binta Salim$^{1,*}$ \qquad Sammam Mahdi$^{1,*,\dagger}$ \qquad Xiaomin Lin$^{2}$\\[1pt]
{\normalsize $^{1}$BRAC University, Dhaka, Bangladesh \qquad $^{2}$University of South Florida, Tampa, FL, USA}\\[-1pt]
{\small\tt \{fariha.binta.salim, sammam.mahdi\}@g.bracu.ac.bd \qquad xlin2@usf.edu}\\[-2pt]
{\small $^{*}$Equal contribution. \quad $^{\dagger}$Corresponding author.}
\end{tabular}}}

\begin{document}
\maketitle
\begin{abstract}
A promptable segmenter and a frozen metric depth model give a 3D object detector without training: masks are lifted to 3D with the predicted depth.
Such pipelines misplace objects, and depth accuracy alone does not explain which classes.
Two stable errors act along the line of sight: metric depth models read distance with a signed bias that changes with distance, camera rig and image preparation, and a depth map sees the near surface of an object, not its centre.
For a model that reads too far the two cancel for cars, whose surface lies more than a metre in front of the centre, while pedestrians, which have almost no such offset, keep the full depth error.
One network with two image preparations shows this: from whole resized images instead of the crops it was trained on, it reads 8\% too far at 10--20\,m and places the median car within 0.02\,m of its true distance; from the crops, this bias vanishes and the median car is 1.0\,m too near.
Every class moves as the derivation predicts, to about 0.2\,m.
We test the diagnosis on five frozen depth models with \method{}, a training-free correction that reads the range bias without labels from road pixels and the known camera height, moves the centre inwards from the visible surface, and can fuse static objects over time.
On the nuScenes validation set (150 scenes), on which no setting was chosen, the per-frame correction raises mAP by 0.024 to 0.039 for all five models over our run of the published pipeline, and by 0.051 to 0.069 with fusion.
On three further datasets, without tuning, it gives a clear gain in nine of twelve combinations of model and dataset and a clear loss in none.
The surface shift carries the gain where a model is nearly unbiased on the rig, the range correction where its bias is large.
We suggest reporting signed, class-wise errors when frozen depth models localize objects.

\end{abstract}
\section{Introduction}
\label{sec:intro}

A training-free 3D detector can be built from two frozen models.
A promptable segmenter such as SAM~3 \citep{carion2025sam3} returns a mask for every object that matches a text prompt, and a metric depth model predicts a 3D point for every pixel, so that the points under a mask give the object's position.
No 3D labels are needed, and classes are chosen by name.

\citet{deniz2026ov3d} built this pipeline on nuScenes \citep{caesar2019nuscenes} and compared sources of geometry under the same SAM~3 masks: a camera-only geometry model, DVGT-2 \citep{zuo2026dvgt2}, reaches 0.183 mAP, LiDAR points 0.298.
The natural reading is that camera depth is too noisy.

\begin{figure}[t]
\centering
\includegraphics[width=\figCancelW]{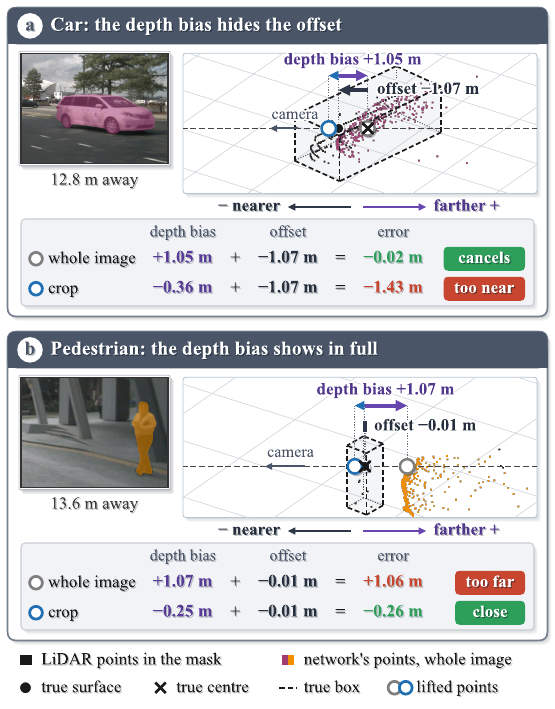}
\caption{Two stable errors along the viewing ray, on two real objects at about the same distance (nuScenes), read by one network (DVGT-2) from two inputs; positive: away from the camera. From the whole resized image the network reads both objects 8\% too far: for the car this cancels the offset between visible surface and centre, for the pedestrian nothing cancels. From the crop it was trained on (blue) it reads them slightly too near: the pedestrian is placed well and the car is not. LiDAR points and true boxes are for reference. Images: nuScenes~\citep{caesar2019nuscenes}, CC BY-NC-SA 4.0.}
\label{fig:cancel}
\end{figure}

The errors of this pipeline have a pattern that noise does not explain, and a single network shows it.
DVGT-2 was trained on images cropped around the principal point of the camera, while the demo code of its repository resizes the whole image, in which every object appears smaller.
Given whole images of the nuScenes validation set, the network reads about 8\% too far at 10--20\,m, yet the median car is placed within 0.02\,m of its true distance and the median pedestrian 0.88\,m too far.
Given the crops, this bias vanishes and the pattern flips: the median pedestrian is within 0.16\,m and the median car is 1.02\,m too near.
The input with the more accurate depth places cars worse (Section~\ref{sec:check}).

We show that two stable errors along the line of sight explain this pattern (Section~\ref{sec:errors}; Figure~\ref{fig:cancel}):
\begin{itemize}
\item \textbf{A range bias of the depth model.} Metric depth models read distance with a signed bias that varies smoothly with distance and differs between models, camera rigs and image preparations.
\item \textbf{The visible surface.} A depth map sees the near surface of an object, for a car more than a metre in front of its centre.
\end{itemize}
For a depth model that reads too far, the two point in opposite directions.
They nearly cancel on cars, which look well placed by accident, while pedestrians, which have almost no surface offset, take the bias in full.
The choice of depth model or input therefore changes \emph{which} classes are misplaced, correcting one error alone can make a class worse, and an unsigned, pooled depth error shows neither.

If the diagnosis is right, removing both errors together should help every depth model, and which removal helps most should follow the model's measured bias.
\method{} tests this (Section~\ref{sec:method}).
For each detection it removes the range bias, read without labels from the model's own depth of the road and the known camera height, takes the direction from the mask, and moves the centre inwards from the visible surface.
An optional fourth step fuses static objects over time; no step is trained.

On the nuScenes validation set the per-frame correction improves all five depth models; with their intended input their bias is small there, and the surface shift carries the gain (Section~\ref{sec:results}).
On three further camera rigs it gives a clear gain in nine of twelve combinations of model and rig and a clear loss in none; where a model is strongly biased, the range correction carries the gain.
The geometric ingredients are not new (Section~\ref{sec:related}); the diagnosis and its test are.

\paragraph{Contributions.}
\begin{enumerate}
\item \textbf{The range bias of frozen metric depth models.} The signed range error of five models on up to four rigs varies with distance, rig and image preparation; even the true scale of every frame recovers little (Sections~\ref{sec:gap},~\ref{sec:bias}).
\item \textbf{The cancellation.} We derive when the range bias and the surface offset cancel and verify it per class on real detections, with one network given two inputs, and in simulation (Sections~\ref{sec:cancel},~\ref{sec:check},~\ref{sec:ablation}).
\item \textbf{A training-free correction}, evaluated on \nConditions{} pairs of depth model and dataset and compared with one scale factor and a trained lifting head (Section~\ref{sec:results}).
\end{enumerate}

\section{Related work}
\label{sec:related}

\paragraph{Lifting 2D detections.}
Lifting 2D detections with measured or predicted depth goes back to Frustum PointNets \citep{qi2018frustum} and pseudo-LiDAR \citep{wang2018pseudolidar}.
Recent work removes 3D labels: OVM3D-Det \citep{huang2024ovm3d} trains on pseudo-LiDAR boxes, Just Add Geometry \citep{goel2025justadd} lifts 2D masks without training, and \citet{deniz2026ov3d} pair SAM~3 with DVGT-2 or LiDAR and note that partial visibility pulls a centre towards the visible surface.
OVMono3D \citep{yao2024ovmono3d}, DetAny3D \citep{zhang2025detany3d} and 3D-MOOD \citep{yang20253dmood} are trained open-vocabulary detectors; Section~\ref{sec:comparator} compares with OVMono3D's lifting head.

\paragraph{Scale and bias of metric depth.}
Monocular models now predict metric depth directly \citep{hu2024metric3dv2,piccinelli2025unidepthv2,wang2025moge2,lin2025da3}.
Earlier work recovers one scale per image or sequence, from the camera height \citep{song2014robust,mccraith2020calibrating,elazab2025gamma,wagstaff2020scale} or from object-size priors \citep{yang2026unimetric}, or rescales with sparse 3D points \citep{marsal2024rescaling,huang2026drivingdepth}; GVDepth \citep{koledic2024gvdepth} trains a network on the vertical image position over a known ground plane.
We use the ground only to read the bias of a frozen model, which varies with distance \emph{inside} an image.
The closest earlier report is in the appendix of \citet{parikh2026physwam}, who remove a distance-dependent bias of a LiDAR-prompted geometry model with a function of log depth fitted on LiDAR.
We find such a curve in five further models, show that it depends on the rig, and read it without labels.

\paragraph{Errors that offset each other.}
CHARM3R \citep{kumar2025charm3r} observes that, when the camera height changes, the errors of regressed depth and of ground-based depth move in opposite directions, and averages the two estimates inside a trained detector.
Our two errors are not two estimators but two terms inside one lifted estimate: they cancel without anyone having designed it, the sign of the net error changes with the depth model, and we correct each term instead of averaging.

\paragraph{Surface, centre and time.}
That a sensor sees only the visible surface is known in LiDAR detection \citep{baek2025align} and in trained monocular detectors \citep{kim2022objectcentric,zhang2026monopca}, whose accuracy is limited by localization error \citep{ma2021delving}; our step 3 applies the same geometry to masks lifted with a frozen depth model.
MonoSOWA \citep{skvrna2025monosowa} and PLOT \citep{lee2025plot} aggregate the points of an object over frames to build labels for training a detector; our optional step 4 fuses lifted centres of static objects and trains nothing.
ReVar3R \citep{mahdi2026revar3r} notes that uncertainty read from perturbed inputs does not detect stable systematic bias, the kind studied here (further work: Supplementary~\ref{supp:related}).

\section{Two errors along the line of sight}
\label{sec:errors}

\subsection{Setup and notation}
\label{sec:setting}

\paragraph{Task, metric and pipeline.}
We follow the nuScenes detection benchmark \citep{caesar2019nuscenes}.
Its mean average precision (mAP) depends only on the class, the score and the box centre seen from above: a detection is correct if its centre lies within a match radius (0.5, 1, 2 or 4\,m) of a ground-truth centre of the same class.
Size and heading do not enter, so this paper is about placing the centre.
We reproduce the pipeline of \citet{deniz2026ov3d}: SAM~3 is prompted with the class names, a depth model gives the 3D points under each mask, and the published camera pipeline places the box at the \emph{median} of these points; the published LiDAR pipeline uses the LiDAR points inside the mask and a per-class box-fitting rule (settings in Supplementary~\ref{app:impl}).

\paragraph{Notation.}
In the bird's-eye view, a detection has a unit direction $\mathbf{u}$ from the camera at $\mathbf{o}$ towards the object and a distance $r$ along it; every centre estimate is $\mathbf{c} = \mathbf{o} + r\,\mathbf{u}$.
Errors in $r$ act along the line of sight, errors in $\mathbf{u}$ sideways.

\subsection{The gap is a distance error}
\label{sec:gap}
We first measure what separates the published camera and LiDAR pipelines on the 150 nuScenes validation scenes, with DVGT-2 as the depth model.
Our runs give 0.210 and 0.279 mAP, close together at a match radius of 4\,m (AP 0.406 against 0.429) and far apart at 0.5\,m (0.033 against 0.141).
To see which part of the position is wrong, we replace one quantity by its true value in every detection with a ground-truth box of its class within 4\,m (Supplementary~\ref{supp:bias}).
The true distance along the predicted direction adds 0.135 mAP \ci{0.128, 0.141}, twice the gap to LiDAR, and the true direction adds 0.011.
The true scale of every frame adds only 0.004, so the error is not one wrong scale per image.

\subsection{Metric depth models have a range bias}
\label{sec:bias}

Let $\hat r$ be the distance from the camera to a 3D point predicted by a depth model and $r$ the true distance.
The typical log ratio of the two at true distance $r$ is the model's \emph{range bias}:
\begin{equation}
b(r) = \operatorname{median}\Big[\log \frac{\hat r}{r}\Big].
\label{eq:bias}
\end{equation}
A value $b=0.10$ means the model reads that distance 10.5\% too far.
A single scale error would be a constant $b$; we find a curve.
We measure $b(r)$ against LiDAR, pixel by pixel, with no masks or boxes involved: in ten distance bins from 3 to 60\,m we take the median log ratio over all pixels hit by a LiDAR point, first per keyframe and then over the keyframes.

\begin{figure}[t]
\centering
\includegraphics[width=\figBiasW]{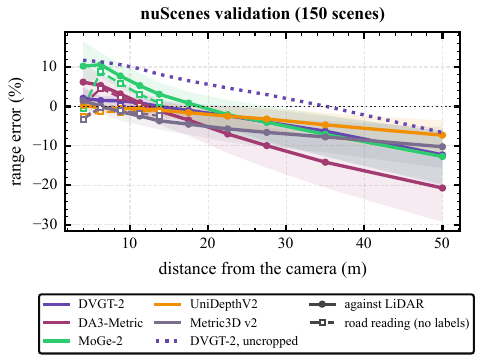}
\caption{Range bias of five metric depth models on the nuScenes validation set. Solid: against LiDAR, pixel by pixel (line: median over the keyframes; band: their middle half). Dashed: the label-free road reading of Eq.~\ref{eq:roadbias}, up to 15\,m. Dotted: DVGT-2 given whole resized images instead of the crops it was trained on (Section~\ref{sec:check}).}
\label{fig:bias}
\end{figure}

On the 150 validation scenes (Figure~\ref{fig:bias}) all five models compress range, reading near things too far relative to far things, by different amounts.
DVGT-2 and UniDepthV2 stay within about 2\% up to 20\,m and read 12\% and 7\% too near beyond 40\,m; MoGe-2 and DA3-Metric go from $+6$ to $+10\%$ near the vehicle to $-13$ to $-21\%$ beyond 40\,m; Metric3D~v2 goes from $+1\%$ to $-10\%$.
The preparation of the image matters as well: from whole resized images DVGT-2 reads 10 to 12\% too far within 12\,m.
Measured likewise on Argoverse~2, PandaSet and TruckScenes (20, 40 and 43 scenes; Supplementary~\ref{supp:rigs}), the four single-image models have other curves, so the curve is a property of the model, its input \emph{and} the camera rig.
Near the vehicle it is stable across keyframes (DVGT-2: middle half within 0.01 to 0.025 of the median below 15\,m).

\subsection{Depth maps see the surface, not the centre}
\label{sec:surface}
We measure the offset with the LiDAR points under each mask, whose distances are exact, on the 20 tuning scenes of Section~\ref{sec:setup}, for every vehicle mask with a score of at least 0.3 on a true box of its class (7{,}911 masks; Supplementary~\ref{supp:cancel}).
The median lifted point lies 1.32\,m in front of the box centre (1.31\,m for cars, 1.52\,m for trucks, 2.72\,m for buses).
Thin objects have little offset: 0.25\,m for motorcycles and at most 0.05\,m for pedestrians, bicycles and cones.

\subsection{The two errors can cancel}
\label{sec:cancel}

Let $r_s$ be the true distance to the visible surface of an object and $d$ the distance from that surface to the centre along the line of sight.
The true centre is at $r_s+d$; the camera pipeline reports $r_s\,e^{b(r_s)}$.
Its error along the line of sight is
\begin{equation}
\text{error} \;=\; \underbrace{r_s\big(e^{b(r_s)}-1\big)}_{\text{depth bias}} \;-\; \underbrace{d}_{\text{surface offset}} .
\label{eq:two_errors}
\end{equation}
The two terms offset each other when the model reads too far and add up when it reads too near.
At 15\,m a bias of $+7\%$ is about one metre, close to the surface offset of a car, so the two nearly cancel; a pedestrian has almost none, and nothing cancels (Figure~\ref{fig:cancel}).
Equation~\ref{eq:two_errors} makes three predictions: (i) a model that reads too far places vehicles well and thin objects badly, an unbiased model the opposite; (ii) where the two terms have opposite signs, correcting one alone can make a class worse; (iii) after correcting both, the accuracy no longer depends on the bias.

\subsection{The cancellation on real detections}
\label{sec:check}

\begin{table}[t]
\centering
\footnotesize
\setlength{\tabcolsep}{1.9pt}
\gltab
\begin{tabular}{lrrrrrrr}
\gltop
\glheadrow & & \multicolumn{3}{c}{\hd{Published rule}} & \multicolumn{3}{c}{\hd{After steps 1--3}} \\
\glspanii{3-5}{6-8}
\glheadrow \hd{Geometry} & \hd{Bias} & \hd{Car} & \hd{Truck} & \hd{Pedestr.} & \hd{Car} & \hd{Truck} & \hd{Pedestr.} \\
\glmid
DVGT-2, uncr. & +8\% & \best{$-$0.02} & \best{$-$0.46} & +0.88 & +0.06 & $-$0.14 & +0.20 \\
MoGe-2 & +3\% & $-$0.95 & $-$1.20 & +0.19 & $-$0.45 & $-$0.54 & $-$0.12 \\
DVGT-2 & 0\% & $-$1.02 & $-$1.39 & +0.16 & $-$0.11 & $-$0.34 & +0.09 \\
UniDepthV2 & $-$1\% & $-$1.24 & $-$1.57 & +0.13 & $-$0.22 & $-$0.46 & +0.11 \\
DA3-Metric & $-$1\% & $-$1.34 & $-$1.64 & +0.12 & $-$0.61 & $-$0.85 & +0.01 \\
Metric3D v2 & $-$4\% & $-$1.43 & $-$1.73 & \best{$-$0.09} & $-$0.27 & $-$0.47 & +0.01 \\
\glthin
LiDAR (exact)$^\dagger$ & 0\% & $-$1.37 & $-$1.57 & $-$0.05 & -- & -- & -- \\
\glbot
\end{tabular}
\caption{The cancellation on real detections: median distance error in metres (positive: too far) over all detections with a true box of their class within 4\,m, for the published camera pipeline (prediction (i)) and after the per-frame correction (prediction (iii)). ``Uncr.'': DVGT-2 given whole resized images instead of the crops it was trained on. ``Bias'': range bias at 10--20\,m, which orders the camera rows. LiDAR shows the surface offset alone. Green: closest to zero among the published camera rows. nuScenes validation (150 scenes); $^\dagger$20 tuning scenes. All classes: Table~\ref{tab:cancel_all}.}
\label{tab:cancel}
\end{table}

Table~\ref{tab:cancel} tests prediction (i) on the published pipeline, before any correction: it gives the median distance error per class on the 150 validation scenes, over all detections with a true box of their class within 4\,m, whatever their score.

\paragraph{One network, two inputs.}
The cleanest test changes the bias and nothing else.
With the same weights, masks, scenes and lifting rule, we run DVGT-2 on the crops it was trained on (centred on the principal point, resized to $512\times288$ pixels) and on whole images resized to the same size (``uncropped'').
From the uncropped images it reads about 8\% too far at 10--20\,m and places cars well and pedestrians badly; from the crops it is unbiased there, and it is the other way round.
Detection by detection, Equation~\ref{eq:two_errors} predicts the median change of all eight classes to about 0.2\,m (cars: $-1.29$\,m predicted, $-1.34$\,m measured; Supplementary~\ref{supp:inputs}).
All other results of this paper use the crops.

\paragraph{Five depth models.}
With the input that its own code prescribes, each of the five models has a bias between $-4$ and $+3\%$ at 10--20\,m, and the errors of cars, trucks and pedestrians follow the order of the biases.
MoGe-2, which reads too far, places cars best and pedestrians worst; Metric3D~v2, which reads too near, places cars worst, and even its pedestrians are too near.
In between, the errors of cars approach the surface offset that exact LiDAR distances show ($-1.37$\,m).
Over the 16 pairs of single-image model and rig, the rank correlation between bias and median error is 0.80 for cars and 0.78 for pedestrians.
No unsigned depth metric shows why the most accurate depth does not place cars best.

\paragraph{Simulation.}
Predictions (ii) and (iii) hold where the truth is known: for 3{,}000 cars and 3{,}000 pedestrians at 5--15\,m, whose sampled surface points are distorted by a bias curve and 5\% range noise per object (Supplementary~\ref{supp:sim}).
With the curve of uncropped DVGT-2, each fix alone lowers the share of cars within 0.5\,m from 37\% to 7\% and 18\%, with that of MoGe-2 from 36\% to 10\% and 25\%; both together raise it to 71\% and 67\%, about the 69\% reached without any bias.
Section~\ref{sec:ablation} tests both on real data.

\section{\method{}: correcting both errors}
\label{sec:method}

\begin{figure*}[t]
\centering
\includegraphics[width=\figMethodW]{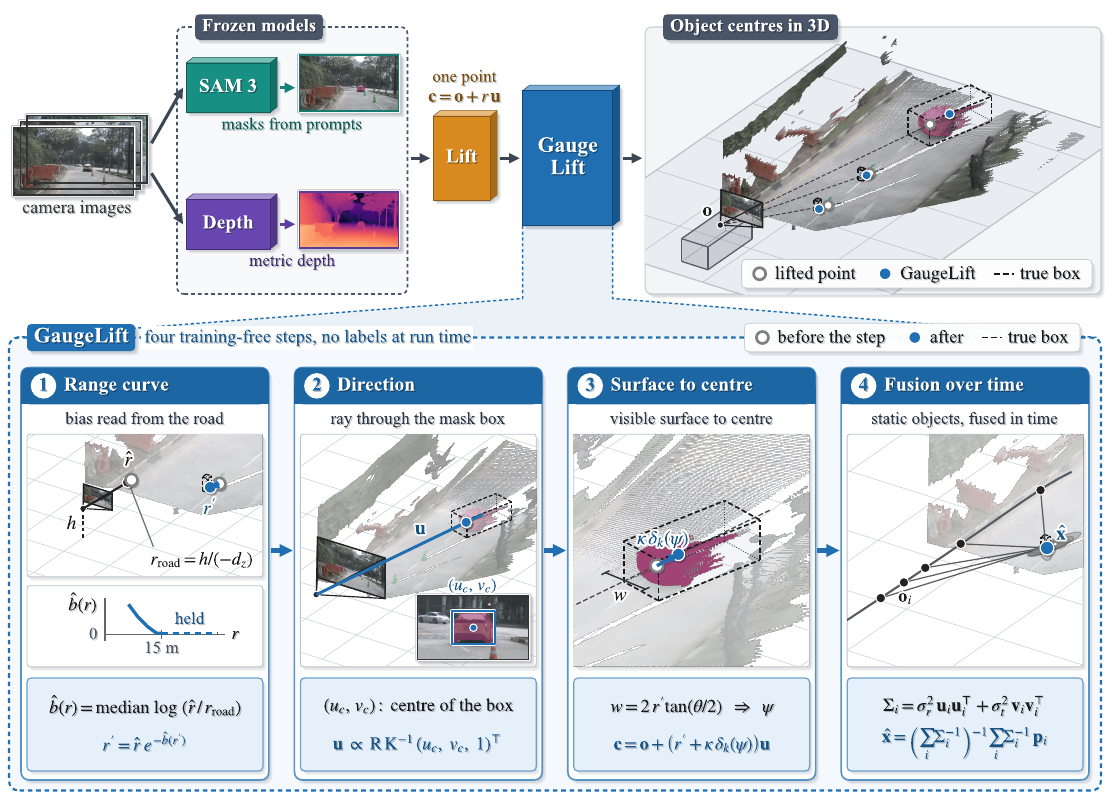}
\caption{\method{} on a real keyframe (depth model: \figOneModel), chosen so that every step is visible. Top: frozen models give masks and depth, lifting places one 3D point per mask, and \method{} corrects where it is placed. Bottom: the three per-frame steps and the optional step 4, all drawn in the same 3D view of the depth model's predicted points (step 4 with five of the 18 sightings of the nearer traffic cone). All of it is measured, except the vehicle body and the block icons; true boxes are for reference. Images: nuScenes~\citep{caesar2019nuscenes}, CC BY-NC-SA 4.0.}
\label{fig:method}
\end{figure*}

The two terms of Eq.~\ref{eq:two_errors} have to be removed together, because removing one alone can make things worse.
\method{} does this for every detection from the mask, the predicted depth and the vehicle's calibration, and it changes only where the box is placed (Figure~\ref{fig:method}).
Three steps act per frame; an optional fourth fuses static objects over time.

\subsection{Step 1: the range correction, without labels}
\label{sec:selfcal}

To read $b(r)$ of Eq.~\ref{eq:bias} without LiDAR and without labels, we use the road as the reference.
The viewing ray of a road pixel meets the road plane at a distance fixed by the calibration: for a camera at height $h$ above the road and a ray whose unit direction has the downward component $-d_z>0$, it is
\begin{equation}
r_{\text{road}} = \frac{h}{-d_z}.
\label{eq:road}
\end{equation}
The depth model predicts a distance $\hat r$ for the same pixel, so the road reads the bias directly,
\begin{equation}
\hat b_{\text{road}}(r) = \operatorname{median}\Big[\log \frac{\hat r}{r_{\text{road}}}\Big],
\label{eq:roadbias}
\end{equation}
over the road pixels whose $r_{\text{road}}$ is close to $r$.
Road pixels are picked from the prediction itself: the predicted point lies less than 0.3\,m above the road plane, and $|\log(\hat r/r_{\text{road}})| < 0.3$.
The reading degrades with distance, because a small error in the assumed pitch or road slope changes $r_{\text{road}}$ more and more (Supplementary~\ref{supp:road}).
We therefore read it up to 15\,m and hold its last value beyond; the result is the curve $\hat b(r)$ that step 1 uses.
It is read once per depth model and camera rig, from the unlabelled frames of the evaluated scenes.

\paragraph{Applying the curve.}
The bias is defined at the true distance, $\hat r = r\,e^{b(r)}$, so the corrected distance solves $r' = \hat r\, e^{-\hat b(r')}$, by fixed-point iteration from $r'=\hat r$.
We use the first iterate; further ones change mAP by less than 0.001 (Table~\ref{tab:negative}).

\paragraph{Other label-free readings.}
Under a wrong scale a static object appears to drift as the vehicle moves, a principle used to calibrate depth sensors from SLAM \citep{teichman2013clams}; the curve under which static objects stand still is a second reading that needs no camera height (Supplementary~\ref{supp:static}).
A third is one scale factor from the same road pixels.
Section~\ref{sec:selfcal_results} evaluates both; every other result uses the road curve.

\subsection{Step 2: direction from the mask}
The published pipeline takes the direction $\mathbf{u}$ of the median 3D point, which blurred object borders pull sideways.
We use the ray through the centre $(u_c, v_c)$ of the mask's box,
\begin{equation}
\mathbf{u} \;\propto\; \mathrm{R}\,\mathrm{K}^{-1}\,(u_c,\, v_c,\, 1)^{\top},
\label{eq:step2}
\end{equation}
where $\mathrm{K}$ holds the intrinsics and $\mathrm{R}$ rotates from the camera to the vehicle; $\mathbf{u}$ is normalized in the bird's-eye view.
For masks cut by the image border we keep the median direction.

\subsection{Step 3: from the visible surface to the centre}
For vehicles we move the point inwards along this ray:
\begin{equation}
\mathbf{c} = \mathbf{o} + \big(r' + \kappa\,\delta_k(\psi)\big)\,\mathbf{u}.
\label{eq:step3}
\end{equation}
$\delta_k(\psi)$ is the distance from the median visible point of a box of class $k$ to its centre when seen at heading $\psi$; it is computed once from a synthetic box of length $L$ and width $W$.
The heading is read from the mask: a mask spanning a horizontal angle $\theta$ has visible width $w = 2r'\tan(\theta/2)$, and for a box $w = L\sin\psi + W\cos\psi$.
The factor $\kappa$ accounts for vehicles not being boxes; it is fixed to 0.5.
For thin classes (pedestrian, motorcycle, bicycle, traffic cone) we remove no offset; because their masks pick up background at the borders, we take the 25th percentile of the distances under the mask instead of the median.

\subsection{Optional step 4: static objects over time}
\label{sec:step4}
Steps 1--3 remove the two stable errors of a single frame; what remains is scatter, which several frames can reduce for objects that do not move.
The per-frame error of a centre is long along its viewing ray and short across it, so we model a sighting $i$ with centre $\mathbf{p}_i$ as a Gaussian with covariance
\begin{equation}
\Sigma_i = \sigma_{r,i}^2\,\mathbf{u}_i\mathbf{u}_i^{\top} + \sigma_{t,i}^2\,\mathbf{v}_i\mathbf{v}_i^{\top},
\label{eq:cov}
\end{equation}
where $\mathbf{v}_i \perp \mathbf{u}_i$ and both standard deviations grow linearly with distance ($\sigma_r = 0.3 + 0.07\,r$ and $\sigma_t = 0.15 + 0.01\,r$ metres, read from the per-frame errors on development scenes).
As the vehicle drives past a parked car, the rays to it come from different directions, and their long axes cross at the car.
Fusing the sightings of one static object,
\begin{equation}
\hat{\mathbf{x}} = \Big(\sum_i \Sigma_i^{-1}\Big)^{-1} \sum_i \Sigma_i^{-1}\,\mathbf{p}_i,
\label{eq:fuse}
\end{equation}
pins down the distance that no single frame gives.
Sightings are grouped without labels by a $\chi^2$ test on their distance under these covariances, and a group stays untouched if its sightings do not agree on one place or if a constant-velocity fit explains them clearly better (Supplementary~\ref{app:procedure}).
The step uses later keyframes and so suits offline use such as labelling; Section~\ref{sec:negative} tests an online variant.

\paragraph{What \method{} needs.}
\method{} needs the intrinsics, pose and height of each camera and, for step 4, the vehicle's motion; where the calibration does not give the height of the road, we read that one constant per rig from LiDAR.
Nothing is trained, and no labels are needed when it runs, but labels entered its design: the class-average vehicle sizes are those of \citet{deniz2026ov3d}, and the two scalars of step 3 and the noise model and rule of step 4 were chosen on labelled development scenes (Section~\ref{sec:setup}).
We therefore call only the range correction label-free.
On the CPU, steps 1--3 take 17 to 19\,ms per keyframe, no more than the published rule, and step 4 about 2\,s per scene (Supplementary~\ref{app:impl}).

\section{Experimental setup}
\label{sec:setup}

\paragraph{Data.}
The main results are on the nuScenes validation set \citep{caesar2019nuscenes} (150 scenes, 6{,}019 keyframes, six cameras), processed only after the method had been fixed.
All choices were made on 40 training scenes, the \emph{development} scenes: 20 \emph{tuning} scenes served for every choice, and 20 \emph{confirmation} scenes were first scored after the choices of steps 1--3 had been written down.
Three further datasets test other camera rigs: Argoverse~2 \citep{wilson2023argoverse2} (20 validation logs, seven cameras), PandaSet \citep{xiao2021pandaset} (40 sequences, six cameras) and MAN TruckScenes \citep{fent2024truckscenes} (43 scenes, four cameras 2.1\,m above the road); nothing in steps 1--3 was tuned on them, and our expectations were written down before any result (Supplementary~\ref{app:scenes}).
The rule of step 4 was revised after the confirmation scenes and Argoverse~2 had been scored, so both are development data for it (Supplementary~\ref{supp:step4}).

\paragraph{Depth models.}
We use DVGT-2 \citep{zuo2026dvgt2}, the multi-view model of the published pipeline, and four single-image models: DA3-Metric \citep{lin2025da3}, UniDepthV2 \citep{piccinelli2025unidepthv2}, MoGe-2 \citep{wang2025moge2} and Metric3D~v2 \citep{hu2024metric3dv2}.
All are frozen, with public weights, and each gets the input that its own code prescribes, DVGT-2 the crops of Section~\ref{sec:check}.
DVGT-2 is run on nuScenes only, and it alone lists nuScenes as training data; the other four list Argoverse~2, DA3-Metric and Metric3D~v2 also PandaSet, and none lists TruckScenes (Supplementary~\ref{supp:pretrain}).

Every setting of steps 1--3 was chosen with DVGT-2 and kept for the other models and datasets.
At that time DVGT-2 received whole resized images; we found the missing crop only after the validation set had been scored.
We then repeated its runs with the crop, because it is the input the model was trained on, and changed nothing else; the first runs are the input experiment of Section~\ref{sec:check}.

\paragraph{Baseline and its reproduction.}
The baseline is the published camera pipeline on the same masks and the reference the published LiDAR pipeline; both are re-implemented from the description of \citet{deniz2026ov3d}, whose code is not public.
Our camera run scores above the reported number, 0.210 mAP against 0.183, and our LiDAR run below it, 0.279 against 0.298.
The description does not say how the images of DVGT-2 are prepared, and this matters: without the crop our camera run scores 0.139 (Supplementary~\ref{supp:repro}).
All gains are thus between our own runs on identical masks.

\paragraph{Statistics.}
Scenes are the unit of all statistics: intervals are 95\% percentile intervals of a paired bootstrap over scenes (at least 2{,}000 resamples per mAP difference in the tables), and a difference is \emph{clear} when its interval excludes zero.

\section{Results}
\label{sec:results}

\subsection{Correcting both errors}
\label{sec:main}

\begin{table*}[t]
\centering
\small
\setlength{\tabcolsep}{2.3pt}
\gltab
\begin{tabular}{ll c >{\columncolor{oursblue}}c c c >{\columncolor{oursblue}}c c c}
\gltop
\glheadrow \hd{Data} & \hd{Geometry} & \hd{Published} & \hd{Steps 1--3} & \hd{Gain of steps 1--3} & \hd{Won} & \hd{+ step 4} & \hd{Gain of step 4} & \hd{mATE (m)} \\
\glmid
\multirow{6}{*}{\shortstack[l]{nuScenes\\validation\\(150 scenes)}} & DVGT-2 & 0.210 & 0.238 & \up{+0.028} \ci{0.024, 0.032} & 138/150 & 0.266 & \up{+0.028} \ci{0.023, 0.034} & 0.92 $\rightarrow$ 0.74 \\
 & DA3-Metric & 0.171 & 0.197 & \up{+0.026} \ci{0.022, 0.030} & 144/150 & 0.221 & \up{+0.025} \ci{0.020, 0.030} & 0.96 $\rightarrow$ 0.80 \\
 & MoGe-2 & 0.181 & 0.205 & \up{+0.024} \ci{0.020, 0.027} & 120/150 & 0.234 & \up{+0.029} \ci{0.024, 0.034} & 0.95 $\rightarrow$ 0.79 \\
 & UniDepthV2 & 0.217 & 0.256 & \best{+0.039} \ci{0.036, 0.043} & 146/150 & 0.286 & \up{+0.030} \ci{0.024, 0.035} & 0.93 $\rightarrow$ 0.73 \\
 & Metric3D v2 & 0.222 & \best{0.258} & \up{+0.036} \ci{0.031, 0.041} & 126/150 & \best{0.286} & \up{+0.028} \ci{0.023, 0.034} & 0.92 $\rightarrow$ 0.74 \\
 & LiDAR (ref.) & 0.279 & 0.318 & \up{+0.039} \ci{0.028, 0.049} & 116/150 & -- & -- & 0.60 $\rightarrow$ 0.66 \\
\glthin
\multirow{5}{*}{\shortstack[l]{Argoverse 2\\(20 scenes)}} & DA3-Metric & 0.221 & 0.253 & \up{+0.032} \ci{0.019, 0.047} & 20/20 & 0.284 & \up{+0.031} \ci{0.013, 0.048} & 0.95 $\rightarrow$ 0.75 \\
 & MoGe-2 & 0.175 & 0.242 & \best{+0.067} \ci{0.046, 0.084} & 20/20 & 0.260 & \up{+0.018} \ci{0.002, 0.029} & 0.96 $\rightarrow$ 0.75 \\
 & UniDepthV2 & 0.228 & 0.259 & \up{+0.031} \ci{0.024, 0.049} & 20/20 & \best{0.289} & \up{+0.029} \ci{0.015, 0.045} & 0.91 $\rightarrow$ 0.71 \\
 & Metric3D v2 & 0.209 & \best{0.262} & \up{+0.054} \ci{0.007, 0.074} & 19/20 & 0.286 & \up{+0.024} \ci{0.005, 0.046} & 0.97 $\rightarrow$ 0.77 \\
 & LiDAR (ref.) & 0.388 & 0.364 & $-$0.024 \ci{$-$0.066, 0.003} & 5/20 & -- & -- & 0.44 $\rightarrow$ 0.60 \\
\glthin
\multirow{5}{*}{\shortstack[l]{PandaSet\\(40 scenes)}} & DA3-Metric & 0.189 & \best{0.212} & \best{+0.023} \ci{0.016, 0.032} & 36/40 & 0.245 & \up{+0.034} \ci{0.014, 0.069} & 0.90 $\rightarrow$ 0.80 \\
 & MoGe-2 & 0.163 & 0.169 & +0.006 \ci{$-$0.006, 0.017} & 31/40 & 0.206 & \up{+0.037} \ci{0.020, 0.066} & 0.93 $\rightarrow$ 0.75 \\
 & UniDepthV2 & 0.164 & 0.171 & +0.007 \ci{$-$0.012, 0.028} & 36/40 & 0.218 & \up{+0.046} \ci{0.026, 0.065} & 0.94 $\rightarrow$ 0.73 \\
 & Metric3D v2 & 0.193 & 0.209 & \up{+0.016} \ci{0.007, 0.032} & 36/40 & \best{0.258} & \up{+0.049} \ci{0.019, 0.086} & 0.97 $\rightarrow$ 0.72 \\
 & LiDAR (ref.) & 0.324 & 0.348 & +0.024 \ci{$-$0.018, 0.034} & 13/40 & -- & -- & 0.54 $\rightarrow$ 0.69 \\
\glbot
\end{tabular}
\caption{Main results (mAP), with the same SAM~3 masks in every row. ``Published'': our run of the rule of \citet{deniz2026ov3d}, who report 0.183 for DVGT-2 and 0.298 for LiDAR on the validation set. Blue: \method{}; for LiDAR, steps 2--3 only. ``Won'': scenes in which steps 1--3 beat the published rule. The gain of step 4 is measured against steps 1--3. mATE: translation error of true positives, published $\rightarrow$ all steps shown. Green: best camera value per dataset, or a gain clearly above zero. Intervals: 95\% over scenes.}
\label{tab:main}
\end{table*}

Table~\ref{tab:main} compares the published pipeline with \method{} on identical masks, for every depth model on the validation set, Argoverse~2 and PandaSet.
On the validation set the per-frame correction, steps 1--3, raises mAP by 0.024 to 0.039 for the five depth models, with every interval above zero and 120 to 146 of the 150 scenes won.
The optional step 4 adds $+0.025$ to $+0.030$, for totals of $+0.051$ to $+0.069$.
The two parts act at different match radii: for every model steps 1--3 gain most at 4\,m and step 4 at 0.5\,m ($+0.054$ and $+0.048$ AP for DVGT-2).
The translation error of true positives falls by 0.04 to 0.10\,m after steps 1--3 and by 0.16 to 0.20\,m after step 4 (Supplementary~\ref{supp:gain}).
With full boxes and the official development kit, run for four of the models, NDS rises by 0.052 to 0.076 with step 4 (Table~\ref{tab:nds}).

\paragraph{Against the reported numbers.}
With DVGT-2, for which 0.183 mAP is reported, \method{} reaches 0.238 per frame and 0.266 with step 4.
The best camera pipelines, UniDepthV2 and Metric3D~v2 (both 0.286 with step 4), are close to the 0.298 reported for LiDAR and level with our LiDAR run (0.279 \ci{0.264, 0.294}), but stay below LiDAR given our steps 2--3 (0.318).
This holds for mAP only: the reported camera run has smaller translation, heading and velocity errors than ours (Table~\ref{tab:nds}).

\subsection{Which correction carries the gain}
\label{sec:ablation}

\begin{table}[t]
\centering
\small
\setlength{\tabcolsep}{1.6pt}
\gltab
\begin{tabular}{lccccc}
\gltop
\glheadrow & \hd{DVGT-2} & \hd{DA3} & \hd{MoGe-2} & \hd{UniD.} & \hd{M3D} \\
\glmid
Published & 0.210 & 0.171 & 0.181 & 0.217 & 0.222 \\
\glthin
Step 1 (range) & \down{$-$0.003} & \up{+0.003} & \up{+0.004} & +0.000 & \up{+0.006} \\
Step 2 (dir.) & \up{+0.002} & \up{+0.001} & \up{+0.001} & \up{+0.001} & \up{+0.001} \\
Step 3 (surf.) & \up{+0.029} & \up{+0.021} & \up{+0.020} & \up{+0.036} & \up{+0.024} \\
Steps 1 + 2 & $-$0.002 & \up{+0.003} & \up{+0.005} & +0.001 & \up{+0.008} \\
Steps 2 + 3 & \up{+0.031} & \up{+0.022} & \up{+0.021} & \up{+0.038} & \up{+0.027} \\
Steps 1--3 & \up{+0.028} & \up{+0.026} & \up{+0.024} & \up{+0.039} & \up{+0.036} \\
\ours Steps 1--4 & \textbf{+0.056} & \textbf{+0.051} & \textbf{+0.053} & \textbf{+0.069} & \textbf{+0.064} \\
\glbot
\end{tabular}
\caption{Ablation on the nuScenes validation set: change in mAP against the published pipeline for each combination of the per-frame steps (DA3: DA3-Metric, UniD.: UniDepthV2, M3D: Metric3D~v2). Green: clearly above zero. Blue: full method.}
\label{tab:ablation}
\end{table}

Table~\ref{tab:ablation} takes the per-frame correction apart on the validation set.
The bias of all five models is at most 4\% at 10--20\,m there, and step 3 carries the gain: alone it gives $+0.020$ to $+0.036$, step 1 alone $-0.003$ to $+0.006$ and step 2 at most $+0.002$.
The two scalars are not critical: for DVGT-2, $\kappa$ of 0.75 or 1 changes mAP by at most 0.004, $\kappa$ of 0.25 costs 0.013, and the 25th percentile is worth 0.005 (Table~\ref{tab:negative}).

\paragraph{Prediction (ii).}
The small effect of step 1 hides opposite changes.
MoGe-2 reads too far up to about 19\,m, and removing this bias alone lowers the AP of cars, trucks and buses ($-0.017$, $-0.007$, $-0.003$) while it raises that of pedestrians, bicycles, traffic cones and barriers ($+0.007$ to $+0.025$, all clear).
Over the 17 pairs of depth model and rig, step 1 alone moves the AP of vehicles in the direction that the sign of its curve predicts in 15.
Uncropped DVGT-2 shows the full cancellation: shifting the centre alone lowers the AP of cars ($-0.033$), removing the bias alone lowers that of trucks and buses ($-0.015$ and $-0.030$, all clear), and both together raise all three ($+0.064$, $+0.032$, $+0.087$; Supplementary~\ref{supp:single}).

\paragraph{Prediction (iii).}
The two inputs of DVGT-2 show whether the corrected accuracy still depends on the bias.
Under the published rule they are 1.00\,m apart for the median car, 0.71\,m for the median pedestrian and 0.070 in mAP; after steps 1--3 it is 0.17\,m, 0.11\,m and 0.025 (Table~\ref{tab:cancel}; Supplementary~\ref{supp:inputs}).
The prediction holds only in part: about a third of the difference in mAP remains, and with the five models, whose biases are close to begin with, cars and trucks stay 0.1 to 0.9\,m too near and about as far apart as before.

\subsection{Other camera rigs}
\label{sec:rigs}

On the three other rigs the four single-image models run with unchanged code, scalars and vehicle sizes; only the road curve is read anew for each rig (Table~\ref{tab:main}; every step and TruckScenes in Tables~\ref{tab:ablation_all} and~\ref{tab:main_all}).
Some are strongly biased there, and the step that carries the gain changes with the bias: step 3 alone gives more than step 1 alone in 12 of the 14 pairs of model and rig whose bias at 10--20\,m is within 3.5\%, and step 1 gives more in the other three (4.7 to 14.4\%).

\paragraph{Argoverse~2 (20 logs).}
Steps 1--3 improve all four models clearly, in 19 or 20 of the 20 logs ($+0.031$ to $+0.067$).
UniDepthV2 and DA3-Metric are within about 4\% of LiDAR and gain from step 3.
MoGe-2 reads 3 to 10\% too near beyond 12\,m and gains $+0.047$ from step 1 alone and $+0.067$ from steps 1--3; Metric3D~v2 reads 4 to 6\% too near at all distances and owes $+0.043$ of its $+0.054$ to step 1.

\paragraph{PandaSet (40 sequences).}
This is the weakest case: the gain is clear only for the two models trained on this dataset (DA3-Metric $+0.023$, Metric3D~v2 $+0.016$).
All four models are within 5\% of LiDAR beyond 5\,m there, and step 1 alone costs 0.002 to 0.008.
Step 4 adds $+0.018$ to $+0.049$ on Argoverse~2 and PandaSet, clearly for every model; on neither does a camera pipeline reach LiDAR.

\paragraph{TruckScenes (43 scenes).}
No model lists this dataset as training data, and three of our four expectations held (Supplementary~\ref{supp:truck}): steps 1--3 raise the mAP of all four models ($+0.006$ to $+0.048$, clearly for three), step 1 alone gives a large gain only to the two models that are strongly biased there ($+0.035$ and $+0.043$), and step 4 adds little ($+0.005$).
The fourth failed: the road reading shows only 51 to 71\% of the bias of those two models.

\subsection{The range correction examined}
\label{sec:selfcal_results}

On the validation set the road reading is within 0.03 of every model's LiDAR curve at 5 to 15\,m and 0.03 to 0.10 below it at 3 to 5\,m (Figure~\ref{fig:bias}).
It is only as good as the calibration: assuming the camera 5\,cm too high or pitched by $-0.3^\circ$ costs DVGT-2 0.023 and 0.041 mAP (Supplementary~\ref{supp:road}).

\paragraph{A curve or one scale factor.}
The simplest alternative is one scale factor per model and rig, read from the same road pixels (Table~\ref{tab:scale}).
On the validation set it is clearly worse for DA3-Metric and MoGe-2 ($-0.018$ and $-0.019$), whose bias falls with distance and changes sign at about 12 and 19\,m, and the same for UniDepthV2.
It is better by 0.002 \ci{0.001, 0.003} for DVGT-2, which needs no correction near the vehicle, and by 0.013 \ci{0.009, 0.016} for uncropped DVGT-2, whose large bias on objects is nearly flat out to 30\,m.
A flat bias is served by one factor, a changing one needs the curve; a rule that chooses between them is future work (Supplementary~\ref{supp:scale}).

\paragraph{Other references for the curve.}
A curve measured with LiDAR over the whole scene does worse than the label-free road reading (DVGT-2, validation set: $-0.017$ \ci{$-$0.021, $-$0.014}), because objects read farther than a scene curve predicts (Supplementary~\ref{supp:scene}).
The static-world reading of Section~\ref{sec:selfcal} agrees with the LiDAR bias under the masks within 0.03 up to 30\,m for the four models it was run with, closer than the road reading, but as the curve of step 1 it gives the same mAP (within 0.001; Supplementary~\ref{supp:static}).

\subsection{A trained lifting head}
\label{sec:comparator}

As a learned alternative we give our SAM~3 boxes to OVMono3D-LIFT \citep{yao2024ovmono3d}, whose head was trained on a benchmark that includes nuScenes images and also uses the depth of UniDepthV2 (Table~\ref{tab:ovm}).
It reaches 0.183 mAP on the nuScenes validation set, below the published median rule with the same depth model (0.217) and the per-frame correction (0.256; the head wins 10 of 150 scenes), and 0.181 on Argoverse~2, against 0.228 and 0.259.
On PandaSet and TruckScenes its distances are far too short, possibly an effect of our integration, so we draw no conclusion there.
This is one head, not a benchmark of trained detectors.

\subsection{What is left}
\label{sec:negative}

On the validation set the masks would allow DVGT-2 0.406 mAP if every matched centre were exact.
The two errors are the systematic part of the distance error, not most of it: for the four models analysed, removing both takes away 22 to 44\% of the squared error of vehicles along the line of sight, and a median error of 0.7 to 0.9\,m remains (Supplementary~\ref{supp:single}).
What remains is scatter from object to object rather than from image to image: for DVGT-2 even the true scale of every frame gains only 0.004, and the classic single-image cues, apparent size and ground contact \citep{koledic2024gvdepth}, lower mAP (Supplementary~\ref{supp:alt}).
Step 4 reduces the scatter for static objects only: it finds them within 1\,m 0.06 to 0.08 more often and objects faster than 2\,m/s 0.02 to 0.06 less often.
Grouping without labels limits its gain ($+0.028$ for DVGT-2, $+0.036$ with perfect grouping), and run online it keeps about a third (\stepFourOnline; Supplementary~\ref{supp:step4}).

\section{Discussion and limitations}
\label{sec:limits}
Supervised detectors remain far ahead (0.60 to 0.67 mAP; Table~\ref{tab:nds}), and the per-frame gain on nuScenes is moderate and comes mostly from step 3.
In none of the 17 pairs of model and rig is the bias large enough to hide the whole surface offset of cars; the full cancellation shows only with the uncropped input and in simulation.
The range correction, the weakest part, changes mAP on nuScenes by only $-0.004$ to $+0.009$ on top of steps 2 and 3, needs a known camera height over a roughly flat road, and reads only part of a large bias on a truck rig.
\method{} places centres only, with class-average sizes and two scalars chosen with labels, and step 4 is offline and costs fast objects (Supplementary~\ref{supp:step4},~\ref{supp:limits}).

\section{Conclusion}
A training-free camera pipeline misplaces objects along the line of sight, and the misplacement has a structure: the signed range bias of the depth model and the offset between visible surface and centre can hide each other, so that a biased model looks accurate on one class and an accurate model poor on it.
Such a bias need not lie in the model: one missing image crop shifted it by eight points, and the errors of cars did not show it.
The two therefore have to be measured with their sign, per class, and corrected together, which \method{} does without training.
We suggest reporting metric depth models with their signed bias over distance, per camera rig, and lifted 3D pipelines with signed errors per class.

\label{endmain}\par   
{
    \small
    \bibliographystyle{ieeenat_fullname}
    \bibliography{refs}
}

\clearpage
\appendix
\twocolumn[{\supptitle}]
\section{Procedure and implementation}
\label{supp:A}

\subsection{Notation}
\label{supp:notation}
Table~\ref{tab:notation} lists the symbols of the paper and this supplement.
\begin{table}[H]
\centering
\small
\setlength{\tabcolsep}{4pt}
\gltab
\begin{tabular}{lp{5.4cm}}
\gltop
\glheadrow \hd{Symbol} & \hd{Meaning} \\
\glmid
$\mathbf{o}$, $\mathbf{u}$ & camera position; unit direction to the object (bird's-eye view) \\
$r$, $\hat r$, $r'$ & true, predicted and corrected distance \\
$b(r)$, $\hat b(r)$ & range bias $\operatorname{median}\log(\hat r/r)$ and its label-free reading \\
$h$, $d_z$ & camera height above the road; vertical part of a unit ray \\
$r_{\text{road}}$ & distance at which a ray meets the road plane, $h/(-d_z)$ \\
$r_s$, $d$ & distance to the visible surface; surface-to-centre offset \\
$\theta$, $w$, $\psi$ & horizontal angle of a mask; its width $2r'\tan(\theta/2)$; heading \\
$\delta_k(\psi)$, $\kappa$ & surface-to-centre distance of a box of class $k$; shape factor 0.5 \\
$\mathbf{p}_i$, $\Sigma_i$ & sighting $i$ of an object and its covariance \\
$\sigma_r$, $\sigma_t$ & standard deviations along and across the viewing ray \\
$\hat{\mathbf{x}}$ & fused position of a static object \\
\glbot
\end{tabular}
\caption{Notation of Sections~\ref{sec:errors} and~\ref{sec:method}.}
\label{tab:notation}
\end{table}

\subsection{The procedure}
\label{app:procedure}
This section lists every operation of \method{} in the order in which it runs, with the symbols of Table~\ref{tab:notation}.

\paragraph{Input.}
\method{} takes, for each camera image, the masks of the segmenter with their class $k$ and score, the depth model's 3D points, the camera intrinsics $\mathrm{K}$, the camera's pose on the vehicle and its height $h$ above the road.
Step 4 also takes the vehicle's poses.

\paragraph{Once per depth model and camera rig (step 1).}
\begin{enumerate}\itemsep0pt
\item Take every pixel whose ray points downwards, whose predicted point lies less than 0.3\,m above the road plane, and whose predicted distance $\hat r$ satisfies $|\log(\hat r/r_{\text{road}})| < 0.3$ with $r_{\text{road}} = h/(-d_z)$ (Eq.~\ref{eq:road}).
\item In the distance bins with edges at 3, 5, 7.5, 10, 12.5 and 15\,m take the median of $\log(\hat r / r_{\text{road}})$, first per frame and then over the frames (no labels). The result $\hat b(r)$ is linear between the bin centres and constant outside.
\end{enumerate}

\paragraph{Per detection (steps 1--3).}
\begin{enumerate}\itemsep0pt
\item Distance: $\hat r$ is the bird's-eye-view distance of the median of the mask's points for vehicles and barriers, and the 25th percentile of the points' distances for pedestrians, motorcycles, bicycles and traffic cones.
\item Step 1: $r' = \hat r\,e^{-\hat b(\hat r)}$ (the first iterate of the fixed-point iteration of Section~\ref{sec:selfcal}).
\item Step 2: $\mathbf{u}$ is the direction through the centre of the mask's box (Eq.~\ref{eq:step2}) or, for a mask cut by the image border, the direction of the median point.
\item Step 3, vehicles only: the horizontal angle $\theta$ of the mask gives $w = 2r'\tan(\theta/2)$, and $\delta_k$ is looked up for this $w$ in a table computed for a box with the class-average length $L$ and width $W$. The width $w = L\sin\psi + W\cos\psi$ fits two headings; the table uses the branch from $\psi = 0$ (seen end-on, $w = W$) to $\psi = \arctan(L/W)$ (widest view, $w = \sqrt{L^2 + W^2}$), where $w$ grows with $\psi$, and a $w$ outside this interval takes the value at the nearer end. The centre is $\mathbf{c} = \mathbf{o} + (r' + \kappa\,\delta_k)\,\mathbf{u}$ with $\kappa = 0.5$ (Eq.~\ref{eq:step3}). For a cut mask the median of $\delta_k$ over headings is used.
\item Of duplicates of a class within 2\,m (vehicles), 1\,m (barriers) or 0.5\,m (other classes) the highest score is kept.
\end{enumerate}

\paragraph{Per scene (step 4).}
\begin{enumerate}\itemsep0pt
\item Move the centres scored 0.3 or more into one frame with the vehicle's poses, each with the covariance of Eq.~\ref{eq:cov}.
\item Group them per class, most precise first: a sighting joins the nearest group in Mahalanobis distance if it passes the $\chi^2$ test (two degrees of freedom, 99\%) and the group has none from the same frame; otherwise it starts a group.
\item Leave a group untouched if it has fewer than four sightings, if they do not agree on one place, or if a constant-velocity fit explains them clearly better.
\item Otherwise fuse it (Eq.~\ref{eq:fuse}). Sightings farther than $1.5\,\sigma_{r,i}$ from the fused position along their rays stay where they are; the rest is fused again and takes the fused position.
\end{enumerate}

\subsection{Implementation details}
\label{app:impl}
\paragraph{Masks.}
We run SAM~3 \citep{carion2025sam3} at commit 46957e4 with the official image model and checkpoint in 16-bit floating point, on images resized to $1008\times1008$, with 13 text prompts per image: the ten nuScenes class names plus excavator, bulldozer and flatbed trailer, which are mapped to their parent class.
The detection threshold is 0.05 and the mask threshold 0.5.
Masks with a score below 0.1, or with fewer pixels than a class minimum, are not lifted; the minimum is 244 pixels for vehicles, 50 for traffic cones and 100 for the other classes in a $1600\times900$ image and is scaled with the image area.

\paragraph{Depth models.}
DVGT-2 runs at commit 51cf3f6 on six views at $512\times288$, streaming with a window of four frames.
Its images are prepared with the functions of its training code: each is cropped so that the principal point lies in the centre, resized, and cropped to this size (Section~\ref{supp:inputs}).
A mask that lies wholly outside the crop, 2.3\% of all masks, has no points and gives no box.
The outputs, in units of 10\,m, are converted to metres, and the points are placed with the dataset's vehicle poses.
DA3-Metric (DA3METRIC-LARGE) runs at $504\times280$, with metric depth computed as focal length $\times$ output$/300$.
UniDepthV2 (ViT-L), which is given the camera intrinsics, and MoGe-2 (ViT-L), which is given the horizontal field of view, run at $800\times450$.
On images of another shape these three keep the aspect ratio of the image: $812\times616$ or $616\times812$ on Argoverse~2, and $826\times392$ ($504\times238$ for DA3-Metric) on TruckScenes.
Metric3D~v2 (ViT-L) follows the recipe of its repository: the image is resized into $616\times1064$ with its aspect ratio kept and padded, and the output is rescaled from the canonical focal length of 1000 pixels to that of the image.

\paragraph{Road height.}
On nuScenes the origin of the vehicle frame lies on the road.
The other three calibrations do not give the height of the road, so we measure it once per rig with LiDAR: the most populated 5\,cm height bin among the points 4 to 15\,m from the vehicle, per log, and then the median over the logs.
This constant is the only use of LiDAR in \method{}.

\paragraph{Published LiDAR pipeline.}
We follow the description of \citet{deniz2026ov3d}.
A LiDAR point that projects into a mask is kept if its distance lies within a class tolerance of the median distance in the mask: 1\,m for traffic cones, 1.5\,m for pedestrians, motorcycles and bicycles, 2.5\,m for cars, 4\,m for trucks and construction vehicles, and 6\,m for buses and trailers; barriers are not gated.
Pedestrians, motorcycles, bicycles and traffic cones are placed at the median of the kept points, and barriers are cut into 2.5\,m pieces along their main axis, with one box at the median of each piece.
For vehicles a rectangle is fitted on the ground plane with headings in steps of $3^\circ$; along each of its axes the centre is the midpoint if the observed extent reaches the class size, and otherwise the box is extended to the class size from the edge nearest the sensor.
Below eight points the median replaces the fit, and below three points there is no box.

\paragraph{Evaluation.}
After the removal of duplicates (Supplementary~\ref{app:procedure}) the 500 highest-scoring boxes per frame are kept.
Ground truth follows the nuScenes rules on every dataset: boxes with at least one LiDAR point, up to 50\,m for vehicles, 40\,m for pedestrians, motorcycles and bicycles, and 30\,m for traffic cones and barriers.
On Argoverse~2 and PandaSet we use every fifth frame, which gives the 2\,Hz of the nuScenes and TruckScenes keyframes.
mAP averages over the classes with ground truth: all ten, except on Argoverse~2, whose labels map to eight of them (no construction vehicles and no barriers).
AP follows the nuScenes development kit; our re-implementation, which the bootstrap uses, gives the same mAP on the tuning scenes once score ties are broken and stays within 0.002 of the kit on the validation set.
The bootstrap draws scenes with replacement, 10{,}000 times for the steps and alternatives of DVGT-2 on the validation set (its rows in Tables~\ref{tab:main} and~\ref{tab:ablation}, and Tables~\ref{tab:budget} and~\ref{tab:negative}) and 2{,}000 times for every other mAP difference in the tables.

\paragraph{Order of the experiments.}
After the choices described in Section~\ref{sec:setup} the method was fixed, and the 150 validation scenes were processed with it.
Everything run afterwards left the method unchanged: the constant-scale baseline, the static-world reading and the online version of step 4 on the validation set, the fifth depth model (Metric3D~v2), the trained lifting head, TruckScenes, and the repetition of the DVGT-2 runs with the cropped input (Section~\ref{supp:inputs}).

\paragraph{Compute.}
All experiments run on one RTX 5060 Ti (16\,GB).
SAM~3 takes about 1.1\,s per image, DVGT-2 about 1\,s per keyframe of six images, DA3-Metric, UniDepthV2 and MoGe-2 0.3 to 1.1\,s per keyframe, Metric3D~v2 about 0.6\,s per image, and the trained lifting head about 0.3\,s per image.
\method{} itself runs on the CPU: on the confirmation scenes steps 1--3 take 17 to 19\,ms per keyframe (published rule: 17 to 21\,ms) and step 4 about 2\,s per scene.

\subsection{Scenes}
\label{app:scenes}
Table~\ref{tab:scenes} lists the scenes of every scene set, the number of their keyframes at 2\,Hz and the rule by which they were chosen.
nuScenes, Argoverse~2 and MAN TruckScenes are used under CC BY-NC-SA 4.0; PandaSet is distributed under CC BY 4.0 according to the public mirror that we used.
\begin{table*}[t]
\centering
\small
\setlength{\tabcolsep}{5pt}
\gltab
\begin{tabular}{l r r p{3.45cm} p{6.95cm}}
\gltop
\glheadrow \hd{Scene set} & \hd{Scenes} & \hd{Keyframes} & \hd{How chosen} & \hd{List} \\
\glmid
nuScenes tuning & 20 & 794 & the first 20 of a seeded shuffle of the training scenes in the first archive of the dataset & \scriptsize\raggedright\arraybackslash \mbox{0001}, \mbox{0002}, \mbox{0005}, \mbox{0007}, \mbox{0009}, \mbox{0021}, \mbox{0032}, \mbox{0042}, \mbox{0043}, \mbox{0044}, \mbox{0048}, \mbox{0053}, \mbox{0058}, \mbox{0060}, \mbox{0062}, \mbox{0067}, \mbox{0072}, \mbox{0073}, \mbox{0074}, \mbox{0075} \\
\glthin
nuScenes confirmation & 20 & 792 & the next 20 of the same shuffle & \scriptsize\raggedright\arraybackslash \mbox{0006}, \mbox{0011}, \mbox{0019}, \mbox{0020}, \mbox{0023}, \mbox{0024}, \mbox{0026}, \mbox{0029}, \mbox{0030}, \mbox{0049}, \mbox{0050}, \mbox{0051}, \mbox{0055}, \mbox{0056}, \mbox{0057}, \mbox{0061}, \mbox{0064}, \mbox{0066}, \mbox{0068}, \mbox{0070} \\
\glthin
Argoverse 2 & 20 & 639 & the first 20 logs of the validation split in the order of their identifiers (first 8 characters shown) & \scriptsize\raggedright\arraybackslash \mbox{02678d04}, \mbox{02a00399}, \mbox{04994d08}, \mbox{05fa5048}, \mbox{070bbf42}, \mbox{0aa4e8f5}, \mbox{0b5142c1}, \mbox{0b86f508}, \mbox{0bae3b5e}, \mbox{0c3bad78}, \mbox{0fb7276f}, \mbox{11ba4e81}, \mbox{15ec0778}, \mbox{182ba3f7}, \mbox{185d3943}, \mbox{19350c96}, \mbox{19f53e16}, \mbox{1da4a0aa}, \mbox{1f434d15}, \mbox{201fe83b} \\
\glthin
PandaSet & 40 & 640 & the first 40 sequences in numerical order & \scriptsize\raggedright\arraybackslash \mbox{001}, \mbox{002}, \mbox{003}, \mbox{004}, \mbox{005}, \mbox{006}, \mbox{008}, \mbox{011}, \mbox{012}, \mbox{013}, \mbox{014}, \mbox{015}, \mbox{016}, \mbox{017}, \mbox{018}, \mbox{019}, \mbox{020}, \mbox{021}, \mbox{023}, \mbox{024}, \mbox{027}, \mbox{028}, \mbox{029}, \mbox{030}, \mbox{032}, \mbox{033}, \mbox{034}, \mbox{035}, \mbox{037}, \mbox{038}, \mbox{039}, \mbox{040}, \mbox{041}, \mbox{042}, \mbox{043}, \mbox{044}, \mbox{045}, \mbox{046}, \mbox{047}, \mbox{048} \\
\glthin
TruckScenes & 43 & 1,720 & one scene per log of the validation split, the one with the lowest number (first 8 characters and number shown) & \scriptsize\raggedright\arraybackslash \mbox{0044384a-3}, \mbox{0afa5cb3-3}, \mbox{13f4b71b-3}, \mbox{19d55ce5-1}, \mbox{23160c4b-2}, \mbox{2a8ba568-6}, \mbox{30b0fa9f-10}, \mbox{3195e3bf-13}, \mbox{3f542f89-3}, \mbox{41640f64-13}, \mbox{47d21ae9-8}, \mbox{4e55ee3c-2}, \mbox{538ab15b-5}, \mbox{6be74229-3}, \mbox{6ef44746-4}, \mbox{7174d261-2}, \mbox{7412f997-3}, \mbox{757adc42-3}, \mbox{7d6fe6a0-2}, \mbox{8e4cb917-17}, \mbox{9b7f8b01-1}, \mbox{9db2aaaf-2}, \mbox{a038db09-7}, \mbox{a07c3210-3}, \mbox{a2fd0ce2-1}, \mbox{a47fe070-7}, \mbox{a6a87db5-2}, \mbox{a85ecba6-9}, \mbox{b201f6e7-8}, \mbox{b662852b-9}, \mbox{b8e7da1b-2}, \mbox{bbae3a9a-7}, \mbox{c1b21af2-13}, \mbox{c95d907a-5}, \mbox{ca5494b0-2}, \mbox{cc3bdae2-3}, \mbox{d24a0af6-2}, \mbox{e1dbd50f-27}, \mbox{f123519a-9}, \mbox{f7f816a9-3}, \mbox{fb64d203-5}, \mbox{fc798fa5-2}, \mbox{fdac5b1b-1} \\
\glbot
\end{tabular}
\caption{The scenes behind every result. Each list was fixed before the scenes were evaluated. The nuScenes validation set is the official one (150 scenes, 6{,}019 keyframes).}
\label{tab:scenes}
\end{table*}

\subsection{Training data of the depth models}
\label{supp:pretrain}
Table~\ref{tab:pretrain} lists which of our evaluation datasets each depth model saw in training.
No model lists TruckScenes, so its results are free of this overlap.

\begin{table}[!htb]
\centering
\small
\setlength{\tabcolsep}{3pt}
\gltab
\begin{tabular}{lcccc}
\gltop
\glheadrow \hd{Depth model} & \hd{nuScenes} & \hd{AV2} & \hd{PandaSet} & \hd{TruckSc.} \\
\glmid
DVGT-2 & $\checkmark$ & -- & -- & -- \\
DA3-Metric & -- & $\checkmark$ & $\checkmark$ & -- \\
MoGe-2 & -- & $\checkmark$ & -- & -- \\
UniDepthV2 & -- & $\checkmark$ & -- & -- \\
Metric3D~v2 & test only & $\checkmark$ & $\checkmark$ & -- \\
\glbot
\end{tabular}
\caption{Evaluation datasets that each depth model lists among its training data, according to its paper ($\checkmark$: listed; --: not listed; AV2: Argoverse~2; TruckSc.: TruckScenes). DVGT-2 reports 700 nuScenes scenes for training and 150 for testing, the sizes of the official splits; our tuning and confirmation scenes are training scenes. DA3-Metric names 13 of its 14 training datasets. Metric3D~v2 lists nuScenes as test data only. DVGT-2 is run on nuScenes only.}
\label{tab:pretrain}
\end{table}

\section{The two errors: mechanism and verification}
\label{supp:B}

\subsection{The gap to LiDAR in detail}
\label{supp:bias}
This section gives the numbers behind Section~\ref{sec:gap}, measured on the 150 validation scenes.
Table~\ref{tab:gap} lists the AP of the two published pipelines at every match radius.
Table~\ref{tab:budget} is the error budget: for every detection with a ground-truth box of its class within 4\,m, one quantity is replaced by its true value, and the gain in mAP is set against the gap between the two pipelines.
The tuning scenes give the same picture, with 215\% of the gap from the true distance, 21\% from the true direction and 2\% from the true scale of every frame.
\begin{table}[!htb]
\centering
\small
\setlength{\tabcolsep}{4pt}
\gltab
\begin{tabular}{lcccc}
\gltop
\glheadrow & \multicolumn{4}{c}{\hd{AP at match radius}} \\
\glspan{2-5}
\glheadrow \hd{Geometry (same masks)} & \hd{0.5\,m} & \hd{1\,m} & \hd{2\,m} & \hd{4\,m} \\
\glmid
Camera (DVGT-2) & 0.033 & 0.130 & 0.270 & 0.406 \\
LiDAR & \best{0.141} & \best{0.227} & \best{0.318} & \best{0.429} \\
\glbot
\end{tabular}
\caption{The published camera pipeline finds objects but misplaces them: close to LiDAR at a 4\,m radius, far below it at 0.5\,m. Both rows are our runs of the published rules of \citet{deniz2026ov3d}. nuScenes validation (150 scenes); mAP 0.210 (camera) and 0.279 (LiDAR). Green: best value in each column.}
\label{tab:gap}
\end{table}

\begin{table}[!htb]
\centering
\small
\setlength{\tabcolsep}{3pt}
\gltab
\begin{tabular}{lccc}
\gltop
\glheadrow \hd{DVGT-2 pipeline} & \hd{mAP} & \hd{Gain} & \hd{Share} \\
\glmid
As published & 0.210 & -- & -- \\
+ true distance & 0.344 & \up{+0.135} \ci{0.128, 0.141} & 195\% \\
+ true direction & 0.221 & \up{+0.011} \ci{0.009, 0.012} & 15\% \\
+ true frame scale & 0.214 & \up{+0.004} \ci{0.001, 0.008} & 6\% \\
+ true centre & 0.406 & \up{+0.196} \ci{0.186, 0.206} & 284\% \\
\glthin
LiDAR, published rule & 0.279 & +0.069 & 100\% \\
\glbot
\end{tabular}
\caption{Error budget. Each row replaces one quantity by its true value for detections matched to a ground-truth box within 4\,m; the share is the gain as a part of the gap to LiDAR, so that a share above 100\% puts the camera above LiDAR. ``True centre'' is the ceiling these masks allow. nuScenes validation (150 scenes); intervals are 95\% over scenes.}
\label{tab:budget}
\end{table}

\subsection{Range bias on every camera rig}
\label{supp:rigs}
\begin{figure*}[t]
\centering
\includegraphics[width=0.92\textwidth]{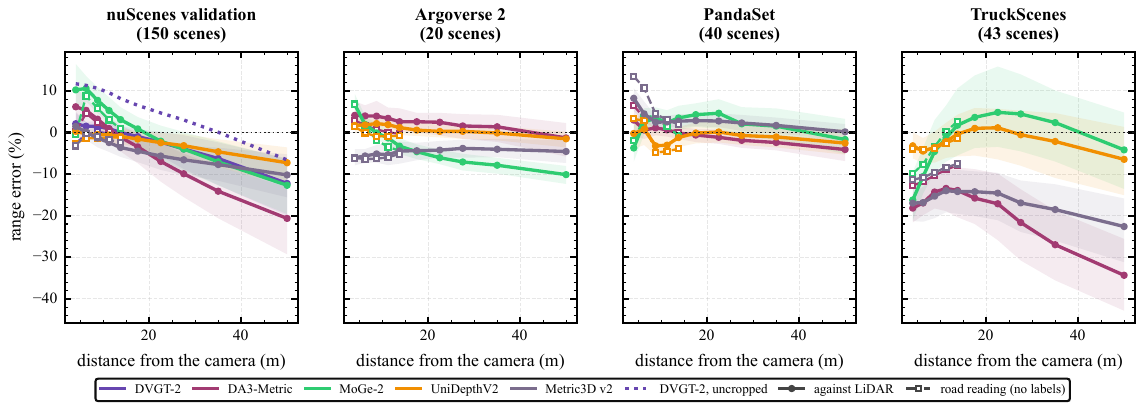}
\caption{Range bias against LiDAR (solid; band: middle half of the keyframes) and the label-free road reading up to 15\,m (dashed) on the four camera rigs. Dotted: DVGT-2 with the uncropped input of Section~\ref{sec:check}. The curve of a model changes with the rig.}
\label{fig:bias_rigs}
\end{figure*}

Table~\ref{tab:bias} and Figure~\ref{fig:bias_rigs} extend Section~\ref{sec:bias} to every camera rig.
The bias is measured in the same way, over all pixels hit by a LiDAR point, on the 150 nuScenes validation scenes, 20 logs of Argoverse~2, 40 sequences of PandaSet and 43 scenes of TruckScenes.
The curve of a model changes with the rig: at 20 to 25\,m, for example, MoGe-2 reads 2\% too near on nuScenes and 6\% too near on Argoverse~2, but 5\% too far on PandaSet and TruckScenes.
\begin{table}[t]
\centering
\small
\setlength{\tabcolsep}{2.4pt}
\gltab
\begin{tabular}{llrrrrr}
\gltop
\glheadrow & & \multicolumn{5}{c}{\hd{Distance from the camera (m)}} \\
\glspan{3-7}
\glheadrow & \hd{Model} & \hd{3--5} & \hd{10--12.5} & \hd{20--25} & \hd{30--40} & \hd{40--60} \\
\glmid
\multirow{6}{*}{\rotatebox{90}{\scriptsize nuScenes}} & DVGT-2 & +2.1 & +0.9 & $-$2.3 & $-$6.3 & $-$12.3 \\
 & DA3-Metric & +6.2 & +0.9 & $-$7.0 & $-$14.1 & $-$20.7 \\
 & MoGe-2 & +10.2 & +5.3 & \best{$-$2.1} & $-$7.1 & $-$12.7 \\
 & UniDepthV2 & \best{+0.3} & \best{$-$0.6} & $-$2.5 & \best{$-$4.6} & \best{$-$7.3} \\
 & Metric3D v2 & +1.4 & $-$2.4 & $-$5.7 & $-$7.7 & $-$10.2 \\
 & DVGT-2, uncropped & +11.7 & +9.6 & +4.7 & +0.1 & $-$6.6 \\
\glthin
\multirow{4}{*}{\rotatebox{90}{\scriptsize AV2}} & DA3-Metric & +4.1 & +3.4 & +2.5 & +1.4 & \best{$-$1.3} \\
 & MoGe-2 & +6.7 & \best{$-$1.3} & $-$6.1 & $-$7.9 & $-$10.1 \\
 & UniDepthV2 & \best{+1.7} & +1.9 & \best{+0.3} & \best{$-$0.1} & $-$1.5 \\
 & Metric3D v2 & $-$6.1 & $-$5.3 & $-$4.2 & $-$4.0 & $-$4.6 \\
\glthin
\multirow{4}{*}{\rotatebox{90}{\scriptsize PandaSet}} & DA3-Metric & +3.0 & \best{+0.6} & $-$1.2 & $-$2.4 & $-$4.1 \\
 & MoGe-2 & $-$3.7 & +2.4 & +4.6 & +1.5 & $-$1.7 \\
 & UniDepthV2 & \best{$-$0.3} & $-$3.0 & \best{+0.1} & \best{$-$1.1} & $-$2.6 \\
 & Metric3D v2 & +8.2 & +2.5 & +2.8 & +1.7 & \best{+0.2} \\
\glthin
\multirow{4}{*}{\rotatebox{90}{\scriptsize TruckSc.}} & DA3-Metric & $-$18.2 & $-$13.5 & $-$17.1 & $-$27.0 & $-$34.3 \\
 & MoGe-2 & $-$16.2 & \best{$-$1.3} & +4.8 & +2.4 & \best{$-$4.2} \\
 & UniDepthV2 & \best{$-$3.2} & $-$2.2 & \best{+1.1} & \best{$-$2.2} & $-$6.5 \\
 & Metric3D v2 & $-$17.0 & $-$14.0 & $-$14.6 & $-$18.5 & $-$22.6 \\
\glbot
\end{tabular}
\caption{Range bias in \% (positive: read too far) against LiDAR at every pixel, per dataset and depth model (AV2: Argoverse~2; TruckSc.: TruckScenes), over 150, 20, 40, 43 scenes from top to bottom. The curve depends on the model, on the camera rig and on the input (``uncropped'': whole resized images; Section~\ref{sec:check}). Green: smallest bias per column and dataset, without that row.}
\label{tab:bias}
\end{table}

\paragraph{Why standard metrics do not show the bias.}
The threshold accuracy $\delta_1$ accepts any prediction within a factor of 1.25, while placing a box within 0.5\,m at 20\,m needs 2.5\%.
The absolute relative error is unsigned and pooled over distance, so it cannot tell a bias of a few percent from scatter of the same size.
Evaluations of metric depth in driving that split by distance report unsigned errors only \citep{horcher2026mde,khalefa2026adverse}.

\paragraph{Run settings of DVGT-2.}
The bias of DVGT-2 depends on how its images are prepared (Section~\ref{supp:inputs}), but not on the other settings of the run.
On eight consecutive keyframes of one tuning scene we ran it on whole resized images in 16-bit and 32-bit precision, with and without streaming history, and with a streaming window of four and of eight frames.
The bias at 5 to 15\,m lies between $+0.106$ and $+0.118$ in every setting, and the settings agree within 0.002 on the same keyframe.

\subsection{The cancellation on real detections}
\label{supp:cancel}
Table~\ref{tab:cancel} in the main text gives the median distance error of cars, trucks and pedestrians for every depth model on the validation set, before and after steps 1--3.
Table~\ref{tab:cancel_all} gives the same for all eight classes.
\begin{table*}[t]
\centering
\small
\setlength{\tabcolsep}{5pt}
\gltab
\begin{tabular}{lrrrrrrrrr}
\gltop
\glheadrow \hd{Geometry} & \hd{Bias} & \hd{Car} & \hd{Truck} & \hd{Bus} & \hd{Pedestrian} & \hd{Bicycle} & \hd{Motorcycle} & \hd{Traffic cone} & \hd{Barrier} \\
\glmid
\glgrouprow \multicolumn{10}{l}{\glsubhead{Published rule}} \\
DVGT-2, uncropped & +8\% & \best{$-$0.02} & \best{$-$0.46} & \best{$-$1.12} & +0.88 & +1.44 & +0.89 & +0.81 & +0.36 \\
MoGe-2 & +3\% & $-$0.95 & $-$1.20 & $-$1.32 & +0.19 & +0.64 & +0.11 & +0.45 & +0.24 \\
DVGT-2 & 0\% & $-$1.02 & $-$1.39 & $-$2.11 & +0.16 & +0.45 & \best{$-$0.11} & +0.20 & \best{$-$0.07} \\
UniDepthV2 & $-$1\% & $-$1.24 & $-$1.57 & $-$2.02 & +0.13 & +0.77 & $-$0.12 & \best{+0.02} & $-$0.28 \\
DA3-Metric & $-$1\% & $-$1.34 & $-$1.64 & $-$2.19 & +0.12 & +0.23 & $-$0.28 & +0.17 & $-$0.09 \\
Metric3D v2 & $-$4\% & $-$1.43 & $-$1.73 & $-$2.45 & \best{$-$0.09} & \best{+0.13} & $-$0.19 & $-$0.13 & $-$0.32 \\
\glthin
LiDAR (exact)$^\dagger$ & 0\% & $-$1.37 & $-$1.57 & $-$1.28 & $-$0.05 & +0.04 & $-$0.25 & $-$0.01 & $-$0.03 \\
\glthin
\glgrouprow \multicolumn{10}{l}{\glsubhead{After steps 1--3 of \method{}}} \\
DVGT-2, uncropped & & +0.06 & $-$0.14 & $-$0.85 & +0.20 & +0.57 & +0.06 & +0.24 & +0.02 \\
MoGe-2 & & $-$0.45 & $-$0.54 & $-$1.35 & $-$0.12 & +0.19 & $-$0.26 & +0.14 & +0.07 \\
DVGT-2 & & $-$0.11 & $-$0.34 & $-$1.05 & +0.09 & +0.35 & $-$0.18 & +0.15 & $-$0.02 \\
UniDepthV2 & & $-$0.22 & $-$0.46 & $-$1.30 & +0.11 & +0.57 & $-$0.19 & +0.03 & $-$0.17 \\
DA3-Metric & & $-$0.61 & $-$0.85 & $-$1.69 & +0.01 & +0.08 & $-$0.37 & +0.00 & $-$0.10 \\
Metric3D v2 & & $-$0.27 & $-$0.47 & $-$0.73 & +0.01 & +0.10 & $-$0.08 & $-$0.05 & $-$0.17 \\
\glbot
\end{tabular}
\caption{Table~\ref{tab:cancel} for all eight classes: median distance error in metres (positive: too far) of the published rule and after steps 1--3. ``Uncropped'': the input experiment of Section~\ref{sec:check}. Green: closest to zero among the published camera rows. nuScenes validation (150 scenes); $^\dagger$20 tuning scenes.}
\label{tab:cancel_all}
\end{table*}

The 20 tuning scenes, measured in the same way, give the same picture: the median car is $-0.13$\,m from its true distance with uncropped DVGT-2, $-0.94$\,m with MoGe-2, $-1.17$\,m with DVGT-2, $-1.18$\,m with DA3-Metric, $-1.24$\,m with UniDepthV2 and $-1.33$\,m with Metric3D~v2.

\paragraph{Two ways to pair masks and boxes.}
Section~\ref{sec:surface} measures the surface offset on masks with a score of at least 0.3 that have a box of their class within 1\,m plus half the class length, which gives 1.31\,m for cars and 1.52\,m for trucks.
The LiDAR row of Table~\ref{tab:cancel} uses the same scenes but pairs every detection, whatever its score, with a box of its class within 4\,m, like the other rows of that table.
It gives nearly the same offsets, 1.37\,m for cars and 1.57\,m for trucks.

\paragraph{Near the vehicle.}
The five models differ most near the vehicle, where their biases range from 0 to $+10\%$.
Table~\ref{tab:errdist} therefore splits the errors of cars and pedestrians by distance and sets them against Eq.~\ref{eq:two_errors}.
At 3 to 10\,m the equation gives every median within 0.26\,m: MoGe-2 and DA3-Metric, which read too far there, place cars best and pedestrians worst among the five models, and UniDepthV2, DVGT-2 and Metric3D~v2, which read nearly without bias, do the opposite.
At 10 to 20\,m objects lie up to 0.5\,m farther than the equation says; there they are read farther than the scene from which the curve is taken (Section~\ref{supp:scene}).
Beyond 20\,m the comparison is no longer meaningful, because the match at 4\,m drops the larger errors.
\begin{table*}[t]
\centering
\small
\setlength{\tabcolsep}{3.3pt}
\gltab
\begin{tabular}{lcrcrcrcr}
\gltop
\glheadrow & \multicolumn{4}{c}{\hd{Objects at 3--10\,m}} & \multicolumn{4}{c}{\hd{Objects at 10--20\,m}} \\
\glspanii{2-5}{6-9}
\glheadrow \hd{Depth model} & \hd{Car} & \hd{Eq.~\ref{eq:two_errors}} & \hd{Pedestrian} & \hd{Eq.~\ref{eq:two_errors}} & \hd{Car} & \hd{Eq.~\ref{eq:two_errors}} & \hd{Pedestrian} & \hd{Eq.~\ref{eq:two_errors}} \\
\glmid
DVGT-2, uncropped & $-$0.90 \ci{$-$1.13, $-$0.76} & $-$0.74 & +0.51 \ci{0.42, 0.62} & +0.70 & +0.01 \ci{$-$0.13, 0.16} & $-$0.51 & +1.08 \ci{0.95, 1.20} & +1.02 \\
MoGe-2 & $-$1.07 \ci{$-$1.21, $-$0.92} & $-$0.83 & +0.30 \ci{0.23, 0.37} & +0.56 & $-$0.90 \ci{$-$1.00, $-$0.80} & $-$1.10 & +0.30 \ci{0.20, 0.42} & +0.31 \\
DA3-Metric & $-$1.11 \ci{$-$1.26, $-$1.00} & $-$1.10 & +0.25 \ci{0.19, 0.32} & +0.21 & $-$1.29 \ci{$-$1.39, $-$1.20} & $-$1.65 & +0.24 \ci{0.13, 0.36} & $-$0.30 \\
DVGT-2 & $-$1.37 \ci{$-$1.56, $-$1.23} & $-$1.30 & +0.02 \ci{$-$0.03, 0.08} & +0.04 & $-$1.07 \ci{$-$1.19, $-$0.97} & $-$1.54 & +0.22 \ci{0.13, 0.30} & $-$0.09 \\
Metric3D v2 & $-$1.33 \ci{$-$1.45, $-$1.22} & $-$1.37 & +0.01 \ci{$-$0.04, 0.07} & $-$0.11 & $-$1.41 \ci{$-$1.49, $-$1.33} & $-$1.95 & $-$0.08 \ci{$-$0.17, 0.02} & $-$0.59 \\
UniDepthV2 & $-$1.41 \ci{$-$1.52, $-$1.32} & $-$1.44 & $-$0.01 \ci{$-$0.04, 0.03} & $-$0.09 & $-$1.36 \ci{$-$1.43, $-$1.29} & $-$1.67 & +0.18 \ci{0.12, 0.23} & $-$0.22 \\
\glbot
\end{tabular}
\caption{The errors near the vehicle, where the models differ most: median distance error of the published rule in metres (positive: too far; 95\% interval over scenes) by the distance of the object, next to the error that Eq.~\ref{eq:two_errors} predicts from the model's scene-wide bias curve and the LiDAR distance under the mask. Rows are ordered by the bias at 6.5\,m. nuScenes validation (150 scenes); matching and classes as in Table~\ref{tab:cancel}.}
\label{tab:errdist}
\end{table*}

\subsection{One network, two inputs}
\label{supp:inputs}
This section gives the details of the input experiment of Section~\ref{sec:check}.

\paragraph{The two inputs.}
DVGT-2 was trained and evaluated on images that are cropped so that the principal point lies in the centre and then resized to $512\times288$ pixels.
The example code of its repository only resizes the whole image.
On nuScenes the crop keeps 86\% of the image area on average, so that objects appear 4 to 11\% larger horizontally and 5 to 17\% vertically (5\% and 10\% on average).
The network receives nothing but the images, so a change of magnification changes the distances it predicts.

We first ran DVGT-2 on whole images and found the difference after the validation set had been scored.
All its runs were then repeated with the crop, with the same weights, masks, scenes, scalars and rules, except for three studies that are marked where they appear: the run settings (Section~\ref{supp:rigs}), the choice of the two scalars (Section~\ref{app:ablation}) and the feature tracks (Section~\ref{supp:static}).

\paragraph{Accuracy.}
Table~\ref{tab:inputs_map} compares the two inputs on the validation set.
The crop removes the bias at 10 to 20\,m and raises the published rule from 0.139 to 0.210 mAP.
After steps 1--3 the difference is 0.025, so the correction makes up for about two thirds of the damage that the wrong input does.
\begin{table}[!htb]
\centering
\small
\setlength{\tabcolsep}{2.4pt}
\gltab
\begin{tabular}{lccc}
\gltop
\glheadrow & \hd{Uncr.} & \hd{Crop} & \hd{Difference} \\
\glmid
Bias at 10--20\,m & +8.1\% & 0.0\% & -- \\
\glthin
\glgrouprow \multicolumn{4}{l}{\glsubhead{mAP}} \\
Published & 0.139 & 0.210 & +0.070 \ci{0.062, 0.078} \\
Steps 1--3 & 0.213 & 0.238 & +0.025 \ci{0.021, 0.029} \\
Steps 1--4 & 0.241 & 0.266 & +0.025 \ci{0.021, 0.029} \\
\glthin
\glgrouprow \multicolumn{4}{l}{\glsubhead{Gain in mAP over the published rule}} \\
Step 1 alone & \up{+0.026} & \down{$-$0.003} & $-$0.029 \ci{$-$0.033, $-$0.024} \\
Step 2 alone & \up{+0.014} & \up{+0.002} & $-$0.012 \ci{$-$0.014, $-$0.011} \\
Step 3 alone & \up{+0.013} & \up{+0.029} & +0.015 \ci{0.011, 0.020} \\
Steps 1--3 & \up{+0.073} & \up{+0.028} & $-$0.045 \ci{$-$0.051, $-$0.040} \\
Steps 1--4 & \up{+0.102} & \up{+0.056} & $-$0.046 \ci{$-$0.053, $-$0.038} \\
\glthin
Step 1 added to 2--3 & \up{+0.045} & \down{$-$0.004} & $-$0.048 \ci{$-$0.054, $-$0.043} \\
\glbot
\end{tabular}
\caption{One network, two inputs: bias, mAP and gains of DVGT-2 with whole resized images (uncr.) and with the crops it was trained on. Same network, masks, scenes and frozen method. Green (red): a gain clearly above (below) zero. Differences: with 95\% interval over the 150 validation scenes.}
\label{tab:inputs_map}
\end{table}

The large classes do not show that anything is wrong.
The AP of cars, trucks and buses averages 0.134 with whole images and 0.126 with crops, while that of pedestrians, motorcycles, bicycles, traffic cones and barriers averages 0.193 and 0.340.

\paragraph{Errors per class.}
Table~\ref{tab:inputs} gives the median distance errors of both inputs.
Its last columns test Eq.~\ref{eq:two_errors} detection by detection: for a detection that both inputs match to the same box, the equation predicts the change from the two bias curves and the LiDAR distance under the mask, and the surface offset drops out.
The median change agrees with the measured one within 0.21\,m in all eight classes.
\begin{table}[!htb]
\centering
\small
\setlength{\tabcolsep}{1.7pt}
\gltab
\begin{tabular}{lrrrrrrr}
\gltop
\glheadrow & \multicolumn{2}{c}{\hd{Published}} & \multicolumn{2}{c}{\hd{Steps 1--3}} & \multicolumn{3}{c}{\hd{Change per detection}} \\
\glspaniii{2-3}{4-5}{6-8}
\glheadrow \hd{Class} & \hd{uncr.} & \hd{crop} & \hd{uncr.} & \hd{crop} & \hd{$n$} & \hd{meas.} & \hd{Eq.~\ref{eq:two_errors}} \\
\glmid
Car & $-$0.02 & $-$1.02 & +0.06 & $-$0.11 & 29{,}812 & $-$1.34 & $-$1.29 \\
Truck & $-$0.46 & $-$1.39 & $-$0.14 & $-$0.34 & 4{,}736 & $-$1.51 & $-$1.39 \\
Bus & $-$1.12 & $-$2.11 & $-$0.85 & $-$1.05 & 814 & $-$1.58 & $-$1.53 \\
Pedestrian & +0.88 & +0.16 & +0.20 & +0.09 & 8{,}105 & $-$1.03 & $-$1.16 \\
Bicycle & +1.44 & +0.45 & +0.57 & +0.35 & 864 & $-$1.02 & $-$1.22 \\
Motorcycle & +0.89 & $-$0.11 & +0.06 & $-$0.18 & 821 & $-$1.07 & $-$1.21 \\
Traffic cone & +0.81 & +0.20 & +0.24 & +0.15 & 3{,}481 & $-$0.81 & $-$0.84 \\
Barrier & +0.36 & $-$0.07 & +0.02 & $-$0.02 & 7{,}875 & $-$0.98 & $-$1.03 \\
\glbot
\end{tabular}
\caption{One network, two inputs: median distance error of DVGT-2 in metres (positive: too far) with whole resized images (uncr.) and with the crops it was trained on, under the published rule and after steps 1--3, as in Table~\ref{tab:cancel}. Last columns: the change from the uncropped to the cropped input for each detection that both inputs match to the same box and that has at least three LiDAR points under its mask (median; $n$ detections), measured and predicted by Eq.~\ref{eq:two_errors} from the two bias curves. nuScenes validation (150 scenes).}
\label{tab:inputs}
\end{table}

The errors themselves, not only their change, follow the equation within 0.23\,m for thin objects and barriers.
Vehicles lie 0.6 to 1.0\,m farther than it predicts with either input; beyond the first metres objects are read farther than the scene from which the curve is taken (Section~\ref{supp:scene}).

\subsection{Controlled simulation}
\label{supp:sim}
Table~\ref{tab:sim} is the simulation behind Section~\ref{sec:check}, in which the truth is known.
We simulate 3{,}000 cars and 3{,}000 pedestrians at 5 to 15\,m from a camera 1.5\,m above a flat road and sample points on their visible surface.
Each distance is multiplied by $e^{b(r)}$, where $b$ is one of the bias curves measured on the tuning scenes, with 5\% range noise per object and 1\% per point.
The lifting rules are those of the paper, with the bias read from simulated road pixels; the shape factor $\kappa$ is 1, because the simulated cars are exact boxes.

\begin{table}[!htb]
\centering
\small
\setlength{\tabcolsep}{2.2pt}
\gltab
\begin{tabular}{llrrrr}
\gltop
\glheadrow & & \multicolumn{2}{c}{\hd{Error (m)}} & \multicolumn{2}{c}{\hd{Within 0.5\,m}} \\
\glspanii{3-4}{5-6}
\glheadrow \hd{Bias} & \hd{Rule} & \hd{car} & \hd{ped.} & \hd{car} & \hd{ped.} \\
\glmid
\multirow{4}{*}{\shortstack[l]{DVGT-2,\\uncropped}} & published & $-$0.60 & +0.60 & 0.37 & 0.41 \\
 & step 1 only & $-$1.38 & $-$0.23 & \down{0.07} & \best{0.64} \\
 & step 3 only & +0.81 & +0.60 & \down{0.18} & 0.41 \\
 & \cellcolor{oursblue}steps 1 + 3 & \cellcolor{oursblue}+0.30 & \cellcolor{oursblue}$-$0.23 & \best{0.71} & \best{0.64} \\
\glthin
\multirow{4}{*}{MoGe-2} & published & $-$0.69 & +0.44 & 0.36 & 0.51 \\
 & step 1 only & $-$1.33 & $-$0.22 & \down{0.10} & \best{0.63} \\
 & step 3 only & +0.75 & +0.44 & \down{0.25} & 0.51 \\
 & \cellcolor{oursblue}steps 1 + 3 & \cellcolor{oursblue}+0.31 & \cellcolor{oursblue}$-$0.22 & \best{0.67} & \best{0.63} \\
\glthin
\multirow{2}{*}{DVGT-2} & published & $-$1.30 & $-$0.18 & 0.10 & \best{0.67} \\
 & \cellcolor{oursblue}steps 1 + 3 & \cellcolor{oursblue}+0.30 & \cellcolor{oursblue}$-$0.26 & \best{0.69} & 0.64 \\
\glthin
\multirow{2}{*}{none} & published & $-$1.39 & $-$0.27 & 0.07 & 0.63 \\
 & \cellcolor{oursblue}steps 1 + 3 & \cellcolor{oursblue}+0.30 & \cellcolor{oursblue}$-$0.26 & \best{0.69} & \best{0.64} \\
\glthin
\multirow{2}{*}{DA3-Metric} & published & $-$1.13 & +0.01 & 0.16 & \best{0.69} \\
 & \cellcolor{oursblue}steps 1 + 3 & \cellcolor{oursblue}+0.30 & \cellcolor{oursblue}$-$0.24 & \best{0.69} & 0.63 \\
\glbot
\end{tabular}
\caption{Simulation with known truth, for five injected bias curves (``none'': no bias): median error along the line of sight (positive: too far) and share of centres within 0.5\,m, for 3{,}000 cars and 3{,}000 pedestrians (ped.) at 5--15\,m. With the two curves that read too far, each fix alone makes cars worse (red); both together give nearly the same accuracy whatever the bias. Blue: \method{}; green: best per bias curve.}
\label{tab:sim}
\end{table}

With the curve of uncropped DVGT-2 the published rule leaves cars 0.6\,m too near and pedestrians 0.6\,m too far, with that of MoGe-2 0.7\,m and 0.4\,m.
With both fixes the median error is the same for every injected curve, within 0.01\,m for cars and 0.04\,m for pedestrians, and 67 to 71\% of the cars lie within 0.5\,m.
The $+0.3$\,m left for cars comes from reading the heading from the mask: without bias and noise it is $+0.26$\,m, with the true heading $-0.04$\,m.

The simulation also shows a limit.
At 15 to 45\,m, where the road curve is held while the injected curve keeps falling, objects are too near after the two fixes: the median car by 1.22\,m with the curve of uncropped DVGT-2 and by 1.03\,m with that of DVGT-2, and the share of pedestrians within 0.5\,m falls from 0.23 to 0.15 and from 0.19 to 0.17.

\section{Components of \method{}}
\label{supp:C}

\subsection{The ablation on every scene set}
\label{app:ablation}
Table~\ref{tab:ablation_all} repeats the ablation of Section~\ref{sec:ablation} on the six scene sets of Table~\ref{tab:scenes}, for every depth model run there.
Step 1 carries the gain where a model has a large bias on that rig: MoGe-2 and Metric3D~v2 on Argoverse~2, DA3-Metric and Metric3D~v2 on TruckScenes, and uncropped DVGT-2 on the three nuScenes sets.
Step 3 carries it for all five models on nuScenes, for DA3-Metric and UniDepthV2 on Argoverse~2, and for every model but MoGe-2 on PandaSet.
MoGe-2 on PandaSet and TruckScenes and UniDepthV2 on TruckScenes gain little from any step.
Step 2 is small and never clearly negative; step 1 alone is clearly negative for DVGT-2 on the validation set and UniDepthV2 on Argoverse~2 (both $-0.003$) and for DA3-Metric, MoGe-2 and Metric3D~v2 on PandaSet ($-0.002$ to $-0.008$).

On nuScenes step 1 changes little, because the road curves of all five models are close to zero at 15\,m, where they are held.
The remaining error lies on objects beyond the reach of the road reading: after steps 1--3 the median car on the validation set is still 0.1 to 0.6\,m too near.
\begin{table*}[t]
\centering
\small
\setlength{\tabcolsep}{5pt}
\gltab
\begin{tabular}{ll c ccccccc}
\gltop
\glheadrow & & & \multicolumn{7}{c}{\hd{Change in mAP with steps}} \\
\glspan{4-10}
\glheadrow \hd{Data} & \hd{Depth model} & \hd{Published} & \hd{1} & \hd{2} & \hd{3} & \hd{1+2} & \hd{2+3} & \hd{1+2+3} & \hd{1--4} \\
\glmid
\multirow{6}{*}{nuScenes validation} & DVGT-2 & 0.210 & \down{$-$0.003} & \up{+0.002} & \up{+0.029} & $-$0.002 & \up{+0.031} & \up{+0.028} & \textbf{+0.056} \\
 & DA3-Metric & 0.171 & \up{+0.003} & \up{+0.001} & \up{+0.021} & \up{+0.003} & \up{+0.022} & \up{+0.026} & \textbf{+0.051} \\
 & MoGe-2 & 0.181 & \up{+0.004} & \up{+0.001} & \up{+0.020} & \up{+0.005} & \up{+0.021} & \up{+0.024} & \textbf{+0.053} \\
 & UniDepthV2 & 0.217 & +0.000 & \up{+0.001} & \up{+0.036} & +0.001 & \up{+0.038} & \up{+0.039} & \textbf{+0.069} \\
 & Metric3D v2 & 0.222 & \up{+0.006} & \up{+0.001} & \up{+0.024} & \up{+0.008} & \up{+0.027} & \up{+0.036} & \textbf{+0.064} \\
 & DVGT-2, uncropped & 0.139 & \up{+0.026} & \up{+0.014} & \up{+0.013} & \up{+0.048} & \up{+0.029} & \up{+0.073} & \textbf{+0.102} \\
\glthin
\multirow{6}{*}{nuScenes tuning} & DVGT-2 & 0.237 & $-$0.003 & \up{+0.004} & \up{+0.031} & +0.001 & \up{+0.036} & \up{+0.031} & \textbf{+0.060} \\
 & DA3-Metric & 0.193 & +0.003 & \up{+0.001} & \up{+0.022} & \up{+0.004} & \up{+0.023} & \up{+0.025} & \textbf{+0.050} \\
 & MoGe-2 & 0.197 & \up{+0.006} & \up{+0.002} & \up{+0.011} & \up{+0.008} & \up{+0.013} & \up{+0.019} & \textbf{+0.048} \\
 & UniDepthV2 & 0.249 & $-$0.003 & \up{+0.002} & \up{+0.032} & $-$0.001 & \up{+0.036} & \up{+0.033} & \textbf{+0.061} \\
 & Metric3D v2 & 0.248 & +0.008 & \up{+0.003} & \up{+0.021} & \up{+0.011} & \up{+0.025} & \up{+0.034} & \textbf{+0.059} \\
 & DVGT-2, uncropped & 0.164 & \up{+0.029} & \up{+0.016} & +0.004 & \up{+0.053} & \up{+0.018} & \up{+0.075} & \textbf{+0.107} \\
\glthin
\multirow{6}{*}{nuScenes confirmation} & DVGT-2 & 0.253 & +0.002 & \up{+0.002} & \up{+0.025} & \up{+0.003} & \up{+0.029} & \up{+0.029} & \textbf{+0.062} \\
 & DA3-Metric & 0.194 & +0.001 & \up{+0.001} & \up{+0.018} & \up{+0.003} & \up{+0.020} & \up{+0.022} & \textbf{+0.058} \\
 & MoGe-2 & 0.202 & +0.001 & \up{+0.001} & \up{+0.013} & +0.002 & \up{+0.014} & \up{+0.016} & \textbf{+0.060} \\
 & UniDepthV2 & 0.232 & +0.001 & \up{+0.002} & \up{+0.031} & +0.002 & \up{+0.033} & \up{+0.034} & \textbf{+0.084} \\
 & Metric3D v2 & 0.248 & \up{+0.005} & +0.001 & \up{+0.021} & \up{+0.006} & \up{+0.025} & \up{+0.027} & \textbf{+0.066} \\
 & DVGT-2, uncropped & 0.195 & \up{+0.026} & \up{+0.015} & \up{+0.014} & \up{+0.045} & \up{+0.031} & \up{+0.072} & \textbf{+0.116} \\
\glthin
\multirow{4}{*}{Argoverse 2} & DA3-Metric & 0.221 & +0.000 & +0.001 & \up{+0.031} & +0.001 & \up{+0.032} & \up{+0.032} & \textbf{+0.063} \\
 & MoGe-2 & 0.175 & \up{+0.047} & \up{+0.001} & \up{+0.008} & \up{+0.048} & \up{+0.009} & \up{+0.067} & \textbf{+0.085} \\
 & UniDepthV2 & 0.228 & \down{$-$0.003} & +0.001 & \up{+0.029} & $-$0.003 & \up{+0.031} & \up{+0.031} & \textbf{+0.061} \\
 & Metric3D v2 & 0.209 & +0.027 & \up{+0.002} & +0.009 & +0.028 & \up{+0.011} & \up{+0.054} & \textbf{+0.078} \\
\glthin
\multirow{4}{*}{PandaSet} & DA3-Metric & 0.189 & \down{$-$0.005} & +0.005 & \up{+0.024} & $-$0.002 & \up{+0.026} & \up{+0.023} & \textbf{+0.057} \\
 & MoGe-2 & 0.163 & \down{$-$0.002} & \up{+0.002} & +0.004 & $-$0.001 & +0.007 & +0.006 & \textbf{+0.043} \\
 & UniDepthV2 & 0.164 & $-$0.004 & \up{+0.003} & \up{+0.013} & $-$0.004 & \up{+0.014} & +0.007 & \textbf{+0.054} \\
 & Metric3D v2 & 0.193 & \down{$-$0.008} & \up{+0.004} & \up{+0.016} & $-$0.007 & \up{+0.020} & \up{+0.016} & \textbf{+0.065} \\
\glthin
\multirow{4}{*}{TruckScenes} & DA3-Metric & 0.060 & \up{+0.035} & \up{+0.002} & $-$0.004 & \up{+0.036} & $-$0.003 & \up{+0.039} & \textbf{+0.044} \\
 & MoGe-2 & 0.106 & \up{+0.008} & \up{+0.000} & +0.000 & \up{+0.009} & +0.001 & +0.006 & \textbf{+0.010} \\
 & UniDepthV2 & 0.122 & +0.004 & +0.000 & +0.005 & +0.005 & +0.005 & \up{+0.011} & \textbf{+0.016} \\
 & Metric3D v2 & 0.059 & \up{+0.043} & +0.000 & \up{+0.007} & \up{+0.043} & \up{+0.007} & \up{+0.048} & \textbf{+0.053} \\
\glbot
\end{tabular}
\caption{The ablation of Table~\ref{tab:ablation} for every scene set and depth model: change in mAP against the published pipeline for each combination of steps. ``Uncropped'': the input experiment of Section~\ref{sec:check}. Green (red): clearly above (below) zero. The last column is the full method; its interval against steps 1--3 is in Table~\ref{tab:main_all}.}
\label{tab:ablation_all}
\end{table*}

\paragraph{Choice of the two scalars.}
We test on the 40 development scenes with DVGT-2 how much the two scalars depend on the scenes they are chosen on.
Ten times, the scenes are split at random into a half for choosing and a half for scoring.
The fixed pair ($\kappa = 0.5$, 25th percentile) is within 0.003 mAP of the pair that each split would have chosen.
This study used the uncropped input, with which the pair had been chosen, and we did not repeat it, because it chooses the scalars anew.
With the crop the pair is still the best of the tested values on the tuning scenes: $\kappa$ of 0, 0.25, 0.75 and 1 changes mAP by $-0.019$, $-0.004$, $-0.004$ and $-0.015$, and the median in place of the 25th percentile by $-0.011$.
On the validation set $\kappa = 0.75$ is slightly better (Table~\ref{tab:negative}).
Round generic vehicle sizes in place of the class averages change the mAP by less than 0.001 there.

\paragraph{Shape factor and source of the curve together.}
A curve that is too low could be made up for by a larger shift, so Table~\ref{tab:kappa} crosses the shape factor $\kappa$ with the source of the range curve on the 20 confirmation scenes, for four depth models.
The two do not trade off.
For DVGT-2 the scene-wide LiDAR curve is clearly worse than the road reading at every $\kappa$ ($-0.011$ to $-0.022$), and the only pairs that are clearly better than the frozen one for any model are the road curve with $\kappa = 0.59$ for DVGT-2 ($+0.003$) and a faded curve with $\kappa$ of 0.59 and of 0.75 for UniDepthV2 ($+0.004$ and $+0.007$).
Letting the road curve fade to zero between 15 and 30\,m instead of holding it changes none of the four models by more than 0.002 at $\kappa = 0.5$; it costs uncropped DVGT-2 0.018, so holding the curve is the right choice where the curve matters.
With the road curve, $\kappa = 0.25$ is clearly too small for all four models.
\begin{table}[t]
\centering
\small
\setlength{\tabcolsep}{2.6pt}
\gltab
\begin{tabular}{lcccc}
\gltop
\glheadrow & \multicolumn{4}{c}{\hd{Shape factor $\kappa$}} \\
\glspan{2-5}
\glheadrow \hd{Range curve} & \hd{0.25} & \hd{0.5} & \hd{0.59} & \hd{0.75} \\
\glmid
\glgrouprow \multicolumn{5}{l}{\glsubhead{DVGT-2} (frozen method 0.282)} \\
road (ours) & \down{$-$0.012} & \cellcolor{oursblue}0 & \up{+0.003} & +0.005 \\
road, faded 15--30\,m & \down{$-$0.015} & \down{$-$0.001} & +0.001 & +0.005 \\
LiDAR, whole scene & \down{$-$0.022} & \down{$-$0.011} & \down{$-$0.011} & \down{$-$0.011} \\
LiDAR, under masks & \down{$-$0.014} & $-$0.003 & +0.000 & +0.000 \\
\glthin
\glgrouprow \multicolumn{5}{l}{\glsubhead{DA3-Metric} (frozen method 0.216)} \\
road (ours) & \down{$-$0.009} & \cellcolor{oursblue}0 & +0.002 & +0.006 \\
road, faded 15--30\,m & \down{$-$0.010} & \down{$-$0.001} & +0.002 & +0.006 \\
LiDAR, whole scene & $-$0.002 & +0.002 & +0.004 & +0.001 \\
LiDAR, under masks & $-$0.002 & +0.005 & +0.007 & +0.009 \\
\glthin
\glgrouprow \multicolumn{5}{l}{\glsubhead{MoGe-2} (frozen method 0.219)} \\
road (ours) & \down{$-$0.007} & \cellcolor{oursblue}0 & +0.001 & +0.002 \\
road, faded 15--30\,m & $-$0.003 & +0.002 & +0.002 & +0.003 \\
LiDAR, whole scene & \down{$-$0.011} & $-$0.010 & $-$0.009 & $-$0.009 \\
LiDAR, under masks & \down{$-$0.009} & $-$0.003 & $-$0.002 & $-$0.002 \\
\glthin
\glgrouprow \multicolumn{5}{l}{\glsubhead{UniDepthV2} (frozen method 0.265)} \\
road (ours) & \down{$-$0.010} & \cellcolor{oursblue}0 & +0.003 & +0.006 \\
road, faded 15--30\,m & \down{$-$0.011} & +0.000 & \up{+0.004} & \up{+0.007} \\
LiDAR, whole scene & \down{$-$0.015} & $-$0.005 & $-$0.003 & $-$0.002 \\
LiDAR, under masks & \down{$-$0.012} & $-$0.002 & +0.002 & +0.004 \\
\glbot
\end{tabular}
\caption{Change in mAP against the frozen method (blue: road curve, $\kappa = 0.5$) for other range curves and shape factors (nuScenes confirmation scenes). The LiDAR curves are references, not methods. Green (red): clearly above (below) zero.}
\label{tab:kappa}
\end{table}

\subsection{One error at a time}
\label{supp:single}
Table~\ref{tab:classsteps} gives the AP per class on the 150 validation scenes when one error is corrected alone, for DVGT-2 with both inputs and for the models with the most and the least bias near the vehicle, MoGe-2 and UniDepthV2.
Uncropped DVGT-2 reads too far, so its two errors cancel on vehicles: either fix alone lowers the AP of at least one vehicle class, and both together raise that of cars, trucks and buses (Section~\ref{sec:ablation}).
Its thin objects have no surface offset that could hide the bias, so step 1 alone already helps them ($+0.056$ to $+0.078$).
MoGe-2 has a smaller bias, which hides only part of the offset: step 1 alone lowers the AP of every vehicle class and raises that of pedestrians, bicycles, traffic cones and barriers, and step 3 alone raises vehicles.
DVGT-2 and UniDepthV2 have almost no bias near the vehicle and thus nothing to cancel: step 3 alone carries the gain of vehicles ($+0.073$ and $+0.102$ for cars), and step 1 alone moves no class by more than 0.026.
For DVGT-2 steps 1--3 cost two classes a little, barriers ($-0.009$) and motorcycles ($-0.016$).
\begin{table}[t]
\centering
\small
\setlength{\tabcolsep}{4pt}
\gltab
\begin{tabular}{lcccc}
\gltop
\glheadrow & \hd{Published} & \multicolumn{3}{c}{\hd{Change in AP}} \\
\glspan{3-5}
\glheadrow \hd{Class} & \hd{AP} & \hd{step 1} & \hd{step 3} & \hd{steps 1--3} \\
\glmid
\glgrouprow \multicolumn{5}{l}{\glsubhead{DVGT-2, uncropped}} \\
Car & 0.228 & \up{+0.008} & \down{$-$0.033} & \cellcolor{oursblue}\up{+0.064} \\
Truck & 0.105 & \down{$-$0.015} & $-$0.001 & \cellcolor{oursblue}\up{+0.032} \\
Bus & 0.067 & \down{$-$0.030} & \up{+0.086} & \cellcolor{oursblue}\up{+0.087} \\
Pedestrian & 0.188 & \up{+0.067} & \up{+0.022} & \cellcolor{oursblue}\up{+0.130} \\
Bicycle & 0.139 & \up{+0.078} & \up{+0.027} & \cellcolor{oursblue}\up{+0.153} \\
Traffic cone & 0.226 & \up{+0.056} & \up{+0.013} & \cellcolor{oursblue}\up{+0.109} \\
Barrier & 0.230 & \up{+0.041} & +0.000 & \cellcolor{oursblue}\up{+0.067} \\
\glthin
\glgrouprow \multicolumn{5}{l}{\glsubhead{MoGe-2}} \\
Car & 0.235 & \down{$-$0.017} & \up{+0.053} & \cellcolor{oursblue}\up{+0.047} \\
Truck & 0.081 & \down{$-$0.007} & \up{+0.034} & \cellcolor{oursblue}\up{+0.031} \\
Bus & 0.027 & \down{$-$0.003} & \up{+0.085} & \cellcolor{oursblue}\up{+0.081} \\
Pedestrian & 0.329 & \up{+0.007} & +0.002 & \cellcolor{oursblue}+0.004 \\
Bicycle & 0.271 & \up{+0.025} & \up{+0.027} & \cellcolor{oursblue}\up{+0.044} \\
Traffic cone & 0.315 & \up{+0.024} & \up{+0.005} & \cellcolor{oursblue}\up{+0.024} \\
Barrier & 0.286 & \up{+0.016} & +0.000 & \cellcolor{oursblue}\up{+0.018} \\
\glthin
\glgrouprow \multicolumn{5}{l}{\glsubhead{DVGT-2}} \\
Car & 0.267 & \up{+0.013} & \up{+0.073} & \cellcolor{oursblue}\up{+0.077} \\
Truck & 0.086 & \up{+0.007} & \up{+0.051} & \cellcolor{oursblue}\up{+0.057} \\
Bus & 0.027 & \up{+0.005} & \up{+0.112} & \cellcolor{oursblue}\up{+0.127} \\
Pedestrian & 0.357 & \down{$-$0.015} & \up{+0.009} & \cellcolor{oursblue}+0.004 \\
Bicycle & 0.323 & \down{$-$0.018} & \up{+0.033} & \cellcolor{oursblue}\up{+0.022} \\
Traffic cone & 0.366 & \down{$-$0.010} & \up{+0.012} & \cellcolor{oursblue}+0.003 \\
Barrier & 0.343 & \down{$-$0.011} & +0.000 & \cellcolor{oursblue}\down{$-$0.009} \\
\glthin
\glgrouprow \multicolumn{5}{l}{\glsubhead{UniDepthV2}} \\
Car & 0.272 & \up{+0.023} & \up{+0.102} & \cellcolor{oursblue}\up{+0.118} \\
Truck & 0.091 & \up{+0.009} & \up{+0.055} & \cellcolor{oursblue}\up{+0.065} \\
Bus & 0.021 & \up{+0.004} & \up{+0.112} & \cellcolor{oursblue}\up{+0.128} \\
Pedestrian & 0.379 & \down{$-$0.016} & \up{+0.012} & \cellcolor{oursblue}\up{+0.007} \\
Bicycle & 0.267 & \down{$-$0.026} & \up{+0.074} & \cellcolor{oursblue}\up{+0.052} \\
Traffic cone & 0.394 & \down{$-$0.008} & \up{+0.012} & \cellcolor{oursblue}\up{+0.009} \\
Barrier & 0.363 & \up{+0.008} & +0.000 & \cellcolor{oursblue}\up{+0.009} \\
\glbot
\end{tabular}
\caption{AP per class when one error is corrected alone and when both are (nuScenes validation; steps 1--3 also include the direction of step 2). Green (red): clearly above (below) zero. ``Uncropped'': whole resized images. The first two models read too far near the vehicle: step 1 alone lowers the AP of trucks and buses, with MoGe-2 also that of cars. For the other two it raises the AP of all three.}
\label{tab:classsteps}
\end{table}

On the two development sets the shift alone also lowers the AP of cars with uncropped DVGT-2 ($-0.022$ on both), and both fixes raise it ($+0.052$ and $+0.066$).
The bias fix alone lowers it slightly there ($-0.010$ and $-0.009$) but not on the validation set ($+0.008$).
With the crop the shift alone raises it on both sets ($+0.068$ and $+0.079$).

\paragraph{Step 1 alone over all pairs.}
Prediction (ii) can be tested on all 17 pairs of depth model and rig: removing the bias alone should lower the AP of vehicles where a model reads too far and raise it where the model reads too near.
With the sign of the road curve at 5 to 15\,m as the bias and the mean AP of cars, trucks and buses, this holds in 15 of the 17 pairs, among them all eleven in which the model reads too near ($+0.003$ to $+0.056$).
The two exceptions are DA3-Metric on nuScenes and Argoverse~2, whose curves are within 1.4\% of zero.
The rank correlation between the curve and the change in AP is $-0.77$.

\paragraph{Without the detection metric.}
Table~\ref{tab:decomp} shows the same effect on the distance error itself.
It takes the detections of the validation set with a score of at least 0.3 that the published rule places within 4\,m of a box, keeps the published direction, and corrects only the distance, for four depth models and for uncropped DVGT-2.
With uncropped DVGT-2 the share of vehicles within 1\,m along the line of sight falls from 0.47 to 0.41 when only the bias is removed and to 0.42 when only the centre is shifted, and rises to 0.52 with both.
With MoGe-2 it falls from 0.36 to 0.31 when only the bias is removed.
Step 3 alone raises it from 0.30--0.38 to 0.51--0.59 with the four models.
When both errors are corrected, the median of these vehicles moves from 1.00--1.41\,m too near to 0.09--0.28\,m with the three single-image models, and from 1.09\,m too near to 0.10\,m too far with DVGT-2.
Table~\ref{tab:cancel}, which counts detections of every score, shows a larger remainder of 0.1 to 0.9\,m for cars and trucks.
\begin{table}[t]
\centering
\small
\setlength{\tabcolsep}{3.5pt}
\gltab
\begin{tabular}{lccccc}
\gltop
\glheadrow & \multicolumn{4}{c}{\hd{Share within 1\,m}} & \hd{Sq.\ error} \\
\glspan{2-5}
\glheadrow \hd{Model} & \hd{publ.} & \hd{step 1} & \hd{step 3} & \hd{both} & \hd{removed} \\
\glmid
\glgrouprow \multicolumn{6}{l}{\glsubhead{Vehicles}} \\
DVGT-2 & 0.38 & 0.42 & 0.57 & \cellcolor{oursblue}0.57 & \up{+28}\% \\
DA3-Metric & 0.30 & 0.33 & 0.54 & \cellcolor{oursblue}0.55 & \up{+44}\% \\
MoGe-2 & 0.36 & 0.31 & 0.51 & \cellcolor{oursblue}0.49 & \up{+22}\% \\
UniDepthV2 & 0.31 & 0.37 & 0.59 & \cellcolor{oursblue}0.61 & \up{+38}\% \\
DVGT-2, uncropped & 0.47 & 0.41 & 0.42 & \cellcolor{oursblue}0.52 & \up{+10}\% \\
\glthin
\glgrouprow \multicolumn{6}{l}{\glsubhead{Pedestrians, cycles, cones}} \\
DVGT-2 & 0.64 & 0.62 & 0.65 & \cellcolor{oursblue}0.64 & \down{$-$7}\% \\
DA3-Metric & 0.58 & 0.57 & 0.57 & \cellcolor{oursblue}0.58 & \down{$-$6}\% \\
MoGe-2 & 0.59 & 0.61 & 0.59 & \cellcolor{oursblue}0.60 & \down{$-$9}\% \\
UniDepthV2 & 0.67 & 0.65 & 0.68 & \cellcolor{oursblue}0.68 & +1\% \\
DVGT-2, uncropped & 0.45 & 0.59 & 0.49 & \cellcolor{oursblue}0.59 & \up{+20}\% \\
\glbot
\end{tabular}
\caption{Error along the line of sight of the detections that the published rule places within 4\,m of a box (nuScenes validation, score at least 0.3, published direction). Share within 1\,m under the published rule, with one error corrected, and with both (blue); last column: share of the squared error (clipped at 4\,m) removed by both. Green (red): clearly above (below) zero.}
\label{tab:decomp}
\end{table}

\paragraph{Share of the squared error.}
In squared error along the line of sight, clipped at the 4\,m of the match, the two corrections remove 22 to 44\% of the error of vehicles for the four models.
With uncropped DVGT-2 they remove 10\%, while each correction alone \emph{adds} error (39\% and 33\%); with MoGe-2 step 1 alone adds 15\%.
What is left is scatter that no fixed correction can remove: the median absolute error of all matched detections is still 0.7 to 0.9\,m after both.
The systematic part matters for detection all the same, because mAP counts a box only within 0.5 to 4\,m of the truth.

For thin objects the result depends on the model.
With uncropped DVGT-2 the share within 1\,m rises from 0.45 to 0.59, and with UniDepthV2 there is nothing to gain.
With DVGT-2, DA3-Metric and MoGe-2 the two steps add squared error (7\%, 6\% and 9\%); the AP of motorcycles falls (by 0.016, 0.002 and 0.013), and that of the other thin classes does not.
A percentile chosen per model would avoid this, but we keep one rule for all models.

\subsection{The road reading}
\label{supp:road}

\paragraph{Against LiDAR.}
On the 150 validation scenes the road reading lies 0.01 to 0.02 below the LiDAR curve of Figure~\ref{fig:bias} between 5 and 15\,m for DVGT-2 and MoGe-2, and within 0.013 of it for the other three models.
At 3 to 5\,m it lies 0.03 to 0.10 below it for every model.
A road 5\,cm above the assumed plane would alone lower the reading by 0.034, for a camera 1.5\,m above the road.

\paragraph{Reach.}
The reading loses accuracy with distance.
In the simulation of Section~\ref{supp:sim} an error of $0.2^\circ$ in the assumed pitch shifts it by 0.009 at 4\,m, 0.031 at 14\,m, 0.045 at 20\,m and 0.067 at 30\,m, so we read the road only up to 15\,m.

\paragraph{What the curve is worth.}
Table~\ref{tab:selfcal} gives the mAP of steps 2--3 with and without the curve of step 1, for each depth model and scene set.
The curve matters where a model has a large bias on that rig.
On PandaSet, where every model is within 5\% of LiDAR beyond 5\,m, it costs 0.001 to 0.007, and for DVGT-2, which has almost no bias near the vehicle, 0.004 on the tuning and validation scenes.
\begin{table}[t]
\centering
\small
\setlength{\tabcolsep}{2.0pt}
\gltab
\begin{tabular}{lccccc}
\gltop
\glheadrow \hd{Range curve} & \hd{DVGT-2} & \hd{DA3} & \hd{MoGe-2} & \hd{UniD.} & \hd{M3D} \\
\glmid
\glgrouprow \multicolumn{6}{l}{\glsubhead{nuScenes validation}} \\
No curve & \best{0.241} & 0.193 & 0.202 & 0.255 & 0.249 \\
\ours Road reading & 0.238 & \best{0.197} & \best{0.205} & \best{0.256} & \best{0.258} \\
\glthin
\glgrouprow \multicolumn{6}{l}{\glsubhead{nuScenes tuning}} \\
No curve & \best{0.273} & 0.216 & 0.210 & \best{0.285} & 0.273 \\
\ours Road reading & 0.269 & \best{0.218} & \best{0.216} & 0.282 & \best{0.282} \\
\glthin
\glgrouprow \multicolumn{6}{l}{\glsubhead{nuScenes confirmation}} \\
No curve & 0.281 & 0.214 & 0.216 & 0.265 & 0.273 \\
\ours Road reading & \best{0.282} & \best{0.216} & \best{0.219} & \best{0.265} & \best{0.276} \\
\glthin
\glgrouprow \multicolumn{6}{l}{\glsubhead{Argoverse 2}} \\
No curve & -- & 0.253 & 0.184 & 0.259 & 0.219 \\
\ours Road reading & -- & \best{0.253} & \best{0.242} & \best{0.259} & \best{0.262} \\
\glthin
\glgrouprow \multicolumn{6}{l}{\glsubhead{PandaSet}} \\
No curve & -- & \best{0.214} & \best{0.170} & \best{0.178} & \best{0.213} \\
\ours Road reading & -- & 0.212 & 0.169 & 0.171 & 0.209 \\
\glthin
\glgrouprow \multicolumn{6}{l}{\glsubhead{TruckScenes}} \\
No curve & -- & 0.057 & 0.106 & 0.127 & 0.066 \\
\ours Road reading & -- & \best{0.098} & \best{0.112} & \best{0.133} & \best{0.107} \\
\glbot
\end{tabular}
\caption{What the label-free range curve of step 1 is worth: mAP of steps 2--3 without a curve and of steps 1--3 with the road reading (DA3: DA3-Metric, UniD.: UniDepthV2, M3D: Metric3D~v2). It matters where a model has a large bias (MoGe-2 and Metric3D~v2 on Argoverse~2, DA3-Metric and Metric3D~v2 on TruckScenes) and changes mAP by less than 0.01 elsewhere. Blue: \method{}; green: best per model and scene set.}
\label{tab:selfcal}
\end{table}

\paragraph{How much driving the reading needs.}
Keyframes of one drive share their road, so more of them help little.
On the confirmation scenes we compare curves read from fewer keyframes with the curve of all 792, by the largest difference over the bins up to 15\,m.
With DVGT-2 the curve of a single keyframe differs by 0.06 (median over random draws) and that of a whole 20\,s scene still by 0.03, while the curves of two, five and ten scenes differ by 0.023, 0.013 and 0.007; with the other three models tested, five scenes give 0.012 to 0.020.
The reading therefore needs a handful of drives, about 200 keyframes, rather than many frames of one.
A curve read per scene instead of once per rig costs DVGT-2 0.016 mAP on the validation set (Table~\ref{tab:negative}).

\paragraph{Reading the curve on other scenes.}
Whether the curve may come from other scenes than those it is used on depends on the size of the bias.
We swap the curves of the two development sets, and we use the curve of all 40 development scenes on the validation set.
For the four models tested no swap changes mAP by more than 0.004, and the clear changes are small ($-0.002$ for DA3-Metric and $+0.001$ for DVGT-2 on the validation set, $+0.003$ for DVGT-2 on the tuning scenes).
The curve of one half of the validation scenes applied to the other half costs DVGT-2 0.004 (Table~\ref{tab:negative}).
With the uncropped input, where the bias is large, the same swaps cost up to 0.010 and the two halves 0.012, although the curve of the development scenes differs from that of the validation set by only 0.010 to 0.012 at 10 and 15\,m.
A model with a large bias is thus sensitive to a hundredth in the curve, so the reading should come from drives like those it serves.

\paragraph{Sensitivity to the camera pose.}
Assuming the camera 5\,cm too high or pitched by $-0.3^\circ$ costs DVGT-2 0.023 and 0.041 mAP on the validation set (Table~\ref{tab:negative}).
Errors of the opposite sign cost less, 0.003 (not clear) and 0.013.
With the uncropped input they raise mAP by 0.011 and 0.010, because they raise the curve towards the higher bias of objects.

\paragraph{Road pixels chosen without the predicted depth.}
Step 1 keeps a pixel only if its predicted point lies near the road plane, so pixels that a model reads badly could drop out and make the curve smaller than the model's error on the road.
We tested this on the 40 development scenes with DVGT-2 and UniDepthV2, with bars fixed before any mask existed: the curve is read a second time, on a SAM~3 ``road'' mask with no condition on the predicted depth (Table~\ref{tab:roadsem}).
\begin{table}[t]
\centering
\small
\setlength{\tabcolsep}{2.6pt}
\gltab
\begin{tabular}{l c c c >{\columncolor{oursblue}}c c c}
\gltop
\glheadrow & & \multicolumn{2}{c}{\hd{To LiDAR}} & \multicolumn{3}{c}{\hd{mAP}} \\
\glspanii{3-4}{5-7}
\glheadrow \hd{Model} & \hd{Change} & \hd{step 1} & \hd{mask} & \hd{step 1} & \hd{mask} & \hd{both} \\
\glmid
\glgrouprow \multicolumn{7}{l}{\glsubhead{nuScenes tuning} (20 scenes)} \\
DVGT-2 & 0.019 & 0.032 & 0.029 & 0.269 & \up{+0.006} & \up{+0.007} \\
UniDepthV2 & 0.025 & 0.024 & 0.021 & 0.282 & $-$0.001 & $-$0.001 \\
\glthin
\glgrouprow \multicolumn{7}{l}{\glsubhead{nuScenes confirmation} (20 scenes)} \\
DVGT-2 & 0.038 & 0.028 & 0.033 & 0.282 & \down{$-$0.029} & \down{$-$0.017} \\
UniDepthV2 & 0.054 & 0.014 & 0.044 & 0.265 & \down{$-$0.032} & \down{$-$0.017} \\
\glbot
\end{tabular}
\caption{The range curve read on the pixels step 1 keeps or on a SAM~3 ``road'' mask with no condition on the predicted depth. Change: largest difference between the two curves in any distance bin from 3 to 15\,m (log units; fixed in advance: at most 0.02 means no change, above 0.04 a clear one). To LiDAR: largest difference to the curve measured with LiDAR points less than 0.3\,m above the road. mAP of steps 1--3 with the curve of step 1 (blue) and its change with the curve read on the mask or on pixels in both. Green (red): clearly above (below) zero.}
\label{tab:roadsem}
\end{table}

The two curves differ by up to 0.019 and 0.038 for DVGT-2 on the tuning and confirmation scenes and by 0.025 and 0.054 for UniDepthV2, so only the last difference passes the bar of 0.04 that we had set for a clear change.
For neither model is one of the two curves closer to the LiDAR curve of road points on both scene sets.
The selection matters more where the bias is large: with uncropped DVGT-2 the curves differ by up to 0.051 and 0.084, and the curve on the mask is closer to LiDAR (largest difference 0.015 and 0.036 against 0.045 and 0.049).
Beyond 12.5\,m at most half of the pixels that step 1 keeps lie inside the road mask, while 88 to 91\% of the mask's pixels pass step 1's test.

The curve on the mask does not give a better detector: mAP is clearly lower with it on the confirmation scenes for both models ($-0.029$ and $-0.032$) and clearly higher only for DVGT-2 on the tuning scenes ($+0.006$).
As decided before the test, step 1 stays as it is; its curve is the model's error on the pixels it reads as road, not on every road pixel.

\subsection{One scale factor instead of the curve}
\label{supp:scale}
The simplest alternative to a curve over distance is one scale factor per depth model and camera rig.
Table~\ref{tab:scale} tests it on the validation set, the two development sets, Argoverse~2 and PandaSet, in 18 combinations of depth model and scene set.
Steps 2 and 3 stay as in \method{}, and every distance is divided by one factor instead of by the curve.
The label-free factor is the mean bias of the same road pixels up to 15\,m; the best factor on a grid, chosen with labels on the scored scenes, bounds what any single factor can give.
The comparison was run after the method had been fixed and the validation set scored, so it changes no result of \method{}.
\begin{table}[t]
\centering
\small
\setlength{\tabcolsep}{2.2pt}
\gltab
\begin{tabular}{l r c r c}
\gltop
\glheadrow & \multicolumn{2}{c}{\hd{Road constant}} & \multicolumn{2}{c}{\hd{Best constant}} \\
\glspanii{2-3}{4-5}
\glheadrow \hd{Model} & \hd{$c$ (\%)} & \hd{$-$ curve} & \hd{$c$ (\%)} & \hd{$-$ curve} \\
\glmid
\glgrouprow \multicolumn{5}{l}{\glsubhead{nuScenes validation} (150 scenes)} \\
DVGT-2 & $-$0.5 & \up{+0.002} \ci{0.001, 0.003} & 0 & \up{+0.004} \\
DA3-Metric & +2.8 & \down{$-$0.018} \ci{$-$0.022, $-$0.014} & $-$2 & +0.000 \\
MoGe-2 & +6.1 & \down{$-$0.019} \ci{$-$0.024, $-$0.014} & +2 & \down{$-$0.002} \\
UniDepthV2 & $-$1.4 & +0.000 \ci{$-$0.001, 0.000} & 0 & $-$0.001 \\
DVGT-2, uncr. & +8.3 & \up{+0.013} \ci{0.009, 0.016} & +8 & \up{+0.013} \\
\glthin
\glgrouprow \multicolumn{5}{l}{\glsubhead{nuScenes tuning} (20 scenes)} \\
DVGT-2 & $-$0.5 & \up{+0.002} \ci{0.000, 0.007} & 0 & \up{+0.004} \\
DA3-Metric & +2.8 & \down{$-$0.011} \ci{$-$0.019, $-$0.001} & $-$2 & $-$0.001 \\
MoGe-2 & +7.1 & \down{$-$0.016} \ci{$-$0.028, $-$0.002} & +2 & $-$0.003 \\
UniDepthV2 & $-$1.7 & $-$0.002 \ci{$-$0.006, 0.000} & 0 & +0.003 \\
DVGT-2, uncr. & +8.3 & \up{+0.020} \ci{0.009, 0.032} & +11 & \up{+0.020} \\
\glthin
\glgrouprow \multicolumn{5}{l}{\glsubhead{nuScenes confirmation} (20 scenes)} \\
DVGT-2 & $-$0.9 & +0.001 \ci{0.000, 0.002} & 0 & +0.000 \\
DA3-Metric & +2.3 & \down{$-$0.013} \ci{$-$0.018, $-$0.007} & $-$2 & +0.002 \\
MoGe-2 & +7.3 & \down{$-$0.018} \ci{$-$0.028, $-$0.008} & +2 & $-$0.001 \\
UniDepthV2 & $-$1.6 & $-$0.001 \ci{$-$0.004, 0.001} & 0 & +0.000 \\
DVGT-2, uncr. & +7.0 & +0.003 \ci{$-$0.007, 0.012} & +6 & +0.006 \\
\glthin
\glgrouprow \multicolumn{5}{l}{\glsubhead{Argoverse 2} (20 scenes)} \\
DA3-Metric & +1.6 & \down{$-$0.009} \ci{$-$0.017, $-$0.001} & 0 & +0.000 \\
MoGe-2 & +1.7 & \down{$-$0.079} \ci{$-$0.096, $-$0.049} & $-$6 & +0.000 \\
UniDepthV2 & +0.1 & $-$0.001 \ci{$-$0.008, 0.010} & 0 & $-$0.001 \\
\glthin
\glgrouprow \multicolumn{5}{l}{\glsubhead{PandaSet} (40 scenes)} \\
DA3-Metric & +3.8 & \down{$-$0.025} \ci{$-$0.034, $-$0.016} & $-$2 & \up{+0.010} \\
MoGe-2 & +1.6 & +0.007 \ci{$-$0.002, 0.013} & +6 & +0.013 \\
UniDepthV2 & $-$0.3 & +0.007 \ci{$-$0.008, 0.023} & $-$2 & +0.009 \\
\glbot
\end{tabular}
\caption{One scale factor instead of the range curve. ``Road constant'': steps 2--3 with every distance divided by $e^{c}$, where $c$ is the pixel-weighted mean of the road curve up to 15\,m (no labels); change in mAP against steps 1--3 with the curve. ``Best constant'': the factor on a grid of 2\% steps with the highest mAP on the scored scenes, which needs labels and bounds what any single factor can give. Green (red): clearly above (below) zero; a clear difference that rounds to 0.000 is not coloured. ``Uncr.'': DVGT-2 with the uncropped input of Section~\ref{sec:check}. Intervals: 95\% over scenes.}
\label{tab:scale}
\end{table}

\paragraph{DVGT-2.}
DVGT-2 is almost unbiased near the vehicle, so there is little to correct: the factor read from the road is $-0.5\%$ on the validation set.
It is better than the curve by 0.002 there (\ci{0.001, 0.003}) and on the tuning scenes, and level with it on the confirmation scenes.
The best factor on the grid is 0 on all three sets: every range correction costs this model a little, and the smallest one costs least.

\paragraph{DVGT-2 with the uncropped input.}
With whole images the same model has a large and nearly flat bias on objects.
The constant is then better than the curve on the validation set ($+0.013$ \ci{0.009, 0.016}, 106 of 150 scenes) and on the tuning scenes ($+0.020$), and level with it on the confirmation scenes ($+0.003$).
On the validation set the factor read from the road ($+8.3\%$) is as good as the best factor on the grid, so nothing is lost there by reading it without labels.
The reason is the far end of the curve.
The road reading falls from 0.09 at 5 to 7.5\,m to 0.05 at 12.5 to 15\,m and is held there, while objects read 0.10 too far at 15\,m and 0.07 to 0.08 at 20 to 30\,m (Table~\ref{tab:staticworld}), so the curve under-corrects where most objects are and the constant does not.
The static-world curve, which stays near 0.10 out to 30\,m, gains for the same reason (Section~\ref{supp:static}).
For a model with such a bias step 1 would therefore be better as a single factor, or as a curve extended beyond 15\,m by the static-world reading; we did not change the method after reading the validation set.

\paragraph{The other models.}
A constant is not a safe rule in general.
On nuScenes the bias of DA3-Metric and MoGe-2 falls with distance and changes sign, at about 12 and 19\,m, so one factor has the wrong size or sign for part of the range.
On the validation set the constant costs DA3-Metric 0.018 mAP (\ci{0.014, 0.022}; it wins 28 of 150 scenes) and MoGe-2 0.019 (\ci{0.014, 0.024}; 41 of 150).
The best factor chosen with labels only ties the curve for DA3-Metric ($+0.000$) and stays clearly below it for MoGe-2 ($-0.002$ \ci{$-$0.003, $-$0.001}), so for these models the loss is not a matter of reading the factor badly.
On the other four scene sets the constant is clearly worse than the curve in seven of the eight combinations of these two models, by up to 0.079 for MoGe-2 on Argoverse~2, where the best factor with labels ($-6\%$) has the opposite sign to the one read from the road.
For UniDepthV2, whose bias is small on every rig, the two rules differ by at most 0.002 mAP on nuScenes and Argoverse~2, and on PandaSet the constant is 0.007 higher, not clearly.

\paragraph{Summary.}
Over the 18 combinations, in which DVGT-2 has the cropped input, the curve is clearly better in ten, one of them by only 0.0005 (UniDepthV2 on the validation set), and the constant in two, both for DVGT-2 and by 0.002.
A model whose bias is flat over the range of the objects is served as well or better by one factor; a model whose bias changes with distance needs the curve.

\subsection{How close the label-free curves are to LiDAR}
\label{supp:calquality}
Detection mAP mixes the curve with every other step, so Table~\ref{tab:calquality} measures the curves themselves against LiDAR, on the validation set and for four depth models.
\begin{table}[t]
\centering
\small
\setlength{\tabcolsep}{2.4pt}
\gltab
\begin{tabular}{lcccccc}
\gltop
\glheadrow & \multicolumn{3}{c}{\hd{Under the masks}} & \multicolumn{3}{c}{\hd{Whole scene}} \\
\glspanii{2-4}{5-7}
\glheadrow \hd{Model} & \hd{road} & \hd{const.} & \hd{static} & \hd{road} & \hd{const.} & \hd{static} \\
\glmid
DVGT-2 & 0.022 & 0.018 & \best{0.011} & 0.020 & \best{0.019} & 0.027 \\
DA3-Metric & 0.029 & 0.043 & \best{0.018} & 0.038 & 0.063 & \best{0.033} \\
MoGe-2 & 0.026 & 0.040 & \best{0.015} & 0.035 & 0.051 & \best{0.021} \\
UniDepthV2 & 0.008 & 0.007 & \best{0.007} & 0.013 & \best{0.011} & 0.014 \\
\glbot
\end{tabular}
\caption{How close each label-free curve is to the bias measured with LiDAR (nuScenes validation): mean absolute difference in log units over 5, 10, 15, 20 and 30\,m, against the bias under the masks and against the curve of the whole scene. Road: step 1 (held beyond 15\,m); const.: one factor read from the same road pixels; static: the static-world reading. LiDAR is used only as the reference. Green: closest per model and reference.}
\label{tab:calquality}
\end{table}

Against the bias under the masks, which is what moves boxes, the static-world reading is the closest for all four models (0.007 to 0.018).
The road reading is 0.008 to 0.029 off, and one factor beats it only where the bias is nearly flat near the vehicle (DVGT-2 and UniDepthV2).
Against the curve of the whole scene the order changes, because objects read farther than the scene (Section~\ref{supp:scene}).
A closer curve does not give more mAP here: with the static-world curve no model gains clearly (Section~\ref{supp:static}).

\subsection{The static-world reading}
\label{supp:static}
\label{supp:selfcal}

\paragraph{Objective.}
The reading fits one curve $b$, piecewise linear in distance and shared by all objects, together with one position $\mathbf{x}_g$ for every object $g$.
Sighting $i$ of object $g$ is taken from the camera position $\mathbf{o}_i$ along the unit direction $\mathbf{u}_i$, with $\mathbf{v}_i \perp \mathbf{u}_i$, and the depth model reads the distance $\hat r_i$.
If the object stands at $\mathbf{x}_g$, its visible surface is at distance $\rho_i = \lVert\mathbf{x}_g-\mathbf{o}_i\rVert - \delta_i$, where $\delta_i$ is the surface offset of step 3, and the model should read $\rho_i\,e^{b(\rho_i)}$.
We therefore minimize
\begin{equation}
\begin{aligned}
\sum_{g}\sum_{i\in g}\;
&\ell\!\Big(\frac{\log \hat r_i - \log \rho_i - b(\rho_i)}{\sigma_{\log,i}}\Big) \\
+\;&\ell\!\Big(\frac{(\mathbf{x}_g-\mathbf{o}_i)^{\top}\mathbf{v}_i}{\sigma_{t,i}}\Big)
\end{aligned}
\label{eq:staticworld}
\end{equation}
over the curve and all positions, where $\ell$ is the soft-$L_1$ loss and $\sigma_{\log,i} = \sigma_{r,i}/\hat r_i$ and $\sigma_{t,i}$ follow from Eq.~\ref{eq:cov}.
The first term compares distances, and the second keeps the object on its viewing rays.
The objects are the groups of sightings of step 4, formed without its test for motion, with at least four sightings and 4\,m of vehicle motion each.

Equation~\ref{eq:staticworld} predicts the measurement from the unknowns.
The more obvious estimator, which fits the apparent drift of each object on its own, does not give the bias: it gives the local slope of the predicted distance, $\mathrm{d}\hat r/\mathrm{d}r = e^{b}\,(1 + r\,b'(r))$, which is below $e^{b}$ wherever the bias falls with distance.

\paragraph{Moving objects.}
Taken one at a time, a slowly moving object cannot be told from a static one that is read at the wrong scale, but moving objects do not agree on one curve.
After each fit we therefore keep the 60\% of objects that the static model explains best and refit (a least-trimmed fit).

\paragraph{Test with known truth.}
We simulate drives with four bias curves, 5\% range noise and 30\% of the objects moving, and start the fit from no curve and from a wrong one.
The trimmed fit returns the curve within 0.015 at every distance from 5 to 45\,m; without trimming, the moving objects raise it by 0.02 to 0.08 up to 30\,m.
The reading relies on the surface offset that it is given: told half of the true 1.3\,m, it is 0.13 too low at 5\,m and 0.02 to 0.05 too low at 10 to 30\,m.

\paragraph{Test against LiDAR.}
Table~\ref{tab:staticworld} compares the reading on the 150 validation scenes with the bias measured with LiDAR under the same masks, for the four depth models it was run with (all but Metric3D~v2).
The fit starts from no curve; on the tuning scenes, starting from the road reading instead gives DVGT-2 the same curve within 0.002 up to 30\,m and the same mAP within 0.001.
\begin{table}[!htb]
\centering
\small
\setlength{\tabcolsep}{2.2pt}
\gltab
\begin{tabular}{llrrrrc}
\gltop
\glheadrow & & \multicolumn{4}{c}{\hd{Bias at distance (m)}} & \\
\glspan{3-6}
\glheadrow \hd{Model} & \hd{Source} & \hd{10} & \hd{15} & \hd{20} & \hd{30} & \hd{mAP} \\
\glmid
\multirow{3}{*}{DVGT-2} & LiDAR & +0.02 & +0.02 & +0.01 & $-$0.01 & -- \\
 & road & +0.00 & $-$0.01 & \multicolumn{2}{c}{held} & 0.238 \\
 & \cellcolor{oursblue}static world & \cellcolor{oursblue}+0.02 & \cellcolor{oursblue}+0.02 & \cellcolor{oursblue}+0.02 & \cellcolor{oursblue}+0.02 & 0.238 \\
\glthin
\multirow{3}{*}{DA3} & LiDAR & +0.04 & +0.00 & $-$0.03 & $-$0.07 & -- \\
 & road & +0.01 & $-$0.02 & \multicolumn{2}{c}{held} & 0.197 \\
 & \cellcolor{oursblue}static world & \cellcolor{oursblue}+0.02 & \cellcolor{oursblue}+0.01 & \cellcolor{oursblue}$-$0.02 & \cellcolor{oursblue}$-$0.04 & 0.197 \\
\glthin
\multirow{3}{*}{MoGe-2} & LiDAR & +0.06 & +0.03 & +0.01 & $-$0.02 & -- \\
 & road & +0.04 & +0.01 & \multicolumn{2}{c}{held} & 0.205 \\
 & \cellcolor{oursblue}static world & \cellcolor{oursblue}+0.05 & \cellcolor{oursblue}+0.04 & \cellcolor{oursblue}+0.02 & \cellcolor{oursblue}$-$0.01 & 0.205 \\
\glthin
\multirow{3}{*}{UniD.} & LiDAR & +0.00 & +0.00 & $-$0.01 & $-$0.02 & -- \\
 & road & $-$0.01 & $-$0.01 & \multicolumn{2}{c}{held} & 0.256 \\
 & \cellcolor{oursblue}static world & \cellcolor{oursblue}$-$0.02 & \cellcolor{oursblue}$-$0.01 & \cellcolor{oursblue}$-$0.01 & \cellcolor{oursblue}+0.00 & 0.256 \\
\glthin
\multirow{3}{*}{\shortstack[l]{DVGT-2,\\uncr.}} & LiDAR & +0.11 & +0.10 & +0.08 & +0.07 & -- \\
 & road & +0.07 & +0.05 & \multicolumn{2}{c}{held} & 0.213 \\
 & \cellcolor{oursblue}static world & \cellcolor{oursblue}+0.10 & \cellcolor{oursblue}+0.11 & \cellcolor{oursblue}+0.10 & \cellcolor{oursblue}+0.10 & \best{0.222} \\
\glbot
\end{tabular}
\caption{The static-world reading of Eq.~\ref{eq:staticworld} (blue; no labels, no camera height, started from no curve) next to the bias measured with LiDAR under the same masks and the road reading, in log units, and the mAP of steps 1--3 with each label-free curve. nuScenes validation (150 scenes; DA3: DA3-Metric, UniD.: UniDepthV2; uncr.: the uncropped input of Section~\ref{sec:check}). Green: clearly better than the road reading.}
\label{tab:staticworld}
\end{table}

On the validation set the reading follows the shape of each model's curve and lies within 0.03 of it up to 30\,m, mostly above; on the development scenes it lies within 0.05.

\paragraph{Stability.}
On the 20 tuning scenes we also fit the reading on parts of the data.
Fitted only on the classes that have no surface offset, it gives the same curve within 0.007 up to 30\,m for DVGT-2, so the surface model of step 3 does not distort it.
Fitted separately on the two halves of the scenes, it repeats within 0.02 up to 30\,m for UniDepthV2 and MoGe-2 and within 0.04 for DVGT-2 and DA3-Metric: with ten scenes the curve is known to a few percent, not better.

\paragraph{Feature tracks instead of objects.}
A variant reads the curve from static background points: image features outside the masks are tracked and triangulated with the vehicle's poses, so that neither the grouping nor the surface model of step 3 is needed.
We tested it on the 20 confirmation scenes, for DVGT-2 with the uncropped input, with a bar fixed beforehand: its mean difference to the bias measured with LiDAR under the masks, at 5 to 30\,m, had to be at least 0.005 smaller than that of the road reading.
It met this bar for DVGT-2 and MoGe-2 but not for DA3-Metric and UniDepthV2, and for all four models it was farther from LiDAR than the object-based reading (0.021 to 0.033 against 0.011 to 0.016).
The tracks themselves are accurate: on the tuning scenes their triangulated distance is within 0.4\% of LiDAR in the median, and the models' bias on these background points is close to their bias on objects.
The loss comes from dividing by a noisy distance, which raises the reading by 0.01 to 0.02; modelling this noise is future work.

\paragraph{As the curve of step 1.}
We compare the static-world curve with the road curve in mAP, first with steps 1--3.
The choice between them was made with the uncropped input of DVGT-2, for which the static-world curve was clearly better on the tuning scenes ($+0.020$ \ci{0.007, 0.035}).
We wrote down beforehand that it would become step 1 only if this gain repeated on the confirmation scenes.
It did not ($-0.005$ \ci{$-$0.017, 0.006}), so the method was fixed with the road reading.
With the crop the choice is the same: the difference for DVGT-2 is $+0.004$ \ci{$-$0.004, 0.017} on the tuning scenes and $-0.008$ \ci{$-$0.017, $-$0.001} on the confirmation scenes.
For the other three models it is at most 0.005 in size on both sets and never clear.
On the validation set the static-world curve changes no model by more than 0.001 (DVGT-2 $+0.000$ \ci{$-$0.003, 0.003}).
With step 4 on top, the difference for DVGT-2 is $-0.007$ \ci{$-$0.017, 0.002} on the confirmation scenes and $-0.004$ on the validation set, where the interval just excludes zero.

Only uncropped DVGT-2 gains on the validation set, by $+0.009$ \ci{0.004, 0.014}.
This gain lies at 15 to 30\,m (mAP 0.206 against 0.196 in that band), where the road curve is held at 0.05 while the static-world curve stays near 0.10, close to the bias under the masks (Table~\ref{tab:staticworld}).

\paragraph{Both readings combined.}
On the same three scene sets we also joined the road curve up to 12\,m to the static-world curve beyond 18\,m.
For DVGT-2 this changes mAP by $+0.005$ \ci{$-$0.002, 0.016}, $-0.008$ \ci{$-$0.016, $-$0.001} and $+0.002$ \ci{$-$0.001, 0.005} on the tuning, confirmation and validation scenes, like the static-world curve alone.
For DA3-Metric it changes mAP by $+0.001$ \ci{$-$0.010, 0.011}, $+0.009$ \ci{0.001, 0.019} and $+0.003$ \ci{0.000, 0.005}.

\paragraph{Rigs without a known camera height.}
The reading matters most where the calibration does not give the camera's height above the road, as on Argoverse~2 and PandaSet, where the road reading uses a constant from LiDAR.
There we use the static-world curve as step 1 for UniDepthV2, DA3-Metric and MoGe-2.
On the 20 logs of Argoverse~2 steps 1--3 reach 0.254, 0.236 and 0.244 mAP with it, against 0.259, 0.253 and 0.242 with the road curve: level for two models and clearly lower for DA3-Metric ($-0.017$ \ci{$-$0.032, $-$0.004}).
On the 40 sequences of PandaSet they reach 0.174, 0.214 and 0.182 against 0.171, 0.212 and 0.169, with no clear difference.
For MoGe-2 on PandaSet the static-world curve shows a bias of 4 to 7\% at 15 to 30\,m, LiDAR under the masks 6 to 9\% and the road curve none.

\subsection{Step 4 and objects that move}
\label{supp:step4}

\paragraph{Protocol.}
Step 4 is meant for static objects, so we split its effect by the speed of the ground-truth object.
Table~\ref{tab:step4} compares it with steps 1--3 on five scene sets for every depth model but Metric3D~v2, 18 combinations in all.
An object counts as found if a detection of its class with a score of at least 0.3 lies within 1\,m of its centre.
\begin{table}[t]
\centering
\small
\setlength{\tabcolsep}{1.6pt}
\gltab
\begin{tabular}{l c >{\columncolor{oursblue}}c c >{\columncolor{oursblue}}c c >{\columncolor{oursblue}}c}
\gltop
\glheadrow & \multicolumn{2}{c}{\hd{mAP}} & \multicolumn{2}{c}{\hd{Static objects}} & \multicolumn{2}{c}{\hd{Fast objects}} \\
\glspaniii{2-3}{4-5}{6-7}
\glheadrow \hd{Model} & \hd{first} & \hd{revised} & \hd{first} & \hd{revised} & \hd{first} & \hd{revised} \\
\glmid
\glgrouprow \multicolumn{7}{l}{\glsubhead{nuScenes validation} (13\% of boxes faster than 2\,m/s)} \\
DVGT-2 & \up{+0.025} & \up{+0.028} & \up{+0.08} & \up{+0.07} & \down{$-$0.15} & \down{$-$0.05} \\
DA3-Metric & \up{+0.027} & \up{+0.025} & \up{+0.07} & \up{+0.06} & \down{$-$0.10} & \down{$-$0.03} \\
MoGe-2 & \up{+0.032} & \up{+0.029} & \up{+0.08} & \up{+0.07} & \down{$-$0.08} & \down{$-$0.02} \\
UniDepthV2 & \up{+0.024} & \up{+0.030} & \up{+0.08} & \up{+0.08} & \down{$-$0.18} & \down{$-$0.06} \\
\glthin
\glgrouprow \multicolumn{7}{l}{\glsubhead{nuScenes tuning} (9\% of boxes faster than 2\,m/s)} \\
DVGT-2 & \up{+0.026} & \up{+0.029} & \up{+0.08} & \up{+0.07} & \down{$-$0.15} & \down{$-$0.04} \\
DA3-Metric & \up{+0.030} & \up{+0.025} & \up{+0.08} & \up{+0.07} & \down{$-$0.08} & \down{$-$0.03} \\
MoGe-2 & \up{+0.038} & \up{+0.029} & \up{+0.10} & \up{+0.07} & \down{$-$0.05} & \down{$-$0.02} \\
UniDepthV2 & \up{+0.028} & \up{+0.028} & \up{+0.08} & \up{+0.07} & \down{$-$0.18} & \down{$-$0.06} \\
\glthin
\glgrouprow \multicolumn{7}{l}{\glsubhead{nuScenes confirmation} (6\% of boxes faster than 2\,m/s)} \\
DVGT-2 & \up{+0.037} & \up{+0.033} & \up{+0.06} & \up{+0.06} & \down{$-$0.16} & \down{$-$0.05} \\
DA3-Metric & \up{+0.042} & \up{+0.036} & \up{+0.07} & \up{+0.06} & \down{$-$0.14} & \down{$-$0.04} \\
MoGe-2 & \up{+0.052} & \up{+0.044} & \up{+0.09} & \up{+0.07} & \down{$-$0.07} & \down{$-$0.02} \\
UniDepthV2 & \up{+0.058} & \up{+0.051} & \up{+0.08} & \up{+0.08} & \down{$-$0.17} & \down{$-$0.05} \\
\glthin
\glgrouprow \multicolumn{7}{l}{\glsubhead{Argoverse 2} (21\% of boxes faster than 2\,m/s)} \\
DA3-Metric & \up{+0.023} & \up{+0.031} & \up{+0.07} & \up{+0.07} & \down{$-$0.14} & \down{$-$0.07} \\
MoGe-2 & +0.013 & \up{+0.018} & \up{+0.06} & \up{+0.06} & \down{$-$0.10} & \down{$-$0.06} \\
UniDepthV2 & \up{+0.025} & \up{+0.029} & \up{+0.09} & \up{+0.09} & \down{$-$0.16} & \down{$-$0.08} \\
\glthin
\glgrouprow \multicolumn{7}{l}{\glsubhead{PandaSet} (17\% of boxes faster than 2\,m/s)} \\
DA3-Metric & \up{+0.035} & \up{+0.034} & \up{+0.06} & \up{+0.05} & \down{$-$0.09} & \down{$-$0.02} \\
MoGe-2 & \up{+0.051} & \up{+0.037} & \up{+0.11} & \up{+0.09} & +0.00 & +0.00 \\
UniDepthV2 & \up{+0.056} & \up{+0.046} & \up{+0.11} & \up{+0.10} & \down{$-$0.09} & \down{$-$0.02} \\
\glbot
\end{tabular}
\caption{Step 4 with the rule as first fixed and with the revised rule (blue), both against steps 1--3: change in mAP, and change in the share of ground-truth boxes found within 1\,m for static objects (slower than 0.5\,m/s) and fast objects (faster than 2\,m/s). Green (red): clearly above (below) zero.}
\label{tab:step4}
\end{table}

\paragraph{Static and fast objects.}
Step 4 raises the share of static objects (slower than 0.5\,m/s) that are found by 0.05 to 0.10 and lowers that of fast objects (faster than 2\,m/s) by up to 0.08.
Its static test cannot see all motion.
The sightings of a static object already scatter by about 6\% of their distance along the line of sight (UniDepthV2, median over the groups of the tuning scenes), so in a few keyframes a sighting of a passing object looks like one of the static object behind or beside it.

\paragraph{How the rule was revised.}
The rule as first fixed had neither the minimum of four sightings nor the trimming at 1.5 standard deviations, and it lowered the share of fast objects that are found by up to 0.18.
After it had been scored on the confirmation scenes and on Argoverse~2, we chose the two conditions on the tuning scenes, against bars written beforehand.
They did not meet all of these bars: on the tuning scenes the revised rule has a clearly lower mAP than the first one for DA3-Metric ($-0.005$ \ci{$-$0.011, $-$0.001}) and MoGe-2 ($-0.009$ \ci{$-$0.014, $-$0.004}).
We adopted it all the same, because it does less harm to moving objects.
For step 4 the confirmation scenes and Argoverse~2 are therefore development data; its untouched tests are PandaSet, TruckScenes and the validation set, scored after the rule had been fixed.
There it adds $+0.034$ to $+0.049$ mAP on PandaSet and $+0.025$ to $+0.030$ on the validation set, clearly for every model, and $+0.005$ on TruckScenes, clearly for three of four (Table~\ref{tab:main_all}).

The two conditions do what they were added for: where the first rule harms fast objects, they remove 46 to 52\% of the loss on Argoverse~2 and 59 to 75\% on the other sets.
In mAP the revised rule is not uniformly better than the first.
On the validation set it is clearly higher for DVGT-2 and UniDepthV2 ($+0.004$ and $+0.005$) and clearly lower for DA3-Metric and MoGe-2 ($-0.002$ and $-0.004$).
On Argoverse~2, which has the most fast objects, it is clearly higher for DA3-Metric and MoGe-2 ($+0.008$ and $+0.006$); on PandaSet it is clearly lower for MoGe-2 and UniDepthV2 ($-0.014$ and $-0.010$).

\paragraph{Image motion as a further test.}
Telling a slowly moving object from a static one needs more than keyframes at 2\,Hz, and image motion between keyframes does not provide it.
On the tuning scenes, with a criterion and bars fixed beforehand, we compared the motion of each sighting in the 12\,Hz camera images, 0.25\,s before and after the keyframe, with the motion that a static point would show under the vehicle's own movement.
At a threshold that keeps 95\% of the sightings of static objects, the test flags 25\% (DVGT-2) and 24\% (UniDepthV2) of the sightings of fast objects, against the 80\% that we had required; within 15\,m it flags about 60\%.

\paragraph{Online.}
Step 4 uses later keyframes.
In an online version the centres reported at a keyframe use only the sightings of that keyframe and the earlier ones, with the same rule; at the last keyframe of a scene the two versions agree, which we checked.
Table~\ref{tab:step4online} compares them on the same 18 combinations.
\begin{table}[t]
\centering
\small
\setlength{\tabcolsep}{2.2pt}
\gltab
\begin{tabular}{l >{\columncolor{oursblue}}c c c c >{\columncolor{oursblue}}c c}
\gltop
\glheadrow & \multicolumn{4}{c}{\hd{mAP}} & \multicolumn{2}{c}{\hd{Fast objects}} \\
\glspanii{2-5}{6-7}
\glheadrow \hd{Model} & \hd{offline} & \hd{online} & \hd{won} & \hd{kept} & \hd{offline} & \hd{online} \\
\glmid
\glgrouprow \multicolumn{7}{l}{\glsubhead{nuScenes validation} (150 scenes)} \\
DVGT-2 & \up{+0.028} & \up{+0.009} & 105/150 & 33\% & \down{$-$0.05} & \down{$-$0.03} \\
DA3-Metric & \up{+0.025} & \up{+0.009} & 108/150 & 36\% & \down{$-$0.03} & \down{$-$0.02} \\
MoGe-2 & \up{+0.029} & \up{+0.011} & 103/150 & 38\% & \down{$-$0.02} & \down{$-$0.01} \\
UniDepthV2 & \up{+0.030} & \up{+0.010} & 93/150 & 32\% & \down{$-$0.06} & \down{$-$0.03} \\
\glthin
\glgrouprow \multicolumn{7}{l}{\glsubhead{nuScenes tuning} (20 scenes)} \\
DVGT-2 & \up{+0.029} & +0.010 & 13/20 & 36\% & \down{$-$0.04} & \down{$-$0.03} \\
DA3-Metric & \up{+0.025} & \up{+0.010} & 15/20 & 39\% & \down{$-$0.03} & \down{$-$0.02} \\
MoGe-2 & \up{+0.029} & \up{+0.011} & 15/20 & 37\% & \down{$-$0.02} & \down{$-$0.01} \\
UniDepthV2 & \up{+0.028} & +0.008 & 16/20 & 28\% & \down{$-$0.06} & \down{$-$0.03} \\
\glthin
\glgrouprow \multicolumn{7}{l}{\glsubhead{nuScenes confirmation} (20 scenes)} \\
DVGT-2 & \up{+0.033} & +0.007 & 11/20 & 22\% & \down{$-$0.05} & \down{$-$0.02} \\
DA3-Metric & \up{+0.036} & \up{+0.010} & 17/20 & 27\% & \down{$-$0.04} & $-$0.01 \\
MoGe-2 & \up{+0.044} & \up{+0.014} & 15/20 & 32\% & \down{$-$0.02} & \down{$-$0.02} \\
UniDepthV2 & \up{+0.051} & \up{+0.021} & 14/20 & 41\% & \down{$-$0.05} & \down{$-$0.02} \\
\glthin
\glgrouprow \multicolumn{7}{l}{\glsubhead{Argoverse 2} (20 scenes)} \\
DA3-Metric & \up{+0.031} & +0.005 & 6/20 & 15\% & \down{$-$0.07} & \down{$-$0.05} \\
MoGe-2 & \up{+0.018} & $-$0.002 & 9/20 & $-$12\% & \down{$-$0.06} & \down{$-$0.03} \\
UniDepthV2 & \up{+0.029} & +0.003 & 9/20 & 10\% & \down{$-$0.08} & \down{$-$0.05} \\
\glthin
\glgrouprow \multicolumn{7}{l}{\glsubhead{PandaSet} (40 scenes)} \\
DA3-Metric & \up{+0.034} & \up{+0.014} & 25/40 & 42\% & \down{$-$0.02} & \down{$-$0.01} \\
MoGe-2 & \up{+0.037} & \up{+0.012} & 28/40 & 32\% & +0.00 & \down{$-$0.01} \\
UniDepthV2 & \up{+0.046} & \up{+0.019} & 30/40 & 42\% & \down{$-$0.02} & \down{$-$0.02} \\
\glbot
\end{tabular}
\caption{Step 4 offline (blue) and online, where the centres of a keyframe use only the sightings up to that keyframe. mAP: change against steps 1--3; won: scenes in which online step 4 beats steps 1--3; kept: share of the offline gain that online step 4 keeps. Fast objects: change in the share of ground-truth boxes faster than 2\,m/s found within 1\,m. Green (red): clearly above (below) zero.}
\label{tab:step4online}
\end{table}

Online step 4 is clearly above steps 1--3 in 12 of the 18 ($+0.009$ to $+0.021$ mAP) and clearly below offline step 4 in all of them.
It keeps 22 to 42\% of the offline gain on nuScenes and PandaSet (32 to 38\% on the validation set) and gains nothing clear on Argoverse~2 ($-0.002$ to $+0.005$).
The loss is on static objects: online, the share of them that is found rises by 0.01 to 0.05 instead of 0.05 to 0.10, likely because a group is fused only once it has four sightings.
Fast objects lose less online than offline in 17 of the 18 combinations.
Our online version runs the fusion again at every keyframe, which takes 14 to 34\,s per scene against 1 to 2\,s offline; an incremental version would cost less.

\section{Evaluation and comparisons}
\label{supp:D}

\subsection{Where the gain is}
\label{supp:gain}

\paragraph{All scene sets.}
Table~\ref{tab:main_all} extends Table~\ref{tab:main} to all six scene sets, including TruckScenes and the tuning scenes, on which the choices were made.
The confirmation scenes had shown the same order of gains between the models as the validation set, with larger totals ($+0.058$ to $+0.084$ with step 4).
\begin{table*}[t]
\centering
\small
\setlength{\tabcolsep}{2.3pt}
\gltab
\begin{tabular}{ll c >{\columncolor{oursblue}}c c c >{\columncolor{oursblue}}c c c}
\gltop
\glheadrow \hd{Data} & \hd{Geometry} & \hd{Published} & \hd{Steps 1--3} & \hd{Gain of steps 1--3} & \hd{Won} & \hd{+ step 4} & \hd{Gain of step 4} & \hd{mATE (m)} \\
\glmid
\multirow{6}{*}{\shortstack[l]{nuScenes\\validation\\(150 scenes)}} & DVGT-2 & 0.210 & 0.238 & \up{+0.028} \ci{0.024, 0.032} & 138/150 & 0.266 & \up{+0.028} \ci{0.023, 0.034} & 0.92 $\rightarrow$ 0.74 \\
 & DA3-Metric & 0.171 & 0.197 & \up{+0.026} \ci{0.022, 0.030} & 144/150 & 0.221 & \up{+0.025} \ci{0.020, 0.030} & 0.96 $\rightarrow$ 0.80 \\
 & MoGe-2 & 0.181 & 0.205 & \up{+0.024} \ci{0.020, 0.027} & 120/150 & 0.234 & \up{+0.029} \ci{0.024, 0.034} & 0.95 $\rightarrow$ 0.79 \\
 & UniDepthV2 & 0.217 & 0.256 & \best{+0.039} \ci{0.036, 0.043} & 146/150 & 0.286 & \up{+0.030} \ci{0.024, 0.035} & 0.93 $\rightarrow$ 0.73 \\
 & Metric3D v2 & 0.222 & \best{0.258} & \up{+0.036} \ci{0.031, 0.041} & 126/150 & \best{0.286} & \up{+0.028} \ci{0.023, 0.034} & 0.92 $\rightarrow$ 0.74 \\
 & LiDAR (ref.) & 0.279 & 0.318 & \up{+0.039} \ci{0.028, 0.049} & 116/150 & -- & -- & 0.60 $\rightarrow$ 0.66 \\
\glthin
\multirow{6}{*}{\shortstack[l]{nuScenes\\tuning\\(20 scenes)}} & DVGT-2 & 0.237 & 0.269 & \up{+0.031} \ci{0.020, 0.040} & 15/20 & 0.298 & \up{+0.029} \ci{0.019, 0.048} & 0.90 $\rightarrow$ 0.79 \\
 & DA3-Metric & 0.193 & 0.218 & \up{+0.025} \ci{0.013, 0.037} & 18/20 & 0.243 & \up{+0.025} \ci{0.013, 0.038} & 0.95 $\rightarrow$ 0.78 \\
 & MoGe-2 & 0.197 & 0.216 & \up{+0.019} \ci{0.011, 0.030} & 17/20 & 0.245 & \up{+0.029} \ci{0.023, 0.038} & 0.95 $\rightarrow$ 0.81 \\
 & UniDepthV2 & 0.249 & 0.282 & \up{+0.033} \ci{0.021, 0.041} & 18/20 & \best{0.310} & \up{+0.028} \ci{0.017, 0.038} & 0.89 $\rightarrow$ 0.75 \\
 & Metric3D v2 & 0.248 & \best{0.282} & \best{+0.034} \ci{0.021, 0.049} & 15/20 & 0.307 & \up{+0.025} \ci{0.010, 0.035} & 0.93 $\rightarrow$ 0.73 \\
 & LiDAR (ref.) & 0.311 & 0.361 & \up{+0.050} \ci{0.023, 0.079} & 18/20 & -- & -- & 0.61 $\rightarrow$ 0.62 \\
\glthin
\multirow{6}{*}{\shortstack[l]{nuScenes\\confirmation\\(20 scenes)}} & DVGT-2 & 0.253 & \best{0.282} & \up{+0.029} \ci{0.019, 0.040} & 17/20 & 0.315 & \up{+0.033} \ci{0.023, 0.047} & 0.83 $\rightarrow$ 0.69 \\
 & DA3-Metric & 0.194 & 0.216 & \up{+0.022} \ci{0.016, 0.029} & 19/20 & 0.252 & \up{+0.036} \ci{0.021, 0.054} & 0.93 $\rightarrow$ 0.70 \\
 & MoGe-2 & 0.202 & 0.219 & \up{+0.016} \ci{0.007, 0.029} & 17/20 & 0.262 & \up{+0.044} \ci{0.032, 0.061} & 0.90 $\rightarrow$ 0.75 \\
 & UniDepthV2 & 0.232 & 0.265 & \best{+0.034} \ci{0.025, 0.043} & 16/20 & \best{0.316} & \up{+0.051} \ci{0.040, 0.063} & 0.93 $\rightarrow$ 0.67 \\
 & Metric3D v2 & 0.248 & 0.276 & \up{+0.027} \ci{0.019, 0.036} & 15/20 & 0.314 & \up{+0.039} \ci{0.030, 0.052} & 0.91 $\rightarrow$ 0.68 \\
 & LiDAR (ref.) & 0.297 & 0.375 & \up{+0.077} \ci{0.052, 0.097} & 19/20 & -- & -- & 0.61 $\rightarrow$ 0.60 \\
\glthin
\multirow{5}{*}{\shortstack[l]{Argoverse 2\\(20 scenes)}} & DA3-Metric & 0.221 & 0.253 & \up{+0.032} \ci{0.019, 0.047} & 20/20 & 0.284 & \up{+0.031} \ci{0.013, 0.048} & 0.95 $\rightarrow$ 0.75 \\
 & MoGe-2 & 0.175 & 0.242 & \best{+0.067} \ci{0.046, 0.084} & 20/20 & 0.260 & \up{+0.018} \ci{0.002, 0.029} & 0.96 $\rightarrow$ 0.75 \\
 & UniDepthV2 & 0.228 & 0.259 & \up{+0.031} \ci{0.024, 0.049} & 20/20 & \best{0.289} & \up{+0.029} \ci{0.015, 0.045} & 0.91 $\rightarrow$ 0.71 \\
 & Metric3D v2 & 0.209 & \best{0.262} & \up{+0.054} \ci{0.007, 0.074} & 19/20 & 0.286 & \up{+0.024} \ci{0.005, 0.046} & 0.97 $\rightarrow$ 0.77 \\
 & LiDAR (ref.) & 0.388 & 0.364 & $-$0.024 \ci{$-$0.066, 0.003} & 5/20 & -- & -- & 0.44 $\rightarrow$ 0.60 \\
\glthin
\multirow{5}{*}{\shortstack[l]{PandaSet\\(40 scenes)}} & DA3-Metric & 0.189 & \best{0.212} & \best{+0.023} \ci{0.016, 0.032} & 36/40 & 0.245 & \up{+0.034} \ci{0.014, 0.069} & 0.90 $\rightarrow$ 0.80 \\
 & MoGe-2 & 0.163 & 0.169 & +0.006 \ci{$-$0.006, 0.017} & 31/40 & 0.206 & \up{+0.037} \ci{0.020, 0.066} & 0.93 $\rightarrow$ 0.75 \\
 & UniDepthV2 & 0.164 & 0.171 & +0.007 \ci{$-$0.012, 0.028} & 36/40 & 0.218 & \up{+0.046} \ci{0.026, 0.065} & 0.94 $\rightarrow$ 0.73 \\
 & Metric3D v2 & 0.193 & 0.209 & \up{+0.016} \ci{0.007, 0.032} & 36/40 & \best{0.258} & \up{+0.049} \ci{0.019, 0.086} & 0.97 $\rightarrow$ 0.72 \\
 & LiDAR (ref.) & 0.324 & 0.348 & +0.024 \ci{$-$0.018, 0.034} & 13/40 & -- & -- & 0.54 $\rightarrow$ 0.69 \\
\glthin
\multirow{5}{*}{\shortstack[l]{TruckScenes\\(43 scenes)}} & DA3-Metric & 0.060 & 0.098 & \up{+0.039} \ci{0.022, 0.053} & 43/43 & 0.104 & \up{+0.005} \ci{0.000, 0.013} & 1.12 $\rightarrow$ 0.99 \\
 & MoGe-2 & 0.106 & 0.112 & +0.006 \ci{0.000, 0.019} & 40/43 & 0.116 & \up{+0.005} \ci{0.000, 0.009} & 0.95 $\rightarrow$ 0.91 \\
 & UniDepthV2 & 0.122 & \best{0.133} & \up{+0.011} \ci{0.005, 0.020} & 34/43 & \best{0.138} & \up{+0.005} \ci{0.001, 0.014} & 0.89 $\rightarrow$ 0.86 \\
 & Metric3D v2 & 0.059 & 0.107 & \best{+0.048} \ci{0.033, 0.060} & 43/43 & 0.112 & +0.005 \ci{0.000, 0.012} & 1.14 $\rightarrow$ 0.96 \\
 & LiDAR (ref.) & 0.232 & 0.226 & $-$0.006 \ci{$-$0.029, 0.009} & 13/43 & -- & -- & 0.72 $\rightarrow$ 0.76 \\
\glbot
\end{tabular}
\caption{Results on all six scene sets (mAP), with the same SAM~3 masks in every row. ``Published'': our run of the rule of \citet{deniz2026ov3d}, who report 0.183 for DVGT-2 and 0.298 for LiDAR on the validation set. Blue: \method{}; for LiDAR, steps 2--3 only. ``Won'': scenes in which steps 1--3 beat the published rule. The gain of step 4 is measured against steps 1--3. mATE: translation error of true positives, published $\rightarrow$ all steps shown. Green: best camera value per dataset, or a gain clearly above zero. Intervals: 95\% over scenes.}
\label{tab:main_all}
\end{table*}

\begin{figure*}[t]
\centering
\includegraphics[width=0.94\textwidth]{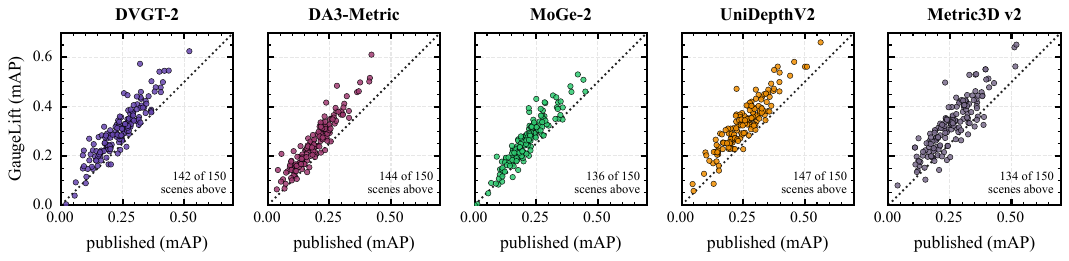}
\caption{mAP of every validation scene on its own: published pipeline against \method{} (steps 1--4), one point per scene. Points above the dotted line are scenes that \method{} improves.}
\label{fig:scenes}
\end{figure*}

\paragraph{Per scene.}
Figure~\ref{fig:scenes} compares the published pipeline with \method{} (steps 1--4) on each of the 150 validation scenes.
\method{} improves 134 to 147 of them, depending on the depth model, so the gain does not come from a few scenes.

\begin{figure*}[t]
\centering
\includegraphics[width=\textwidth]{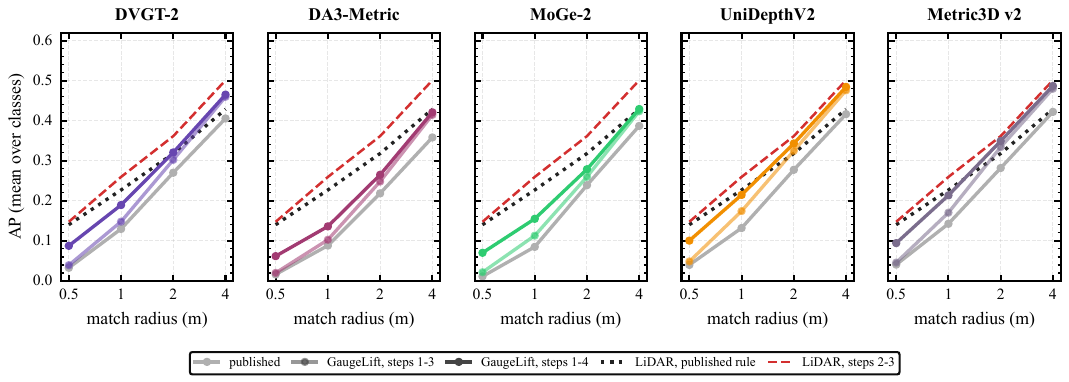}
\caption{AP at each match radius for the five depth models: published camera pipeline (grey), steps 1--3 of \method{} (light colour), steps 1--4 (full colour), published LiDAR pipeline (dotted) and LiDAR with steps 2--3 (dashed). 150 validation scenes.}
\label{fig:ap}
\end{figure*}

\begin{figure*}[t]
\centering
\includegraphics[width=\textwidth]{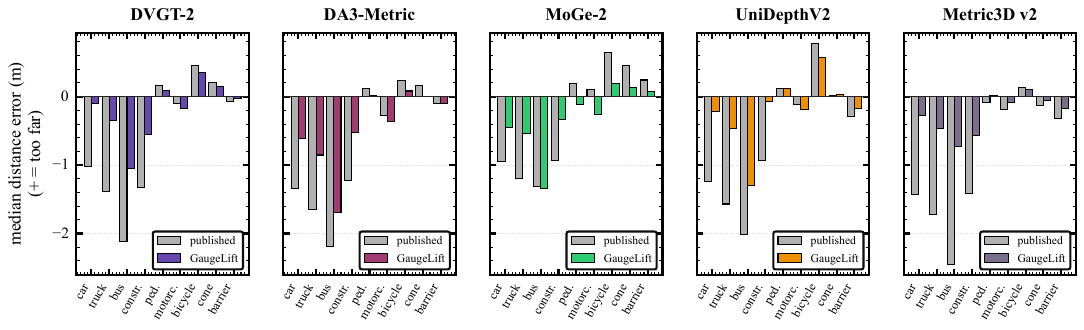}
\caption{Median distance error per class before (grey) and after (colour) steps 1--3, for each depth model (positive: too far). After the correction the classes are closer to zero and to each other. 150 validation scenes.}
\label{fig:classes}
\end{figure*}

\paragraph{Per match radius, class and direction.}
Figures~\ref{fig:ap} and~\ref{fig:classes} split the result on the validation set by match radius and by class.
Steps 1--3 and step 4 act at different radii: with DVGT-2 the AP at 4\,m rises from 0.406 to 0.460 with steps 1--3 and to 0.465 with step 4, and the AP at 0.5\,m from 0.033 to 0.040 and to 0.088.
\method{} helps the classes that each model misplaced: vehicles for the nearly unbiased DVGT-2 and UniDepthV2 (AP of cars 0.27 to 0.37 and 0.27 to 0.41 with step 4), and thin objects for uncropped DVGT-2 (pedestrians 0.19 to 0.32, traffic cones 0.23 to 0.41).
Across the line of sight, the mask direction of step 2 lowers the median error of all five models from 0.20--0.23 to 0.16--0.19\,m; for uncropped DVGT-2, whose rays are also off, it falls from 0.66 to 0.20\,m.

\paragraph{Per distance.}
Table~\ref{tab:bands} splits mAP by the distance of the ground-truth object, on the 20 tuning scenes and for four depth models.
The gain is not confined to the 15\,m in which the road curve is read: mAP rises at 15 to 30\,m for every model and beyond 30\,m for three of the four.
\begin{table}[t]
\centering
\small
\setlength{\tabcolsep}{3pt}
\gltab
\begin{tabular}{llccc}
\gltop
\glheadrow & & \multicolumn{3}{c}{\hd{Distance of the object (m)}} \\
\glspan{3-5}
\glheadrow \hd{Model} & \hd{Rule} & \hd{0--15} & \hd{15--30} & \hd{30--50} \\
\glmid
\multirow{2}{*}{DVGT-2} & published & 0.391 & 0.206 & 0.075 \\
 & \cellcolor{oursblue}\method{} & \cellcolor{oursblue}0.452 & \cellcolor{oursblue}0.239 & \cellcolor{oursblue}0.100 \\
\glthin
\multirow{2}{*}{DA3-Metric} & published & 0.388 & 0.148 & 0.034 \\
 & \cellcolor{oursblue}\method{} & \cellcolor{oursblue}0.419 & \cellcolor{oursblue}0.187 & \cellcolor{oursblue}0.048 \\
\glthin
\multirow{2}{*}{MoGe-2} & published & 0.353 & 0.171 & 0.045 \\
 & \cellcolor{oursblue}\method{} & \cellcolor{oursblue}0.402 & \cellcolor{oursblue}0.188 & \cellcolor{oursblue}0.045 \\
\glthin
\multirow{2}{*}{UniDepthV2} & published & 0.408 & 0.214 & 0.078 \\
 & \cellcolor{oursblue}\method{} & \cellcolor{oursblue}0.473 & \cellcolor{oursblue}0.254 & \cellcolor{oursblue}0.091 \\
\glbot
\end{tabular}
\caption{mAP by distance of the ground-truth object (nuScenes tuning), published pipeline against steps 1--3 of \method{} (blue). The correction helps in every band but one (MoGe-2 beyond 30\,m: no change), although the road curve is read only up to 15\,m.}
\label{tab:bands}
\end{table}

\paragraph{Placement apart from classification.}
mAP mixes placement with class labels and scores.
Table~\ref{tab:breakdown} therefore counts, on the 20 confirmation scenes, the ground-truth boxes that have a detection of \emph{any} class with a score of at least 0.3 within a radius.
The masks are the same under both rules, so only the placement can change.
\begin{table}[t]
\centering
\small
\setlength{\tabcolsep}{1.8pt}
\gltab
\begin{tabular}{lcccc}
\gltop
\glheadrow \hd{Change} & \hd{DVGT-2} & \hd{DA3} & \hd{MoGe-2} & \hd{UniD.} \\
\glmid
\glgrouprow \multicolumn{5}{l}{\glsubhead{Boxes found within the radius, any class}} \\
within 0.5\,m & \up{+0.058} & \up{+0.041} & \up{+0.042} & \up{+0.057} \\
within 1\,m & \up{+0.086} & \up{+0.061} & \up{+0.055} & \up{+0.093} \\
within 2\,m & \up{+0.048} & \up{+0.037} & \up{+0.020} & \up{+0.057} \\
\glthin
\glgrouprow \multicolumn{5}{l}{\glsubhead{Same detections, share within 1\,m}} \\
mask inside image & \up{+0.115} & \up{+0.079} & \up{+0.067} & \up{+0.121} \\
mask cut by border & \up{+0.063} & \up{+0.049} & \up{+0.049} & \up{+0.088} \\
visibility 80--100\% & \up{+0.116} & \up{+0.084} & \up{+0.071} & \up{+0.127} \\
visibility 40--80\% & \up{+0.110} & \up{+0.068} & \up{+0.057} & \up{+0.122} \\
visibility 0--40\% & \up{+0.081} & +0.043 & \up{+0.051} & \up{+0.062} \\
\glbot
\end{tabular}
\caption{Placement apart from classification, and where the correction works (nuScenes confirmation scenes; steps 1--3 against the published rule, same masks; DA3: DA3-Metric, UniD.: UniDepthV2). Top: change in the share of ground-truth boxes that have a detection of any class within the radius. Bottom: for detections matched to the same box under both rules, change in the share placed within 1\,m, by truncation of the mask and by annotated visibility of the box. Green: clearly above zero.}
\label{tab:breakdown}
\end{table}

With DVGT-2 the share found within 0.5\,m rises from 0.20 to 0.26 and within 1\,m from 0.36 to 0.45; each model gains clearly at each radius.

The lower part of the table follows the detections that are matched to the same box under both rules.
The correction helps most when the mask lies inside the image and the object is fully visible.
A mask cut by the image border gains less ($+0.06$ within 1\,m against $+0.12$ with DVGT-2), because such masks keep the published direction and a default shift.
Heavily occluded objects (visibility below 40\%) still gain 0.04 to 0.08, clearly for three of the four models.

\paragraph{Full boxes and NDS.}
mAP scores centres only.
For Table~\ref{tab:nds} the centres of four depth models and of LiDAR are completed to full boxes, on the validation set and the confirmation scenes, and scored with the official development kit.
The box layer is the same for every rule and is re-implemented from the description of \citet{deniz2026ov3d}: class-average sizes, and headings and velocities from tracks over the keyframes.
\begin{table*}[t]
\centering
\footnotesize
\setlength{\tabcolsep}{2.4pt}
\gltab
\begin{tabular}{ll@{\hspace{7pt}}ccccccc@{\hspace{8pt}}ccccccc}
\gltop
\glheadrow & & \multicolumn{7}{c}{\hd{nuScenes validation}} & \multicolumn{7}{c}{\hd{nuScenes confirmation}} \\
\glspanii{3-9}{10-16}
\glheadrow \hd{Geometry} & \hd{Rule} & \hd{mAP} & \hd{NDS} & \hd{ATE} & \hd{ASE} & \hd{AOE} & \hd{AVE} & \hd{AAE} & \hd{mAP} & \hd{NDS} & \hd{ATE} & \hd{ASE} & \hd{AOE} & \hd{AVE} & \hd{AAE} \\
\glmid
\multirow{2}{*}{LiDAR (ref.)} & published & 0.278 & 0.308 & 0.61 & 0.34 & 1.15 & 1.09 & 0.36 & 0.297 & 0.327 & 0.61 & 0.35 & 1.35 & 0.94 & 0.31 \\
 & steps 2--3 & 0.318 & 0.321 & 0.67 & 0.36 & 1.12 & 1.12 & 0.34 & 0.372 & 0.366 & 0.60 & 0.34 & 1.46 & 0.95 & 0.31 \\
\glthin
\multirow{3}{*}{DVGT-2} & published & 0.210 & 0.236 & 0.92 & 0.38 & 1.18 & 1.44 & 0.39 & 0.252 & 0.267 & 0.82 & 0.39 & 1.20 & 1.23 & 0.38 \\
 & steps 1--3 & 0.238 & 0.261 & 0.83 & 0.35 & 1.15 & 1.41 & 0.40 & 0.282 & 0.276 & 0.78 & 0.40 & 1.28 & 1.14 & 0.46 \\
 & + step 4 & \cellcolor{oursblue}0.266 & \cellcolor{oursblue}0.288 & \cellcolor{oursblue}0.74 & \cellcolor{oursblue}0.36 & \cellcolor{oursblue}1.16 & \cellcolor{oursblue}1.18 & \cellcolor{oursblue}0.35 & \cellcolor{oursblue}0.314 & \cellcolor{oursblue}0.324 & \cellcolor{oursblue}0.69 & \cellcolor{oursblue}0.38 & \cellcolor{oursblue}1.31 & \cellcolor{oursblue}0.95 & \cellcolor{oursblue}0.30 \\
\glthin
\multirow{3}{*}{DA3-Metric} & published & 0.170 & 0.195 & 0.96 & 0.42 & 1.14 & 1.58 & 0.51 & 0.194 & 0.222 & 0.93 & 0.39 & 1.28 & 1.56 & 0.44 \\
 & steps 1--3 & 0.196 & 0.230 & 0.91 & 0.36 & 1.14 & 1.50 & 0.41 & 0.216 & 0.235 & 0.92 & 0.38 & 1.22 & 1.33 & 0.42 \\
 & + step 4 & \cellcolor{oursblue}0.221 & \cellcolor{oursblue}0.260 & \cellcolor{oursblue}0.80 & \cellcolor{oursblue}0.36 & \cellcolor{oursblue}1.15 & \cellcolor{oursblue}1.22 & \cellcolor{oursblue}0.34 & \cellcolor{oursblue}0.252 & \cellcolor{oursblue}0.281 & \cellcolor{oursblue}0.70 & \cellcolor{oursblue}0.38 & \cellcolor{oursblue}1.32 & \cellcolor{oursblue}1.04 & \cellcolor{oursblue}0.36 \\
\glthin
\multirow{3}{*}{MoGe-2} & published & 0.181 & 0.203 & 0.95 & 0.43 & 1.13 & 1.43 & 0.50 & 0.202 & 0.235 & 0.90 & 0.38 & 1.27 & 1.29 & 0.38 \\
 & steps 1--3 & 0.204 & 0.235 & 0.90 & 0.36 & 1.18 & 1.52 & 0.41 & 0.219 & 0.244 & 0.90 & 0.36 & 1.36 & 1.38 & 0.40 \\
 & + step 4 & \cellcolor{oursblue}0.233 & \cellcolor{oursblue}0.266 & \cellcolor{oursblue}0.79 & \cellcolor{oursblue}0.36 & \cellcolor{oursblue}1.20 & \cellcolor{oursblue}1.25 & \cellcolor{oursblue}0.35 & \cellcolor{oursblue}0.262 & \cellcolor{oursblue}0.297 & \cellcolor{oursblue}0.75 & \cellcolor{oursblue}0.38 & \cellcolor{oursblue}1.35 & \cellcolor{oursblue}0.93 & \cellcolor{oursblue}0.28 \\
\glthin
\multirow{3}{*}{UniDepthV2} & published & 0.217 & 0.225 & 0.93 & 0.43 & 1.12 & 1.34 & 0.47 & 0.232 & 0.246 & 0.92 & 0.39 & 1.24 & 1.34 & 0.38 \\
 & steps 1--3 & 0.256 & 0.272 & 0.82 & 0.36 & 1.14 & 1.33 & 0.38 & 0.265 & 0.270 & 0.89 & 0.38 & 1.17 & 1.21 & 0.36 \\
 & + step 4 & \cellcolor{oursblue}0.286 & \cellcolor{oursblue}0.301 & \cellcolor{oursblue}0.73 & \cellcolor{oursblue}0.36 & \cellcolor{oursblue}1.14 & \cellcolor{oursblue}1.11 & \cellcolor{oursblue}0.33 & \cellcolor{oursblue}0.316 & \cellcolor{oursblue}0.324 & \cellcolor{oursblue}0.68 & \cellcolor{oursblue}0.38 & \cellcolor{oursblue}1.19 & \cellcolor{oursblue}0.97 & \cellcolor{oursblue}0.31 \\
\glthin
\glgrouprow \multicolumn{16}{l}{\glsubhead{Reported by \citet{deniz2026ov3d} on the validation set}} \\
DVGT-2 (rep.) & published & 0.183 & 0.282 & 0.69 & 0.48 & 0.84 & 0.74 & 0.34 & -- & -- & -- & -- & -- & -- & -- \\
LiDAR (rep.) & published & 0.298 & 0.348 & 0.63 & 0.35 & 0.97 & 0.73 & 0.33 & -- & -- & -- & -- & -- & -- & -- \\
CenterPoint & supervised & 0.596 & 0.668 & 0.29 & 0.26 & 0.30 & 0.26 & 0.19 & -- & -- & -- & -- & -- & -- & -- \\
MVP & supervised & 0.670 & 0.707 & 0.29 & 0.25 & 0.28 & 0.27 & 0.19 & -- & -- & -- & -- & -- & -- & -- \\
\glbot
\end{tabular}
\caption{Full boxes scored by the official nuScenes development kit. \method{} places centres; sizes, headings, velocities and attributes are completed for every rule by the same box layer, re-implemented from the description of \citet{deniz2026ov3d} (class-prior sizes, tracks over keyframes for velocity and heading). ATE, ASE, AOE, AVE, AAE: the mean translation, scale, orientation, velocity and attribute errors of true positives (mATE and so on); lower is better. Blue: \method{} with step 4. Bottom rows: numbers reported by \citet{deniz2026ov3d} for their own runs (rep.) and for two supervised detectors (CenterPoint: LiDAR; MVP: camera and LiDAR).}
\label{tab:nds}
\end{table*}

From the published rule to \method{} with step 4, NDS rises by 0.052 to 0.076 on the validation set and by 0.057 to 0.078 on the confirmation scenes.
On the validation set the best camera pipeline, UniDepthV2, reaches 0.301, against 0.308 for the published LiDAR rule and 0.321 for LiDAR with steps 2--3.
On the confirmation scenes DVGT-2 and UniDepthV2 both come within 0.003 of the published LiDAR rule (0.324 against 0.327); on the validation set DVGT-2 stays 0.020 below it (0.288).

The rise comes from mAP and the translation error.
Our box layer reads headings and velocities poorly: with step 4 mAOE is 1.14 to 1.20 and mAVE 1.11 to 1.25 on the validation set, against the 0.84 and 0.74 that \citet{deniz2026ov3d} report for their camera pipeline.
This holds the NDS of every rule down alike, and the tracks are worth only 0.011 to 0.014 NDS.
The two supervised detectors in the table are far ahead of every training-free row (0.60 and 0.67 mAP).

\begin{figure*}[t]
\centering
\includegraphics[width=\textwidth]{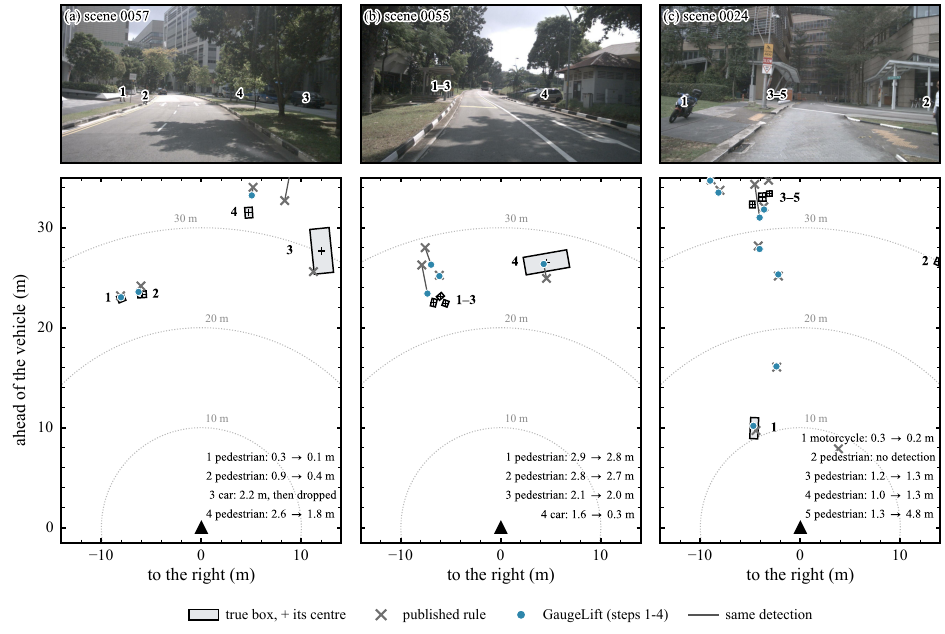}
\caption{Three keyframes of the confirmation scenes (DVGT-2), front camera, and the same objects from above. For every detection of this camera with score at least 0.3, the cross is the centre of the published rule and the dot the centre of \method{}; the list gives the distance to the true centre before and after. In each scene the keyframe is the one with the median gain among those with four to seven boxes in view. In (a) the front camera's detection of car 3 is dropped because, once corrected, it lies within 2\,m of the detection of the same car in the neighbouring camera, which is kept. In (c) \method{} does harm: step 4 takes the walking pedestrian 5 for a static object and moves it by 3.5\,m; pedestrian 2 has no detection. Images: nuScenes~\citep{caesar2019nuscenes}, CC BY-NC-SA 4.0.}
\label{fig:qual}
\end{figure*}

\paragraph{Examples.}
Figure~\ref{fig:qual} shows three keyframes that were chosen by a fixed rule and not by eye.

\subsection{Why a scene-wide curve is the wrong reference for objects}
\label{supp:scene}
Section~\ref{sec:selfcal_results} finds that a curve measured with LiDAR over the whole scene does worse than the road reading, because objects read farther than the scene around them.
Table~\ref{tab:objects} gives the gap between the bias under the masks and the scene curve for four depth models on the 40 development scenes.
The checks below look for its cause; they use the same scenes and models unless stated otherwise.
\begin{table}[t]
\centering
\small
\setlength{\tabcolsep}{3pt}
\gltab
\begin{tabular}{lrrrrr}
\gltop
\glheadrow & \multicolumn{5}{c}{\hd{Distance from the camera (m)}} \\
\glspan{2-6}
\glheadrow \hd{Model} & \hd{3--10} & \hd{10--15} & \hd{15--20} & \hd{20--30} & \hd{30--50} \\
\glmid
\glgrouprow \multicolumn{6}{l}{\glsubhead{nuScenes tuning}} \\
DVGT-2 & $-$0.3 & $-$0.1 & +0.4 & \up{+2.1} & \up{+5.7} \\
DA3-Metric & $-$0.6 & +0.3 & +0.8 & +1.7 & \up{+4.4} \\
MoGe-2 & $-$3.3 & +0.1 & +0.9 & \up{+2.4} & \up{+5.2} \\
UniDepthV2 & $-$0.3 & $-$0.8 & $-$0.6 & +0.3 & \up{+3.1} \\
\glthin
\glgrouprow \multicolumn{6}{l}{\glsubhead{nuScenes confirmation}} \\
DVGT-2 & $-$0.5 & +1.0 & +1.7 & \up{+2.4} & \up{+3.2} \\
DA3-Metric & $-$0.1 & \up{+3.0} & \up{+3.7} & \up{+3.0} & \up{+2.5} \\
MoGe-2 & $-$2.8 & $-$0.1 & \up{+3.0} & \up{+3.9} & \up{+5.2} \\
UniDepthV2 & $-$0.5 & +0.6 & +1.1 & +0.9 & \up{+3.2} \\
\glbot
\end{tabular}
\caption{Objects read farther than the scene around them: range bias under the masks (camera against the LiDAR points under the same mask) minus the scene curve at that distance (all LiDAR pixels, median over keyframes), in percentage points, on the 20 tuning and the 20 confirmation scenes. Green: 2 points or more.}
\label{tab:objects}
\end{table}

\paragraph{What does not cause it.}
The models do not place objects by their apparent size: the range error of an object does not depend on its true height (slope $-0.02$ to $-0.03$ on the logarithm of the height, where $-1$ would mean that size is used).
The gap is not tied to one kind of object either: at 20 to 30\,m vehicles show it with all four models and pedestrians with all but MoGe-2.
It does not come from the mask.
On the tuning scenes, taking the 25th percentile under the mask instead of the median lowers all distances alike, and with DA3-Metric the choice of the pixels that the mask covers accounts for at most 0.4 points, and for nothing once the mask is eroded by two pixels.
It does not come from the resolution: on ten tuning scenes it stays the same when DA3-Metric runs at twice the input resolution and MoGe-2 with three times the tokens.
Nor does it come from the registration between LiDAR and cameras.
A comparison of 10{,}459 projected ground-truth boxes with the image masks of the same objects, which needs no depth model, puts the registration within about one pixel, too little to matter.
Finally, the models do not place objects on a flat road.
Beyond 20\,m the range error of an object grows by only 0.02 to 0.03 (log units) per metre that its base lies above the vehicle's road plane, where a flat road would give about 0.67, one over the camera height.

\paragraph{What contributes to it.}
Part of the gap comes from the keyframes.
The bias differs between keyframes, and objects stand in keyframes whose whole scene reads farther than the median keyframe.
Compared with the scene of its own keyframe instead of the scene curve, the gap of an object beyond 20\,m falls from 1.3--3.7 to 0.4--2.6 points.

Another part comes from the road.
We split the LiDAR pixels of the tuning scenes by their height, for DA3-Metric and MoGe-2.
Beyond 20\,m, points below 0.3\,m are read 4 to 6 points nearer than points higher than 1.5\,m, so a curve over all pixels mixes surfaces that are read differently.
A third of the points below 0.3\,m lie more than 25\,cm below the vehicle's road plane and are read nearer still.
Among ground points the bias rises with their height relative to that plane, as it would if the models read the ground flatter than it is; a linear fit gives a flat share of 0.06 to 0.19 and accounts for 13 to 46\% of the difference.

Vehicles themselves are read like the other surfaces off the road by DVGT-2, DA3-Metric and MoGe-2 (within about one point, pixel by pixel at 7.5 to 40\,m on the tuning scenes); only uncropped DVGT-2 reads them farther, by 3.0 points (\ci{1.5, 4.6}).
Why the bias depends on the height of a surface remains open.

\subsection{TruckScenes: expectations written beforehand}
\label{supp:truck}

\paragraph{Protocol.}
MAN TruckScenes \citep{fent2024truckscenes} is the rig farthest from the others: four cameras, 2.11 to 2.15\,m above the road and about $114^\circ$ wide, on a truck in highway and terminal driving.
We use 43 scenes, one per log of the validation split, with the same code, scalars and vehicle sizes as everywhere else.
The four single-image models run there, and none of them lists the dataset as training data (Table~\ref{tab:pretrain}).
Before any mask or lift existed we wrote down four expectations with their bars.
Tables~\ref{tab:bias}, \ref{tab:ablation_all} and~\ref{tab:main_all} give the numbers.

\paragraph{Steps 1--3 do not hurt (held).}
The bar was a gain for at least three of the four models and a clear loss for none.
All four gain: $+0.011$, $+0.039$, $+0.006$ and $+0.048$ mAP for UniDepthV2, DA3-Metric, MoGe-2 and Metric3D~v2, clearly for all but MoGe-2.

\paragraph{The step that helps follows the measured bias (held).}
For at least three of the four models, one that is more than 3\% off at 10 to 15\,m was to gain from step 1 alone, and one within 3\% was to change by less than 0.010.
This held for all four: DA3-Metric and Metric3D~v2 read 13 to 14\% too near and gain $+0.035$ and $+0.043$, while UniDepthV2 ($-1.3\%$) and MoGe-2 ($+0.2\%$) change by $+0.004$ and $+0.008$.

\paragraph{Step 4 gains less than elsewhere (held).}
We expected 0 to $+0.03$, because the dataset's poses move static objects by about 0.1\,m per keyframe and highway scenes hold few static objects; a clear loss would have been a failure.
Step 4 adds $+0.005$ for every model, clearly for three.

\paragraph{The road reading agrees with LiDAR within 0.04 in every bin up to 15\,m (failed).}
The bar was three of the four models, and it holds for UniDepthV2 only (largest difference 0.011).
For MoGe-2 it fails in the nearest bin (0.07 at 3 to 5\,m).
For DA3-Metric and Metric3D~v2 it fails in every bin: the reading shows $-0.08$ to $-0.14$ where LiDAR shows $-0.14$ to $-0.20$, which is 51 to 71\% of the bias.

The cause is the rule that picks road pixels.
A road point that is read at a share $s$ of its true distance lies $(1-s)\,h$ above the road plane.
With the camera at $h = 2.1$\,m, every road pixel read more than 14\% too near therefore lies above the 0.3\,m limit of step 1 and is not counted, and the median of the rest under-reads the bias.
On the other rigs the models read too far near the vehicle or only a few percent too near, so this limit is not reached.
Step 1 still helps these two models most, but it removes only part of their bias.
A limit that scales with the camera height would be the natural change; we did not make it after seeing the result.

\paragraph{Against LiDAR.}
No camera pipeline is close to LiDAR on this rig (0.138 at best against 0.232), and steps 2--3 do not improve the LiDAR pipeline here ($-0.006$, not clear).

\subsection{A trained lifting head as comparator}
\label{supp:ovm}

\paragraph{Protocol.}
OVMono3D-LIFT \citep{yao2024ovmono3d} lifts given 2D boxes to 3D boxes from the image, the camera intrinsics and a UniDepthV2 depth map, with a head trained on the Omni3D benchmark, whose training images include nuScenes.
We give its released checkpoint the same SAM~3 boxes, images and calibration, run it as its own scripts do, and score its 3D centres with the same removal of duplicates and matching.
Table~\ref{tab:ovm} compares it on five scene sets with the published median rule and \method{}, both with UniDepthV2.
\begin{table*}[t]
\centering
\small
\setlength{\tabcolsep}{2.4pt}
\gltab
\begin{tabular}{l r c c c c c c}
\gltop
\glheadrow & & \multicolumn{4}{c}{\hd{mAP}} & \multicolumn{2}{c}{\hd{Trained head minus \method{}}} \\
\glspanii{3-6}{7-8}
\glheadrow \hd{Data} & \hd{Scenes} & \hd{published} & \hd{trained head} & \hd{steps 1--3} & \hd{+ step 4} & \hd{steps 1--3} & \hd{+ step 4} \\
\glmid
nuScenes validation & 150 & 0.217 & 0.183 & \cellcolor{oursblue}0.256 & \cellcolor{oursblue}0.286 & \down{$-$0.074} \ci{$-$0.082, $-$0.064} & \down{$-$0.103} \ci{$-$0.115, $-$0.092} \\
nuScenes confirmation & 20 & 0.232 & 0.209 & \cellcolor{oursblue}0.265 & \cellcolor{oursblue}0.316 & \down{$-$0.056} \ci{$-$0.074, $-$0.034} & \down{$-$0.106} \ci{$-$0.127, $-$0.082} \\
Argoverse 2 & 20 & 0.228 & 0.181 & \cellcolor{oursblue}0.259 & \cellcolor{oursblue}0.289 & \down{$-$0.078} \ci{$-$0.108, $-$0.032} & \down{$-$0.107} \ci{$-$0.133, $-$0.064} \\
PandaSet & 40 & 0.164 & 0.052 & \cellcolor{oursblue}0.171 & \cellcolor{oursblue}0.218 & \down{$-$0.119} \ci{$-$0.138, $-$0.097} & \down{$-$0.166} \ci{$-$0.195, $-$0.130} \\
TruckScenes & 43 & 0.122 & 0.006 & \cellcolor{oursblue}0.133 & \cellcolor{oursblue}0.138 & \down{$-$0.128} \ci{$-$0.159, $-$0.064} & \down{$-$0.133} \ci{$-$0.171, $-$0.070} \\
\glbot
\end{tabular}
\caption{A trained lifting head as comparator: OVMono3D-LIFT \citep{yao2024ovmono3d} is given the same SAM~3 boxes, the image and the UniDepthV2 depth it was built for, and its 3D centres are scored like every other row. ``Published'': the median rule with UniDepthV2. Blue: \method{} with UniDepthV2. Last two columns: paired difference, red where the trained head is clearly worse. Intervals: 95\% over scenes.}
\label{tab:ovm}
\end{table*}

\paragraph{nuScenes and Argoverse~2.}
On nuScenes, from which it saw training images, the head is below the published median rule (0.183 against 0.217 mAP on the validation set) and far below \method{}: it wins 10 of the 150 scenes against steps 1--3 and 7 against step 4.
On Argoverse~2 the picture is the same ($-0.078$ against steps 1--3).

\paragraph{PandaSet and TruckScenes.}
On these two rigs its mAP collapses to 0.052 and 0.006.
Its direction agrees with the mask on every rig (median 0.1 to 0.5$^\circ$).
Its distance agrees with LiDAR under the mask within 4\% in the median on nuScenes and Argoverse~2, but it is 13\% short on PandaSet and 37\% short on TruckScenes.
We could not rule out that this comes from how its camera model meets these two rigs in our integration rather than from the head itself, so we draw conclusions from nuScenes and Argoverse~2 only.
There it does not beat the training-free rules on the same detections.

\subsection{Reproduction of the published pipelines}
\label{supp:repro}
Table~\ref{tab:nds} lists our runs of the two published pipelines on the validation set next to the numbers that \citet{deniz2026ov3d} report there.
Our camera run is higher in mAP and lower in NDS (0.210 and 0.236 against 0.183 and 0.282), and our LiDAR run is lower in both (0.278 and 0.308 against 0.298 and 0.348; our re-implementation of the metric gives 0.279 mAP).
Their code is available on request and was not available to us, so we compared every documented setting with ours.

\paragraph{Settings that agree.}
We use the same checkpoint and code version of DVGT-2 and SAM~3; the same detection threshold (0.05) and mask threshold (0.5); the same per-class minimum mask sizes, depth gates, ranges and size priors; the same radii for merging duplicates; 16-bit inference at $512\times288$ with causal streaming, one frame at a time; and the median point under the downsampled mask as the centre.

\paragraph{Settings that differ.}
Two documented settings differ.
We do not lift masks with a score below 0.1; in the paper's own sweep of the score threshold, going from 0.05 to 0.10 changes the mAP of the LiDAR pipeline by 0.003.
The paper carries the camera centres into the global frame with the pose of the first keyframe, so that its later centres rest on the motion that DVGT-2 predicts, whereas we use the dataset's pose of every keyframe; a predicted motion can add error to a centre but cannot remove an error in its distance.
The layer that gives headings and velocities is our own; it enters NDS and not mAP.

\paragraph{A setting that is not documented.}
\citet{deniz2026ov3d} do not describe how the images are prepared for DVGT-2, and the preparation matters.
With whole images instead of crops our run of the published rule gives 0.139 mAP and 0.193 NDS (Section~\ref{supp:inputs}).
The two inputs thus differ by 0.070 in mAP, while our run and the reported number differ by 0.027.
The input is a large enough effect to explain that difference, but we cannot tell which input the reported run used.

\paragraph{Independent runs of DVGT-2.}
Two other groups have scored DVGT-2 on nuScenes.
Foundation4D \citep{nvidia2026foundation4d}, which uses publicly released checkpoints, reports an absolute relative error of 0.22 and 75.3\% of the points within a factor of 1.25 on the validation split, against LiDAR and with one scale fitted per window of 48 frames.
Drive3R \citep{yang2026drive3r} reports 0.181 and 72.9\% and does not name its checkpoint or its ground truth.
The DVGT-2 paper itself reports 0.055 and 96.5\%, measured against its own dense labels \citep{zuo2026dvgt2}.
We score our run at every LiDAR point within 80\,m on ten validation scenes (every fifteenth): it gives 0.119 and 85.4\% as predicted, and 0.116 and 85.9\% with one scale per scene, with a median range error of $+0.7\%$.
With whole images it gives 0.175 and 83.8\% as predicted, 0.125 and 85.0\% with one scale per scene, and a median range error of $+10\%$.
The protocols differ in ground truth, range and frame rate, so the numbers are not interchangeable.
They do indicate that our run of DVGT-2 is no less accurate than the runs of the other two groups, and that its error against LiDAR on nuScenes is about twice its error against its own labels.

\paragraph{What remains unexplained.}
The reported camera row has a translation error of true positives of 0.691\,m, close to the 0.634\,m of the reported LiDAR row; ours is 0.92\,m for the camera, 1.11\,m with whole images, and 0.61\,m for LiDAR.
Its scale error is 0.484 against 0.347 for LiDAR, although both rows are described as using the same class-average sizes; ours is 0.38 for the camera, 0.36 with whole images, and 0.34 for LiDAR.
Neither input reproduces the two reported numbers, and we cannot derive them from the description, so we cannot say what causes the difference in mAP.
Every comparison in this paper is between our own runs on identical masks, so the difference does not enter any gain that we report; the absolute numbers should be read with it in mind.

\subsection{Alternatives and head-room}
\label{supp:alt}
Table~\ref{tab:negative} lists alternatives to the parts of \method{}, its sensitivity to its settings and what a perfect fix of single errors would give, all with DVGT-2 on the 150 validation scenes.
\begin{table}[t]
\centering
\small
\setlength{\tabcolsep}{1.7pt}
\gltab
\begin{tabular}{lc}
\gltop
\glheadrow \hd{Variant (DVGT-2, validation)} & \hd{Change in mAP} \\
\glmid
\glgrouprow \multicolumn{2}{l}{\glsubhead{against the published pipeline (0.210)}} \\
True distance (labels) & \up{+0.135} \ci{0.128, 0.141} \\
True direction (labels) & \up{+0.011} \ci{0.009, 0.012} \\
True scale per keyframe (labels) & \up{+0.004} \ci{0.001, 0.008} \\
LiDAR box fit on camera points & \up{+0.017} \ci{0.011, 0.025} \\
Keep only LiDAR-confirmed masks & \down{$-$0.026} \ci{$-$0.031, $-$0.022} \\
Distance from apparent size & \down{$-$0.110} \ci{$-$0.121, $-$0.097} \\
Distance from ground contact & \down{$-$0.116} \ci{$-$0.128, $-$0.102} \\
Median of three distance cues & \down{$-$0.050} \ci{$-$0.059, $-$0.040} \\
\ours Step 1 (no labels) & \down{$-$0.003} \ci{$-$0.004, $-$0.001} \\
\ours Steps 1--3 (no labels) & \up{+0.028} \ci{0.024, 0.032} \\
\glthin
\glgrouprow \multicolumn{2}{l}{\glsubhead{against steps 1--3 (0.238)}} \\
Curve from LiDAR of other scenes & \down{$-$0.017} \ci{$-$0.021, $-$0.014} \\
Road curve from other scenes & \down{$-$0.004} \ci{$-$0.006, $-$0.002} \\
Road curve per scene & \down{$-$0.016} \ci{$-$0.025, $-$0.008} \\
Exact inversion of the curve & +0.000 \ci{0.000, 0.000} \\
Generic vehicle sizes & +0.000 \ci{0.000, 0.001} \\
Shift strength $\kappa = 0$ & \down{$-$0.024} \ci{$-$0.027, $-$0.021} \\
Shift strength $\kappa = 0.25$ & \down{$-$0.013} \ci{$-$0.015, $-$0.010} \\
Shift strength $\kappa = 0.75$ & \up{+0.004} \ci{0.001, 0.007} \\
Shift strength $\kappa = 1$ & $-$0.001 \ci{$-$0.006, 0.004} \\
Thin classes at the median & \down{$-$0.005} \ci{$-$0.007, $-$0.004} \\
Thin classes at the 0.10 quantile & $-$0.001 \ci{$-$0.002, 0.000} \\
Camera height $+5$\,cm & \down{$-$0.023} \ci{$-$0.027, $-$0.019} \\
Camera height $-5$\,cm & $-$0.003 \ci{$-$0.007, 0.001} \\
Pitch $+0.3^\circ$ & \down{$-$0.013} \ci{$-$0.018, $-$0.007} \\
Pitch $-0.3^\circ$ & \down{$-$0.041} \ci{$-$0.046, $-$0.035} \\
\ours Step 4 & \up{+0.028} \ci{0.023, 0.034} \\
Step 4, perfect grouping (labels) & \up{+0.036} \ci{0.030, 0.043} \\
\glbot
\end{tabular}
\caption{Alternatives, sensitivity and head-room. Top: changes to the published pipeline; rows marked ``labels'' use ground truth and show what a perfect fix of one error would give. Bottom: changes to steps 1--3. Green (red): clearly above (below) zero; blue: \method{}. Intervals: 95\% over scenes.}
\label{tab:negative}
\end{table}

\paragraph{Other rules for the published pipeline.}
The box rule of the published LiDAR pipeline also helps on camera points, but gains only about half of what steps 2 and 3 gain together ($+0.017$ against $+0.031$).
Classic monocular distance cues, the apparent size of the object and the point where it touches the road \citep{koledic2024gvdepth}, are much noisier than learned depth and lower mAP, also when combined with it.
The true scale of every keyframe, which needs labels, gains only 0.004, because DVGT-2 is nearly unbiased; Section~\ref{supp:scale} tests one label-free factor instead.

\paragraph{Grouping by appearance in step 4.}
We also grouped the sightings of step 4 by appearance as well as geometry, with mask-pooled features of a frozen self-supervised image model, on the 20 tuning scenes.
None of the four variants (three similarity thresholds and one with a wider distance gate) helps: they reach 0.286 to 0.297 mAP for DVGT-2, against 0.298 with geometry alone, and 0.301 to 0.307 for UniDepthV2, against 0.310.

\subsection{Related work in more detail}
\label{supp:related}
This section gives more detail on the closest works of Section~\ref{sec:related} and covers further ones.

\paragraph{Lifting 2D detections.}
Frustum PointNets \citep{qi2018frustum} takes the depth points inside the viewing frustum of a 2D box and learns to regress the amodal box centre from them, and pseudo-LiDAR \citep{wang2018pseudolidar} turns predicted depth into points for a LiDAR detector.
\citet{deniz2026ov3d}, from whose pipeline we start, counter the pull of a partial view in their LiDAR rule, which extends the box from the edge nearest the sensor, while their camera rule takes the median point.
\citet{moliner2025sparse} lift 2D detections from a few posed images without training and refine the 3D proposals for consistency across views.
OV3D-Bench \citep{gladkova2026ov3dbench} is a diagnostic benchmark for open-vocabulary monocular 3D detection.

\paragraph{Recovering the scale of depth.}
The known height of the camera above the road has long fixed the scale of monocular structure from motion in driving \citep{song2014robust}.
\citet{mccraith2020calibrating} use it for self-supervised models without scale: they compute one scale per image from the camera height and a road plane fitted to the predicted depth.
Gamma-from-Mono \citep{elazab2025gamma} predicts road-relative geometry that becomes metric with the camera height, and \citet{wagstaff2020scale} and GroCo \citep{cecille2024groco} bring the camera height into training.
UniMetric \citep{yang2026unimetric} recovers one scale per sequence from object-height priors and notes that ``a shared scale corrects global scale discrepancies but cannot resolve local geometric distortions''.
With sparse 3D points, DrivingDepth \citep{huang2026drivingdepth} corrects the scale per pixel, and \citet{marsal2024rescaling} rescale a depth foundation model at test time.
GVDepth \citep{koledic2024gvdepth} fuses object size and ground contact, the two cues of Section~\ref{supp:alt}, inside a trained network.

\paragraph{Auditing metric depth.}
\citet{horcher2026mde} compare four metric depth models with LiDAR on nuScenes, and \citet{khalefa2026adverse} three under adverse weather.
Both find that the error grows with distance, but they report unsigned metrics (RMSE, absolute relative error, threshold accuracy) and therefore not the sign of the error, which decides how it combines with the surface offset.
BenchDepth \citep{li2025benchdepth} questions how depth foundation models are evaluated and scores them through downstream tasks.
\citet{jiang2026averages} evaluate metric depth image by image and separate one scale per image from the remaining structure.
They find that most failures are failures of scale, that many are shared by most models, and that those specific to one model are systematic biases.
The bias that we study is of another kind: it varies with distance inside an image and survives a perfect scale per frame.
The closest earlier report is that of \citet{parikh2026physwam} on a LiDAR-prompted geometry model.
Compared with LiDAR it reads about 3\% too far at 10--25\,m and 5\% too near at 60--80\,m, ``a bias that is a function of depth alone and is consistent across vehicles'', which they remove with a piecewise-linear function of log depth fitted on LiDAR.
In the four models that we run on several rigs, the curve changes with the rig.

\paragraph{Surface and centre.}
ALIGN \citep{baek2025align} adds class-specific offsets from surface points to centres in LiDAR detection.
For trained monocular detectors, \citet{kim2022objectcentric} note that LiDAR supervises the depth of the surface while the detector must regress the depth of the centre, and \citet{zhang2026monopca} show that the common geometric depth formula recovers the visible front surface and correct it with a term that depends on orientation and size.
\citet{ma2021delving} find that localization error is what limits trained monocular detectors, as our error budget finds for the training-free pipeline.
Step 3 applies the same geometry with the heading read from the mask, and our measurements show when it helps and when it hurts.

\paragraph{Objects over time.}
MonoSOWA \citep{skvrna2025monosowa} trains a monocular detector without human labels by aggregating the points of each object over time with the vehicle's motion, and MVAT \citep{lahlali2025mvat} intersects the views of a static object over time, with LiDAR, to build training targets.
Step 4 uses the same principle at run time, on lifted centres and without training.

\paragraph{Stable errors of frozen models.}
ReVar3R \citep{mahdi2026revar3r} reads the uncertainty of frozen 3D models from their response to perturbed inputs, a signal that does not detect a stable bias.
The bias studied here does not vary from frame to frame, so we read it against references whose size is known: the height of the camera and the motion of the vehicle.
Calibrating the range of a depth sensor from the motion of its platform is older than learned depth: \citet{teichman2013clams} learn a distance-dependent correction of RGB-D sensors from SLAM maps, without calibration targets.
Our static-world reading applies this principle to frozen learned depth models, with the vehicle's poses in place of SLAM and one curve shared by all objects.

\subsection{Limitations in full}
\label{supp:limits}
\paragraph{Reproduction of the baseline.}
Our run of the published camera pipeline scores above the mAP reported for it and our run of the LiDAR pipeline below, although the weights and all but two small documented settings agree.
How the reported run prepared the images of DVGT-2 is not described, and this setting alone moves our mAP by 0.070 (Section~\ref{supp:repro}).
All gains are measured between our own runs on identical masks, so the absolute level of a training-free camera pipeline is less certain than the gains; it is far below supervised detectors in any case.

\paragraph{Training data of the depth models.}
DVGT-2 was trained on nuScenes, the four single-image models on Argoverse~2, and DA3-Metric and Metric3D~v2 also on PandaSet, where they are the only models with a clear per-frame gain (Table~\ref{tab:pretrain}).
The ranking of the depth models is thus not final.

\paragraph{Size of the per-frame gains.}
On the validation set steps 1--3 gain 0.024 to 0.039 mAP, mostly from step 3.
Step 1 changes mAP by $-0.003$ to $+0.006$ alone and by $-0.004$ to $+0.009$ on top of steps 2 and 3, because on nuScenes no model is off by more than 3.5\% at 10 to 20\,m; it pays off only where the bias is larger (Section~\ref{supp:single}).
The two errors account for 22 to 44\% of the squared distance error of vehicles, and for DVGT-2, DA3-Metric and MoGe-2 the two steps add squared error on thin objects.

\paragraph{The road reading.}
The road reading needs a known camera height and a roughly flat road, and it is used only up to 15\,m.
On nuScenes it reads up to 2\% too low between 5 and 15\,m and more below 5\,m (Section~\ref{supp:road}).
It is sensitive: 5\,cm of camera height or $0.3^\circ$ of pitch change the mAP of DVGT-2 by up to 0.041, and where the bias is large, a curve read on other scenes costs about 0.01.
Beyond 15\,m the curve is held constant, so on nuScenes the underestimate of every model at long range stays (Table~\ref{tab:bias}).
With uncropped DVGT-2 the held curve leaves a quarter to two fifths of the bias of objects at 20 to 30\,m (Table~\ref{tab:staticworld}), and one scale factor read from the same road pixels gives a better detector (Section~\ref{supp:scale}).
On TruckScenes the reading shows only 51 to 71\% of the bias of the two models that read 13 to 18\% too near (Section~\ref{supp:truck}).
One curve over distance is also a simplification, because the bias depends on the height of a surface in a way that we measured for two models and cannot explain (Section~\ref{supp:scene}).

\paragraph{The static-world reading.}
The static-world reading needs static objects and vehicle motion, and it absorbs any error of the surface model.
It agrees with LiDAR for the four models it was run with, but as the curve of step 1 it is not clearly better than the road reading for any of them on any scene set (Section~\ref{supp:static}).
An earlier estimator, which fitted the drift of each object on its own, was withdrawn because its result depended on the curve that it started from.

\paragraph{Shape and labels.}
The shape factor $\kappa=0.5$ and the 25th percentile were chosen on training scenes with 3D labels, and step 3 uses the average vehicle sizes of nuScenes; sizes and scalars are used unchanged on the other datasets.
On exact LiDAR distances the best $\kappa$ on the tuning scenes is 0.59.
A rounded footprint does not explain a factor below 1, because its offset is within 0.97 to 1.13 of that of a box; the likely cause is the three-dimensional shape of vehicles, which we do not model.
\method{} places centres only: for NDS, sizes come from class averages and headings and velocities from a re-implemented box layer that reads them worse than reported for the original (Table~\ref{tab:nds}).

\paragraph{Step 4.}
Step 4 uses later keyframes and helps static objects only (Section~\ref{supp:step4}).
Run online it keeps about a third of its gain on nuScenes and PandaSet and gains nothing clear on Argoverse~2.
Objects faster than 2\,m/s are found within 1\,m up to 0.08 less often than without it, so where moving objects matter most, steps 1--3 can be used alone.
Its rule was revised with the confirmation scenes and Argoverse~2 in view, so only PandaSet, TruckScenes and the validation set test it on unseen data.
With perfect grouping of the sightings it would gain more than with our label-free grouping ($+0.036$ against $+0.028$ for DVGT-2 on the validation set).

\end{document}